\PassOptionsToPackage{section}{placeins}
\documentclass[]{externalized}
\ifdefined\pdfcompresslevel\pdfcompresslevel=0\pdfobjcompresslevel=0\fi
\usepackage[T1]{fontenc}
\usepackage[utf8]{inputenc}
\usepackage{microtype}
\usepackage{inconsolata}
\usepackage{graphicx}
\usepackage{hyperref}
\usepackage{url}
\usepackage{booktabs}
\usepackage{amsfonts}
\usepackage{amsmath}
\usepackage{amssymb}
\usepackage{amsthm}
\usepackage{mathtools}
\usepackage{enumitem}
\usepackage{multirow}
\usepackage{subcaption}
\usepackage{xcolor}
\usepackage{listings}
\usepackage{natbib}
\usepackage{multicol}
\usepackage{pifont}
\usepackage{xspace}
\usepackage{wrapfig}
\AtBeginDocument{%
  \providecommand\BibTeX{{%
    \normalfont B\kern-0.5em{\scshape i\kern-0.25em b}\kern-0.8em\TeX}}}

\makeatletter
\DeclareRobustCommand\onedot{\futurelet\@let@token\@onedot}
\def\@onedot{\ifx\@let@token.\else.\null\fi}

\makeatother

\definecolor{codegreen}{rgb}{0,0.6,0}
\definecolor{codegray}{rgb}{0.5,0.5,0.5}
\definecolor{codepurple}{rgb}{0.58,0,0.82}
\definecolor{backcolour}{rgb}{0.95,0.95,0.92}

\lstdefinestyle{mystyle}{
  backgroundcolor=\color{backcolour},
  commentstyle=\color{codegreen},
  keywordstyle=\color{magenta},
  numberstyle=\tiny\color{codegray},
  stringstyle=\color{codepurple},
  basicstyle=\ttfamily\footnotesize,
  breakatwhitespace=false,
  breaklines=true,
  captionpos=b,
  keepspaces=true,
  numbers=left,
  numbersep=5pt,
  showspaces=false,
  showstringspaces=false,
  showtabs=false,
  tabsize=2
}

\renewcommand\correspondence[1]{\checkdata[\faEnvelopeO\;Email]{#1}}
\usepackage{amsmath,amsfonts}
\usepackage{array}
\usepackage{textcomp}
\usepackage{stfloats}
\usepackage{url}
\usepackage{verbatim}
\usepackage{graphicx}
\usepackage{pifont}

\usepackage{amsthm}

\usepackage{booktabs}
\usepackage{longtable}
\usepackage{multirow}
\usepackage{tabularx}

\usepackage{array,tabularx,booktabs}
\usepackage{array,booktabs,ragged2e}
\usepackage{hyperref}
\usepackage[section]{placeins}
\usepackage{booktabs,tabularx,caption,placeins}
\definecolor{hidden-draw}{RGB}{20,68,106}
\definecolor{hidden-pink}{RGB}{255,245,247}
\usepackage{subcaption}
\usepackage{soul}
\usepackage{times}
\usepackage{tabularx}
\usepackage{float}
\usepackage{xcolor} 
\usepackage{latexsym}
\usepackage{bbm}
\usepackage{amsfonts}
\usepackage{dsfont}
\usepackage{graphicx}
\usepackage{caption}
\usepackage{subcaption}
\usepackage{colortbl}
\definecolor{lightgray}{gray}{0.9}
\definecolor{lightgreen}{rgb}{0.9, 1, 0.9}
\usepackage{microtype}
\usepackage{inconsolata}

\usepackage{amsmath,amsfonts,bm}

\def\eqref#1{equation~\ref{#1}}

\def\1{\bm{1}}

\DeclareMathAlphabet{\mathsfit}{\encodingdefault}{\sfdefault}{m}{sl}
\SetMathAlphabet{\mathsfit}{bold}{\encodingdefault}{\sfdefault}{bx}{n}

\usepackage{tikz}
\usetikzlibrary{positioning,calc}

\definecolor{emb}{RGB}{209,228,252}
\definecolor{hidden-blue}{RGB}{194,232,247}
\definecolor{hidden-orange}{RGB}{224,224,224}
\definecolor{hidden-yellow}{RGB}{242,244,193}
\definecolor{output-purple}{RGB}{219,203,231}
\definecolor{output-green}{RGB}{204,231,207}
\definecolor{hiddendraw}{RGB}{10,128,122}
\definecolor{myred2}{HTML}{F875AA}
\definecolor{mypurple2}{HTML}{D2E0FB}

\definecolor{myred}{HTML}{F8F6F4}
\definecolor{mypurple}{HTML}{FFDFDF}
\definecolor{myyellow}{HTML}{FFF6F6}
\definecolor{mygreen}{HTML}{D2E0FB}
\usepackage{todonotes}

\usepackage{todonotes}

\usepackage{fontawesome5}
\providecommand{\faEnvelopeO}{\faEnvelopeOpen}
\newcommand{\LinkGH}[1]{\href{#1}{\textcolor{black}{\faGithub}}}
\definecolor{hfyellow}{HTML}{FFD21E}
\definecolor{webblue}{HTML}{0000FF}

\title{Towards Collaborative Intelligence: A Roadmap of Multi-Agent Collaboration}

\author[*]{Yuanyu Fu}
\author[*]{Ruicheng Ma}
\author{Yuyuan Feng}
\author{Nanqing Wang}
\author{Chenyang Wang}
\author{Changrui Zhang}
\author{Haoyu Dou}
\author{Yilin Xiao}
\author{Juan Chen}
\author{Jiapu Wang}
\author{Cunquan Qu}
\author{Qi Wang}
\author{Xin Wang}
\author{Xiao Huang}
\author[\dag]{Qinggang Zhang}
\author[\dag]{Yi Chang}
\contribution[*]{Equal Contribution}
\contribution[\dag]{Corresponding Authors}

\correspondence{\email{\{fuyy111,ruicheng.ma\}@hotmail.com;\{qinggangzhang,yichang\}@jlu.edu.cn}}

\abstract{

Large Language Model (LLM)-based agents face persistent limitations on complex, long-horizon tasks, including bounded context windows, narrow reasoning trajectories, and limited self-correction. Multi-agent systems address these limitations through collaborative intelligence, defined as the system-level capability to solve complex tasks via specialized roles, parallel exploration, and cross-verification. However, achieving effective collaboration requires careful organizational design and runtime coordination to mitigate communication overhead, state inconsistency, and cascading error propagation. This paper presents a systematic review of collaborative intelligence in LLM-based multi-agent systems, providing a comprehensive overview of its foundations, key mechanisms, and future directions. Specifically, we first introduce the fundamental concepts of individual intelligence, multi-agent systems, and collaborative intelligence, establishing the basis for understanding multi-agent collaboration. We then examine three interconnected aspects of collaborative intelligence: (i) \textbf{Collaborative Organization}, which examines how agents are organized through system architectures, collaborative patterns, and interaction modes; (ii) \textbf{Runtime Coordination}, which investigates how collaboration is executed through organization selection, inter-agent communication, and runtime state management; and (iii) \textbf{System Evolution}, which explores how execution feedback drives the evolution of individual agents, collaborative systems, and the policies governing their continuous improvement. These aspects provide a comprehensive view of how multi-agent systems are structured, coordinated, and continuously improved. Beyond these core aspects, we identify major challenges that constrain the development of collaborative intelligence, and discuss promising directions for future research. We further review existing datasets and benchmarks, organizing them according to their evaluation targets to highlight how current resources assess task performance, collaboration, communication, and system evolution. Finally, we examine the applications of multi-agent collaboration across a range of domains, illustrating its potential in complex, knowledge-intensive, and real-world tasks. Through this structured overview, this paper aims to provide a structured understanding of the development of collaborative intelligence and inform the design of more effective, reliable, and evolvable multi-agent systems. All the related resources are collected for the community at \textcolor{blue}{\url{https://github.com/DEEP-JLU/Awesome-Multi-Agent-Collaboration}}.

}

\begin{document}
\maketitle
\newpage
\tableofcontents
\newpage



\begin{figure}[t]
    \centering
    \includegraphics[width=\linewidth]{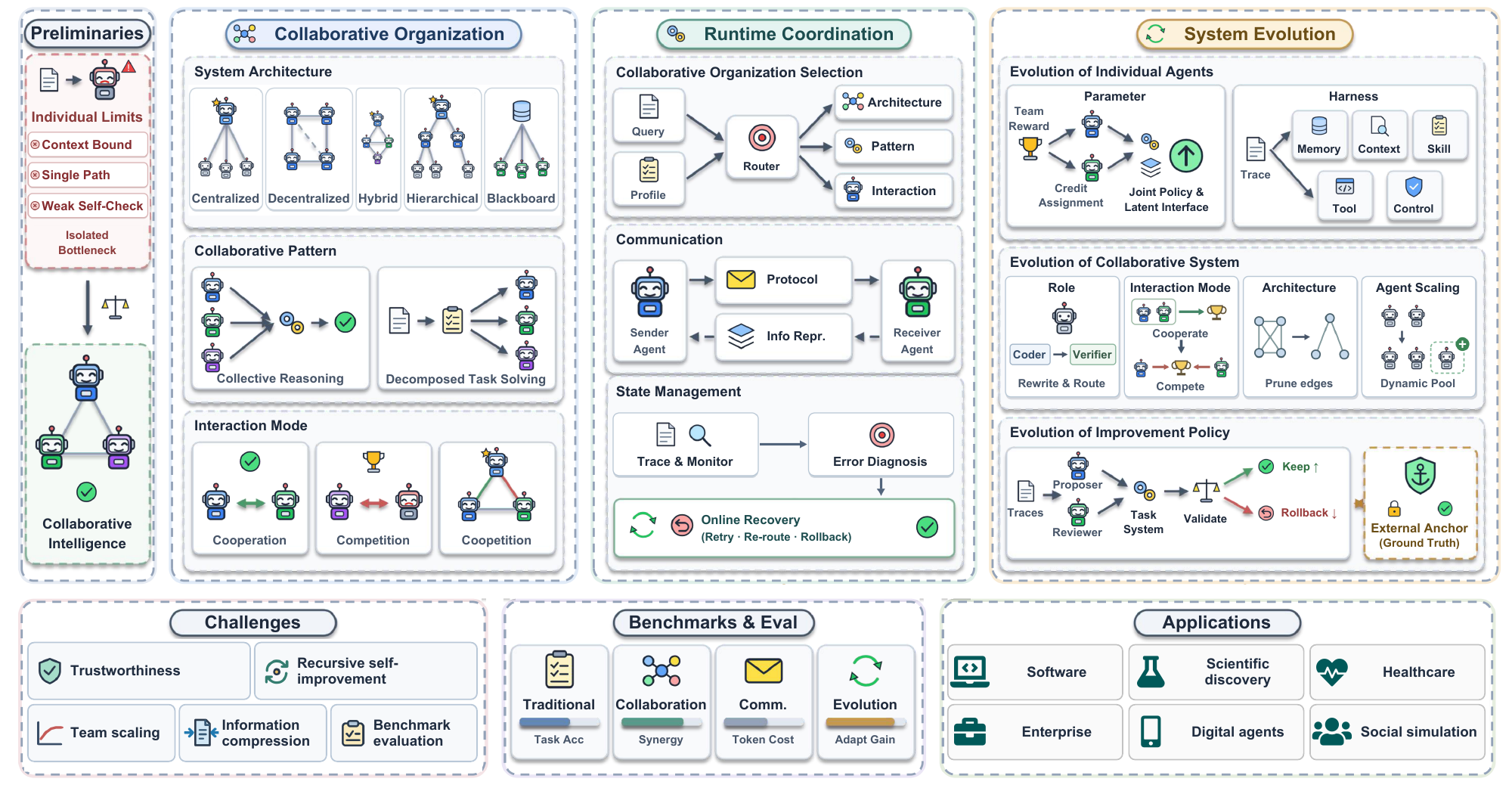}
    \caption{\textbf{Overview of Collaborative Intelligence}. Collaborative intelligence emerges across three interconnected dimensions: Collaborative Organization, Runtime Coordination (execution), and System Evolution. Collaborative Organization specifies how LLM agents are structured across system architectures, collaborative patterns, and interaction modes. Runtime Coordination operationalizes these structures through collaborative organization selection, inter-agent communication, and runtime state management. System Evolution leverages execution feedback to adapt individual agents, collaborative systems, and improvement policies. The lower panels summarize open challenges, benchmark categories, and application domains.}
    \label{fig:collaborative-intelligence-survey-overview}
\end{figure}

\section{Introduction}
\label{sec:introduction}

Large language models (LLMs) enable autonomous agents that integrate reasoning, tool use, memory, and environmental feedback to execute multi-step tasks.
However, in complex workflows such as software engineering, financial analysis, and scientific discovery, tasks require heterogeneous expertise, interdependent decisions, and cross-stage verification.
In scientific discovery, for example, literature synthesis constrains experimental design and result interpretation across dependent stages.
On such long-horizon tasks, individual agents encounter fundamental limitations, including degraded context utilization, narrow reasoning trajectories, and limited self-correction.
Addressing these limitations shifts research focus from scaling individual models to building \emph{collaborative intelligence}.
Collaborative intelligence refers to the system-level capability of a multi-agent system (MAS) to solve complex tasks through specialized roles, parallel exploration, and cross-verification~\cite{fengGraphEngineeringEra2026}.

Realizing collaborative intelligence requires specialized agents to exchange evidence and integrate interdependent contributions.
Recent studies pursue this goal through diverse coordination architectures, structured communication protocols, and feedback-driven evolution loops.
Existing surveys have reviewed autonomous single-agent architectures~\cite{wangSurveyLargeLanguage2024,xiRisePotentialLarge2025}, general LLM-based multi-agent pipelines~\cite{guoLargeLanguageModel2024}, collaboration mechanisms~\cite{tranMultiAgentCollaborationMechanisms2025}, and multi-agent social interactions~\cite{masreview_J02}.
Collectively, these studies establish foundational system designs and demonstrate empirical gains over single-agent baselines across diverse domains~\cite{masreview_A03,masreview_E07}.

Despite these empirical gains, poorly coordinated teams frequently incur heavy communication overhead, state inconsistency, and cascading error propagation~\cite{fengGraphEngineeringEra2026}.
Explaining when multi-agent coordination outperforms individual execution and how systems improve reliably remains difficult because three gaps persist in the literature.
\textbf{(i)} Prior surveys categorize system architectures, collaborative patterns, and interaction modes primarily as static taxonomies. They neither establish when collaborative intelligence surpasses individual intelligence (the standalone capability of a single agent) nor explain how organizational structure translates into runtime execution.
\textbf{(ii)} Current syntheses focus largely on fixed workflows for isolated tasks. They leave unexamined how internal and external execution feedback drives adaptation across model parameters, agent harnesses, team organization, and improvement policies.
\textbf{(iii)} Existing evaluations emphasize final task outcomes over collaborative processes. Research on process-level benchmarks and on the security and governance risks of recursive self-improvement (wherein systems modify their own update and evaluation rules) remains fragmented.

This survey synthesizes collaborative intelligence across three dimensions: Collaborative Organization, Runtime Coordination, and System Evolution (Figure~\ref{fig:collaborative-intelligence-survey-overview}).
Specifically, we first formalize individual intelligence, multi-agent systems, and collaborative intelligence, establishing a budget-matched criterion to evaluate collaboration gain against the strongest single agent.
Building on this foundation, we organize structural design choices across system architectures, collaborative patterns, and interaction modes.
We then trace how organizational choices translate into reliable runtime execution through collaborative organization selection, inter-agent communication, and runtime state management.
Finally, we analyze how execution feedback drives system evolution across individual agents, team organization, and externally evaluated improvement policies, followed by open challenges, benchmarks, and domain applications.

\begin{figure*}[t]
    \centering
    \includegraphics[width=1\linewidth]{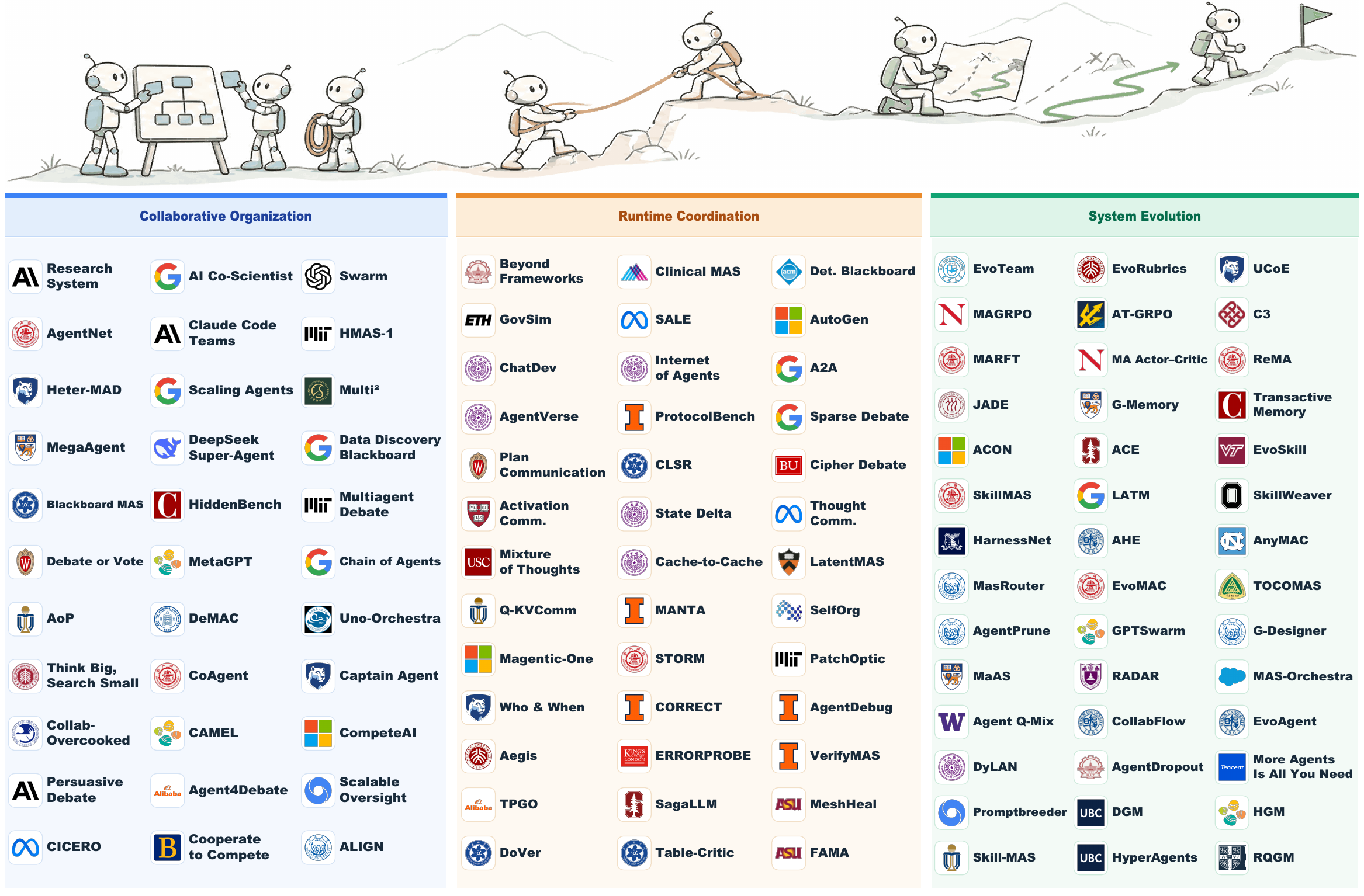}
    \caption{\textbf{Representative Methods}. Representative studies are organized across three dimensions: (i) how agents structure collaboration, (ii) how teams coordinate runtime execution, and (iii) how execution feedback drives their evolution.}
    \label{fig:representative-studies}
\end{figure*}

The remainder of this survey is organized as follows:
\begin{itemize}
\item Section~\ref{sec:preliminaries} establishes the foundations of individual intelligence, multi-agent systems, and collaborative intelligence, clarifying when collaboration overcomes individual limitations and when coordination overhead outweighs collaborative gains.

\item Section~\ref{sec:model2individual} systematizes the organization of collaborative intelligence through five system architectures, two collaborative patterns (collective reasoning and decomposed task solving), and three interaction modes (cooperation, competition, and coopetition).

\item Section~\ref{sec:ci-strategy-implementation} examines runtime coordination through collaborative organization selection, information representations and communication protocols, and state management across three operational stages: state monitoring, error diagnosis, and failure recovery.

\item Section~\ref{sec:self-evolution-direction} analyzes feedback-driven evolution across three levels: individual agents, including model parameters and agent harnesses; collaborative systems, encompassing roles, interaction modes, architectures, and scaling; and improvement policies guided by external evaluation criteria.

\item Section~\ref{sec:challenges} identifies five major challenges: trustworthiness and attribution of collaboration gains, cumulative drift and security risks in recursive self-improvement, team scaling limits, communication overhead and information loss under compression, and fair evaluation.

\item Section~\ref{sec:benchmarks-datasets-evaluation} categorizes existing benchmarks and datasets into four groups according to their primary evaluation targets: domain task outcomes, multi-agent collaboration, inter-agent communication, and multi-agent evolution.

\item Section~\ref{sec:applications} surveys six application domains: software engineering and IT operations; scientific discovery and laboratory automation; healthcare and clinical support; enterprise workflows and digital organizations; general-purpose digital agents and personal automation; and social and economic simulation.
\end{itemize}


\providecommand{\surveyfull}{\textcolor{green!50!black}{\ding{51}}}
\providecommand{\surveypart}{\textcolor{orange!85!black}{\ensuremath{\circ}}}
\providecommand{\surveynone}{\textcolor{gray}{--}}

\section{Preliminaries}
\label{sec:preliminaries}

In this section, we define individual intelligence, multi-agent systems, and collaborative intelligence, and examine when collaboration yields net performance gains. Agents built on LLMs are constrained by degraded context utilization, weak self-correction without external feedback, and narrow coverage along a single reasoning trajectory. Collaboration can help when the relevant information exceeds what one agent can use effectively, when agents can pursue separate lines of inquiry in parallel, or when an answer requires independent verification. When a task is highly sequential, when subtasks are tightly coupled, or when a single agent already possesses sufficient standalone capability, additional agents primarily introduce coordination overhead and new failure modes.

\subsection{Individual Intelligence}
\subsubsection{Components of an Individual Agent}
Since multi-agent systems are composed of interacting individual agents, understanding the core components of a single agent is essential before analyzing collaborative intelligence. Individual intelligence refers to the problem-solving capability of an individual agent, a system that uses an LLM as its decision core, perceives its environment, calls tools, and acts continuously over multiple steps. Feng et al. abstract an individual agent as a foundation model and a harness organized by an iterative loop~\cite{fengGraphEngineeringEra2026}:
\begin{equation}
  \label{eq:individual-agent}
  \mathcal{A}_{i}=\operatorname{Loop}\left(\mathcal{F}_{i}, \mathcal{H}_{i} ; s_{i}^{t}\right)
\end{equation}
Here, $\mathcal{F}_i$ is the foundation model of agent $i$, responsible for understanding, reasoning, planning, and generation; $\mathcal{H}_i$ is the harness, providing interfaces for context, memory, tools, and runtime governance; $s_i^t$ is the runtime state of agent $i$ at time $t$; and $\operatorname{Loop}$ denotes the iterative cycle that perceives, reasons, acts, and updates the state~\cite{fengGraphEngineeringEra2026}.

Agents' capabilities are determined jointly by the model and external components. Wang et al. divide an LLM agent into four modules: profile, memory, planning, and action~\cite{wangSurveyLargeLanguage2024}. Xi et al. divide it into brain, perception, and action~\cite{xiRisePotentialLarge2025}. Sumers et al. draw on cognitive architectures to characterize language agents by modular memory, an action space, and a decision procedure~\cite{sumersCognitiveArchitecturesLanguage2024}. Across these taxonomies, core reasoning and decision procedures map onto $\mathcal{F}_i$ in Eq.~(\ref{eq:individual-agent}), whereas profiles, memories, perception interfaces, and tool harnesses map onto $\mathcal{H}_i$; consequently, the same foundation model paired with different harness configurations can exhibit markedly different behaviors~\cite{wangSurveyLargeLanguage2024}. Training further strengthens these capabilities: agentic reinforcement learning optimizes planning, tool use, and memory~\cite{ZhangAgenticRL2026}.

\subsubsection{Fundamental Limitations of Individual Intelligence}

Despite the growing capabilities of LLM-based agents, individual intelligence remains constrained by three fundamental limitations:

\textbf{(i) Degraded context utilization.} The effective use of contextual information remains a fundamental constraint on individual agents, even as the context windows of LLMs continue to expand. Liu et al.~\cite{liu2024lost} demonstrated that model performance in multi-document question answering is sensitive to the position of relevant information, with substantial degradation when answer-bearing documents are placed in the middle of the input. This limitation becomes particularly pronounced as task complexity increases. In batch clinical decision tasks, for instance, single-agent accuracy decreased from 73.1\% to 16.6\% as the number of concurrent tasks increased from 5 to 80~\cite{masreview_E07}.

\textbf{(ii) Limited self-correction.} Individual agents exhibit limited ability to identify and rectify their own errors in the absence of external feedback. Empirical studies have shown that intrinsic self-correction often fails to improve initial responses and can even introduce additional errors~\cite{HuangSelfCorrect2024}. Moreover, agents tend to adhere to their initial judgments, limiting their ability to reconsider existing assumptions and generate alternative solutions~\cite{liangEncouragingDivergentThinking2024}. Confirming that reliable self-correction depends on external supervision rather than intrinsic prompting alone, Kumar et al.~\cite{KumarSCoRe2025} demonstrated that multi-turn reinforcement learning with correctness-based rewards increased self-correction accuracy gains by 15.6 percentage points on MATH.

\textbf{(iii) Narrow solution-space coverage.} Individual agents operating along a single reasoning trajectory provide limited coverage of the potential solution space, restricting their ability to explore alternative hypotheses, reasoning strategies, and information sources. Li et al.~\cite{liMoreAgentsAll2024} demonstrated that aggregating multiple independently sampled responses through voting consistently improves performance as the number of samples increases. These findings highlight the limitations of relying on a single reasoning trajectory for complex problem solving.

\input{figure/figure3}

\subsection{Collaborative Intelligence}
\subsubsection{Multi-Agent System}
Overcoming the context, self-correction, and exploration bottlenecks of a single agent motivates a shift from isolated execution to multi-agent collaboration. A multi-agent system consists of autonomous agents that interact in a shared environment. Each agent holds only part of the information or capability, so the agents complete tasks through communication and coordination~\cite{tranMultiAgentCollaborationMechanisms2025,guoLargeLanguageModel2024}. Feng et al. represent the system at time $t$ as~\cite{fengGraphEngineeringEra2026}
\begin{equation}
  \label{eq:mas}
  \mathcal{S}^{t}=\left(\mathbb{A}^{t}, \mathcal{R}^{t}, \mathcal{E}^{t}, \boldsymbol{\Pi}^{t}, \mathbf{x}^{t}\right),
\end{equation}
Here, $\mathbb{A}^{t}$ denotes the team of agents defined by Eq.~(\ref{eq:individual-agent}); $\mathcal{R}^{t}$ denotes shared resources such as tools, memory, knowledge bases, and verifiers; $\mathcal{E}^{t}$ is the external environment that the system perceives and acts upon; $\boldsymbol{\Pi}^{t}$ is the coordination mechanism determining how tasks are allocated, information is exchanged, results are integrated, and failures are handled; and $\mathbf{x}^{t}$ is the system-level runtime state, which differs from an individual agent's state $s_{i}^{t}$~\cite{fengGraphEngineeringEra2026}. Depending on goal alignment, agents may cooperate, compete, or negotiate~\cite{masreview_J02}.

\subsubsection{Multi-Agent Collaboration}
While the formulation above defines the core components of a multi-agent system, solving complex tasks requires coordinated execution across agents. Multi-agent collaboration is the process by which two or more agents working on the same task exchange intermediate results and use them to coordinate their next actions. Agents may undertake different subtasks and exchange information through direct messages or by reading from and writing to a shared workspace. The coordination mechanism $\boldsymbol{\Pi}^t$ in Eq.~(\ref{eq:mas}) governs which agents interact and how their contributions are used. Equation~(\ref{eq:collab-channel}) describes one such interaction.
\begin{equation}
  \label{eq:collab-channel}
  y_j = c_j\!\left((u_i)_{i\in I_j}\right).
\end{equation}
Here, $I_j$ indexes the agents participating in interaction $j$, and $u_i$ denotes the intermediate result contributed by agent $\mathcal{A}_i$ from Eq.~(\ref{eq:individual-agent}), such as a proposed solution, an execution result, or review feedback. The collaboration channel $c_j$ specifies how participants share or aggregate these results. The interaction produces $y_j$, which can guide another agent's next action or serve as the team's final output. For instance, a coding agent may submit an implementation for peer review and subsequently revise it based on the returned critique.

We define \textbf{collaborative intelligence} as the system-level capability to solve complex, long-horizon tasks through collaboration among agents. To assess how this capability translates into performance on a given task, we compare the team with its strongest member acting alone. Let $U(\cdot; \tau, B)$ denote performance (e.g., success rate or accuracy) on task $\tau$ under a matched total resource budget $B$ (such as total tokens, tool calls, or monetary cost), allocated identically to the team and to each standalone agent. We define the team's performance gain as
\begin{equation}
  \label{eq:collab-intelligence}
  \Delta_{\mathrm{CI}}(\mathcal{S}; \tau, B) = U(\mathcal{S}; \tau, B) - \max_{\mathcal{A}_i \in \mathbb{A}} U(\mathcal{A}_i; \tau, B).
\end{equation}
A positive $\Delta_{\mathrm{CI}}$ indicates that the team outperforms its strongest member on that task under the matched budget, whereas a zero or negative value indicates that the team matches or falls below that baseline, respectively. To assess how much exchanging intermediate results contributes to performance, one can also compare the team with the same set of agents working independently under an identical total budget and aggregation rule.

Realizing these collaborative gains in practice depends on how subtasks and state are coupled: different forms of dependency give rise to different collaboration problems. As formalized in Sections~\ref{sec:model2individual} and~\ref{sec:ci-strategy-implementation}, precedence dependencies govern task decomposition and workflows, output transfers require explicit handoff protocols, and shared workspaces or blackboards require coordinated state management. Tran et al. define a collaboration channel as a combination of participants, collaboration type, organizational structure, and collaboration strategy~\cite{tranMultiAgentCollaborationMechanisms2025}.

\subsection{When Collaboration Yields Net Gains: Individual versus Collaborative Intelligence}
\begin{figure}[t]
    \centering
    \includegraphics[width=\linewidth]{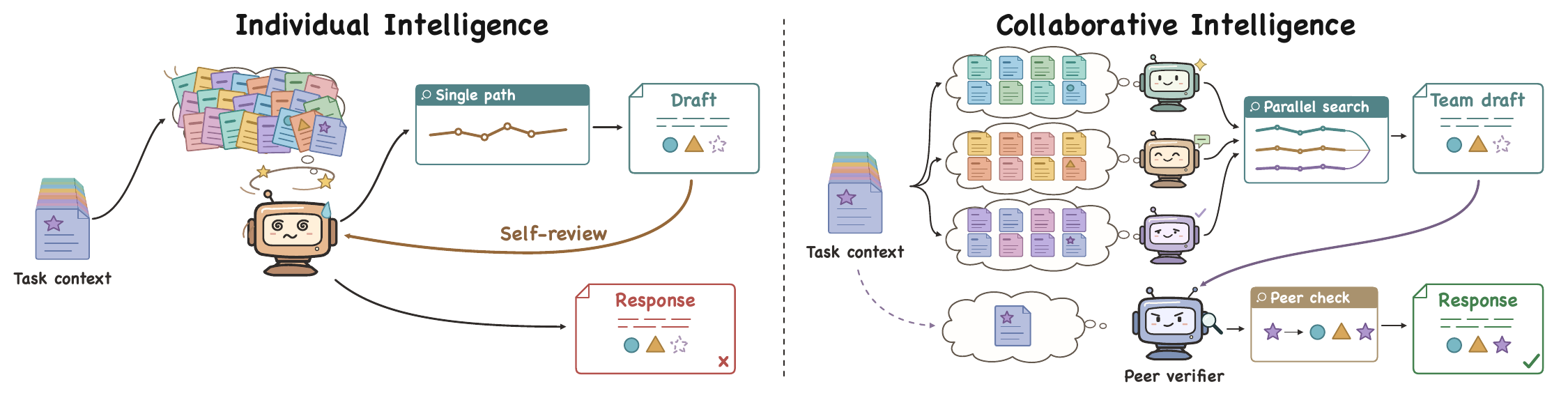}
    \caption{\textbf{Individual Intelligence vs Collaborative Intelligence}. Comparison between Individual Intelligence and Collaborative Intelligence through task division, parallel exploration, and independent verification.}
    \label{fig:individual-agent-vs-multi-agent-system}
\end{figure}
With collaborative intelligence formalized, a central question is when multi-agent collaboration outperforms an individual agent under the same resource budget. Figure~\ref{fig:individual-agent-vs-multi-agent-system} illustrates three ways a team can address an individual agent's limits: dividing the input, exploring in parallel, and assigning verification to a peer. Whether these choices improve performance depends on the cost of coordination. When an individual agent cannot make effective use of all the information in a long input, splitting the work reduces the amount of context each worker must handle. This partitioning is effective when workers can process disjoint input segments independently while preserving the evidence required for final synthesis. In a batch of 80 clinical tasks, assigning one worker to each task yielded 65.3\% pooled accuracy, compared with 16.6\% when a single agent handled the entire batch~\cite{masreview_E07}.

An agent revising its own answer may carry forward the assumption that led to an error. A separate verifier can catch that error by consulting evidence the generator missed or using a different method to check the result. For selecting among candidate answers, the gains from further discussion can be modest. In the experiments of Choi et al., majority voting on the initial answers captured most of the gains attributed to multi-agent debate~\cite{choiDebateVoteWhich2025}.

Parallel search can cover more solutions or information sources than a single reasoning trajectory when agents can pursue separate leads and combine their findings with little coordination. With matched token budgets, a centralized multi-agent system in the experiments of Kim et al.~\cite{masreview_A03} scored 80.8\% above the single-agent baseline on Finance Agent, where agents could analyze revenue, costs, and market conditions separately. On PlanCraft, each action changes the state that later actions depend on, so coordination draws on the budget for tracking state and checking constraints. Every multi-agent configuration tested on PlanCraft scored below the single-agent baseline, with a maximum decline of 70.0\%~\cite{masreview_A03}.

Beyond task structure, the choice of collaboration method directly affects both outcomes and costs. Comparing agent governance, participation control, interaction pattern, and dialogue history management, Wang et al. found that centralized governance, instructor-selected speakers, ordered interaction, and instructor-curated context achieved the most favorable trade-off between accuracy and cost~\cite{masreview_C01}.

Multi-agent collaboration yields net utility when it mitigates a specific single-agent bottleneck and its performance gains outweigh coordination overhead. Partitioning long inputs or workloads helps when workers can process disjoint segments independently and aggregation preserves decision-relevant evidence. An independent verifier adds value when it consults overlooked evidence or validates results via a distinct procedure. Parallel exploration broadens solution coverage when agents pursue separate hypotheses at modest aggregation cost. As summarized in Figures~\ref{fig:representative-studies} and~\ref{fig:taxonomy}, the following sections examine how collaborative intelligence is organized (Section~\ref{sec:model2individual}), operationalized during runtime execution (Section~\ref{sec:ci-strategy-implementation}), and evolved through feedback (Section~\ref{sec:self-evolution-direction}).


\section{Organizing Multi-Agent Collaboration: Architectures, Patterns, and Interaction Modes}
\label{sec:model2individual}

\begin{figure}[t]
    \centering
    \includegraphics[trim=0bp 37bp 0bp 0bp,clip,width=1\linewidth]{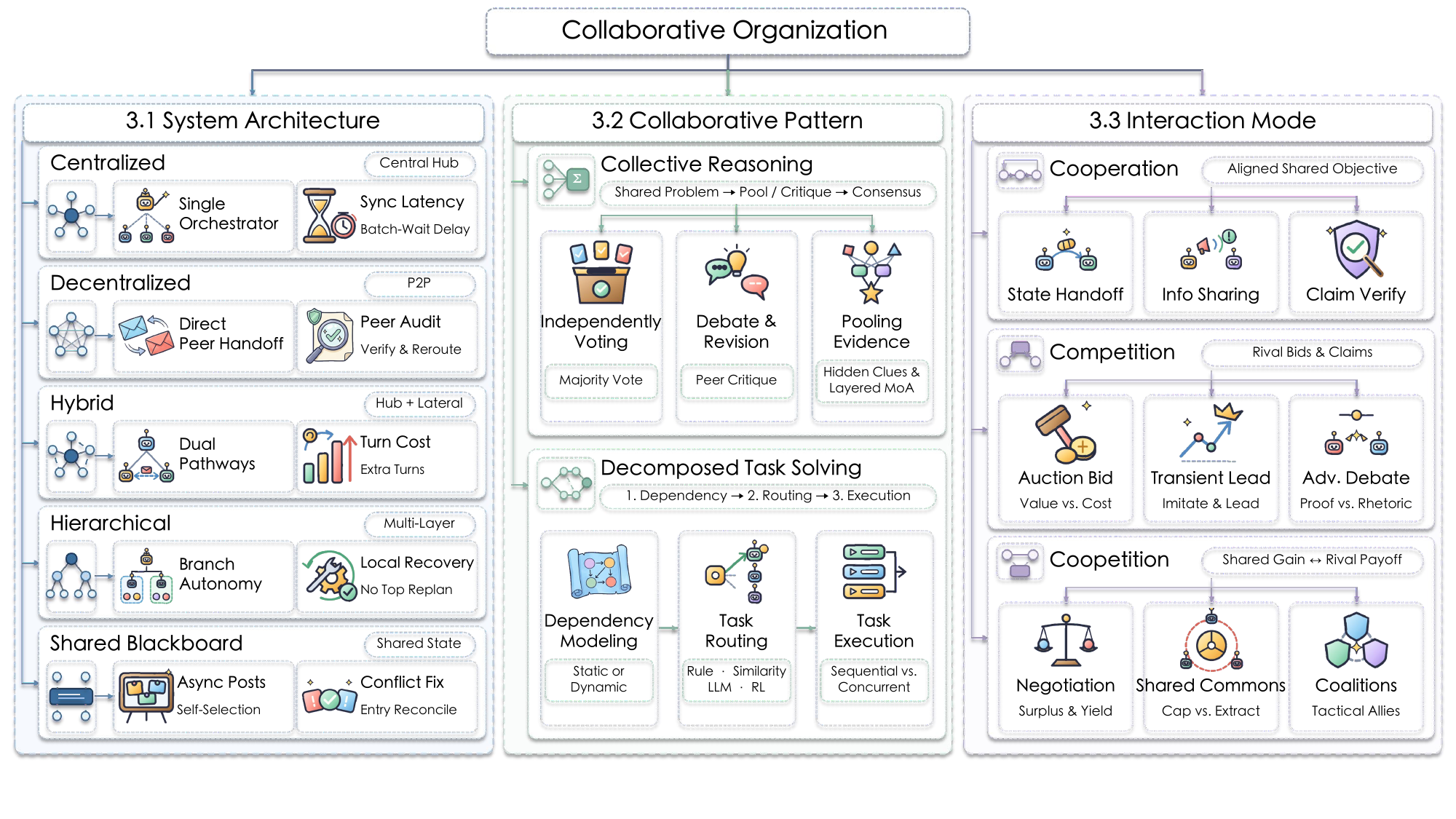}
    \vspace{-5mm}
    \caption{\textbf{Collaborative Organization}. This figure presents a structured taxonomy of multi-agent organization, covering three key dimensions: system architectures, collaborative patterns, and interaction modes.}
    \label{fig:collaborative-organization}
\end{figure}

In this section, we examine how collaborative intelligence, defined as the system-level capability of a multi-agent system to solve complex, long-horizon tasks through collaboration among agents, takes shape across organizational forms. In such tasks, members process distinct portions of task-relevant information, explore alternative solutions, or cross-verify one another's outputs, feeding evidence, intermediate results, and feedback into subsequent decisions and actions. Figure~\ref{fig:collaborative-organization} summarizes these organizational choices. Section~\ref{sec:system-architecture} analyzes five \textbf{system architectures} that govern task assignment and the routing of intermediate findings across members. Section~\ref{sec:collaborative-pattern} contrasts two \textbf{collaborative patterns} (collective reasoning and decomposed task solving): the former aggregates judgments and evidence toward a shared question, whereas the latter models task dependencies, assigns subtasks to capable specialists, and integrates their outputs. Section~\ref{sec:interaction-mode} examines three \textbf{interaction modes} (cooperation, competition, and coopetition), showing how relationships among agents structure joint execution, adversarial evaluation, and resource or payoff negotiation.

\subsection{System Architecture}\label{sec:system-architecture}

To prevent uncoordinated actions and excessive communication overhead, multi-agent systems require an explicit system architecture. Specifically, this architecture determines who holds decision-making authority and which agents can communicate with one another.

Broadly, existing systems fall into five architectural paradigms:
\textbf{(i) Centralized architecture.} A single orchestrator assigns subtasks and mediates all inter-worker communication~\cite{masreview_A03}.
\textbf{(ii) Decentralized architecture.} Central control is removed so that peer agents negotiate and transfer work directly~\cite{openaiSwarmEducationalFramework,agentnet}.
\textbf{(iii) Hierarchical architecture.} Execution is coordinated through delegated authority, with upper-level agents setting subgoals and lower-level agents directing execution within each branch~\cite{masreview_C01,ParkMulti2026}.
\textbf{(iv) Shared-blackboard architecture.} Handoffs are mediated through a common task state, where one agent posts requests or partial results and another acts on those entries~\cite{salemiLLMBasedMultiAgentBlackboard2025}.
\textbf{(v) Hybrid architecture.} Two coordination pathways are combined, pairing central task assignment and result synthesis with direct lateral coordination among workers~\cite{zhang2025swarmagentic,song2026webswarm}.

\subsubsection{Centralized Architecture}
\label{sec:foundation-models}

When complex tasks require unified decision-making and controlled communication, both authority and information exchange are often consolidated in a single entity. In a centralized architecture, a single orchestrator assigns subtasks, aggregates intermediate outputs, and determines subsequent system actions~\cite{langgraph2026}. In a star topology, evidence from one worker reaches another through the orchestrator~\cite{masreview_A03}. AutoGen's group chat manager, for example, selects the next speaker and broadcasts its response to the other participants~\cite{wuAutoGenEnablingNextgen2024}.

Centralized oversight enables the orchestrator to evaluate progress across parallel branches against the global objective. In Magentic-One, the orchestrator tracks subtasks and execution status and revises the overall plan after repeated stalls. When researchers retained the same specialist agents but replaced the orchestrator with a simplified variant lacking full progress records, task completion on the GAIA validation set dropped by 31\%~\cite{fourney2024magenticone}.

Centralized control also governs computational allocation across queries of varying complexity. Symphony dispatches coding agents to eligible issues as execution slots become available~\cite{openai2026symphony}. An early version of Anthropic's research system occasionally spawned 50 workers for a straightforward query, prompting developers to scale team size according to query structure. Simple factual lookups required a single worker, whereas multi-faceted comparisons deployed parallel investigators across distinct dimensions; after synthesizing initial reports, the orchestrator commissioned targeted follow-up searches for unresolved questions~\cite{hadfieldHowWeBuilt2025}.

Before execution begins, centralized delegation allows the orchestrator to partition search scope and prevent redundant exploration. In an early deployment of Anthropic's research system examining semiconductor shortages, one worker investigated the 2021 automotive chip shortage while two others independently duplicated searches on 2025 supply chains. To address this overlap, the authors instructed the orchestrator to specify the objective, scope, and expected output of each assignment~\cite{hadfieldHowWeBuilt2025}. The choice of worker can also depend on the assignment. CoAct-1 routes subtasks to a GUI operator or a programmer~\cite{song2026coact1}, while AOrchestra creates a worker with the context, tools, and model selected for that subtask~\cite{ruan2026aorchestra}.

Once execution is underway, however, routing all intermediate updates through a central hub introduces synchronization latency. In Anthropic's synchronous implementation, workers lack direct channels to notify peers of newly discovered clues during an active search. Consequently, the orchestrator must await completion of the entire batch before redirecting any worker in response to emerging evidence~\cite{hadfieldHowWeBuilt2025}.

Centralized aggregation delivers clear gains when a decision requires synthesizing distinct evidence streams from multiple specialists, yet it incurs avoidable overhead when local context already suffices for the next action. In a PlanCraft task, a single worker had direct access to the recipe, inventory state, and material placement actions. Delegating recipe lookup and inventory inspection to separate workers introduced extra handoffs while supplying the crafting agent with no additional information~\cite{masreview_A03}.

Finally, the orchestrator governs task termination and global verification. In Magentic-One, premature termination occurred when the orchestrator declared completion while required task conditions remained unverified, making insufficient verification the second most frequent failure mode in the authors' error analysis~\cite{fourney2024magenticone}. Complete worker responses therefore require explicit validation against the original task specifications before the system halts. AutoML-Agent verifies intermediate results in stages and uses the results of those checks to guide code generation~\cite{trirat2024automl}.

\subsubsection{Decentralized Architecture}\label{sec:decentralized-arch}

Relying on a single orchestrator, however, introduces communication latency and restricts direct peer interaction. A decentralized architecture eliminates this central intermediary, allowing peer agents to communicate directly and self-organize task coordination~\cite{masreview_A03,wan2026dawn,xiong2025soan,dochkina2026drop,rcm2026,qian2025scaling}. Under direct handoff mechanisms, the active agent selects its own successor based on local progress~\cite{openaiSwarmEducationalFramework}. In peer debate, agents challenge one another's reasoning and revise their conclusions across fixed participants and rounds~\cite{li-etal-2024-improving-multi}. AgentNet extends decentralized control to dynamic work partitioning: upon receiving a task, an agent completes it directly, forwards it to a better-qualified peer, or executes the portion aligned with its expertise and delegates the remainder~\cite{agentnet}.

Direct handoff protocols determine how much upstream context transfers to the next agent. In Swarm, the receiving agent operates under its own role instructions while inheriting the full conversation history~\cite{openaiSwarmEducationalFramework}. By contrast, AgentNet minimizes context transfer during task splitting by forwarding only completed subtask outputs while retaining the decomposition rationale locally~\cite{agentnet}. Although this design mitigates context overload for the recipient, withholding the upstream splitting rationale limits the recipient's visibility into prior task-partitioning decisions.

Decentralized systems also regulate communication topology by adjusting how many peers each agent consults. AgentNet updates edge weights between agents from historical collaboration outcomes and periodically prunes low-weight connections~\cite{agentnet}. In a six-agent GPT-3.5 debate on GSM8K, Li et al. compared sparse and dense communication patterns: agents consulting two peers per round matched the 84.5\% mean accuracy of agents reading all five peers while reducing input token consumption by 43.6\%~\cite{li-etal-2024-improving-multi}.

Peer oversight further supports runtime fault mitigation when an agent remains responsive but produces degraded outputs. In MeshHeal, domain-relevant peers audit each response and replace defective answers before downstream agents incorporate them, while persistent negative reviews redirect future task routing~\cite{masreview_E06}. Peer verification thus pairs immediate output correction on the current task with long-term routing adaptation across subsequent assignments.

\subsubsection{Hierarchical Architecture}\label{sec:hierarchical-arch}

While decentralized coordination lacks unified global direction, concentrating all decision-making in a single orchestrator limits scalability on large multi-step tasks. A hierarchical architecture bridges this gap by distributing control across multiple levels of authority, where upper-level agents formulate subgoals and lower-level agents determine how to execute them. Mere instruction forwarding leaves assignment authority centralized at the top. Genuine hierarchical coordination requires branch-level autonomy, enabling intermediate managers to decompose assigned subgoals and delegate subtasks to subordinate agents.

Recent systems implement this multi-level delegation across distinct granularities. In DeepSeek's Super-agent prototype, a main session dispatches assignments to workers, each of which can spawn subagents within its designated scope~\cite{DeepseekaiDshsuperagentprototypeMore}. Multi\textsuperscript{2} separates planning and control across temporal scales, pairing an upper-level subgoal generator with a lower-level action executor~\cite{ParkMulti2026}. Similarly, MegaAgent empowers branch managers to subdivide complex assignments and dynamically recruit subordinate agents for each component~\cite{wangMegaAgentLargescaleAutonomous2025}.

Hierarchical delegation also localizes error recovery when low-level actions fail. In a TextCraft task within Multi\textsuperscript{2}, an executor attempting to craft an item detects missing materials, retains the active subgoal, gathers the required resources, and retries crafting before returning control to the upper-level planner upon completion~\cite{ParkMulti2026}. Isolating local execution recovery at the lower level preserves global plan stability and avoids costly top-level replanning for routine operational failures.

At the same time, upper-level decomposition strictly bounds the investigative coverage of subordinate agents. In multi-hop search, subordinate retrievers may answer every delegated sub-question accurately yet fail to surface decisive evidence omitted from the initial decomposition. Holding the final answer generator constant across five multi-hop question-answering benchmarks, Cai et al. independently varied decomposition and retrieval model capacity: strengthening the decomposition model raised exact-match accuracy by approximately 11 percentage points, whereas strengthening the retrieval model yielded only approximately 2.6 percentage points~\cite{cai2026think}. System performance in hierarchical search therefore depends disproportionately on upper-level problem formulation.

\subsubsection{Shared-Blackboard Architecture}

When it is unclear beforehand which agent holds relevant information or should act next, fixed communication links and top-down assignments become ineffective. In a shared-blackboard architecture, agents coordinate asynchronously through a common workspace that stores evolving task state. Contributors post requests or intermediate results to the board, where subsequent agents read relevant entries, perform specialized processing, and write updated outputs back for downstream consumption~\cite{salemiLLMBasedMultiAgentBlackboard2025,hanExploringAdvancedLLM2025,zhang2026patchboard,cho2026agentroom,na2026dca}.

Posting open task descriptions allows specialists to self-select based on local knowledge of their data sources. In the data discovery system of Salemi et al., a central agent posts data requirements, and file-owning agents independently assess whether their holdings satisfy the query. In a representative case, this blackboard mechanism retrieved the file containing the exact requested score, whereas a centrally assigned search erroneously selected a similarly named metric from another file~\cite{salemiLLMBasedMultiAgentBlackboard2025}.

Because multiple agents write asynchronously to the same workspace, resolving conflicting entries is essential for downstream reliability. In the blackboard framework of Han and Zhang~\cite{hanExploringAdvancedLLM2025}, a designated monitor detects contradictory entries on the board and convenes their authors in a private workspace to reconcile the discrepancy before each posts a revised entry to the public board. Separating conflict resolution from the public workspace keeps shared state clean and prevents downstream agents from acting on unverified contradictions.

Opportunistic volunteering nonetheless incurs inspection overhead, as every file agent must evaluate each posted request for relevance~\cite{salemiLLMBasedMultiAgentBlackboard2025}. When subtask ordering is known in advance, deterministic scheduling avoids this broadcast cost by invoking specialists sequentially. In the deterministic blackboard pipeline of Bass~\cite{bassDeterministicBlackboardPipelines2026}, each specialist produces a predefined deliverable, reading from and updating the blackboard in a fixed order. Opportunistic volunteering and deterministic scheduling thus represent two distinct control regimes operating over the same shared-state medium.

\subsubsection{Hybrid Architecture}\label{sec:hybrid-arch}

Centralized and hierarchical architectures restrict horizontal exchange, whereas decentralized and blackboard designs lack a global orchestrator; yet certain tasks require both unified oversight and direct peer interaction. A hybrid architecture satisfies both needs by integrating two complementary coordination pathways to combine global synthesis with local peer verification. In the configuration evaluated by Kim et al., an orchestrator assigns tasks and collects final reports while workers consult peers directly to verify intermediate evidence prior to reporting~\cite{masreview_A03}. Passive artifact distribution differs fundamentally from active lateral coordination. In MetaGPT, a predefined software workflow dictates execution order while a shared message pool routes intermediate artifacts to subscribed roles~\cite{hong2024metagpt}. Subscriptions govern passive information delivery, whereas a true hybrid architecture provides a lateral channel through which workers actively coordinate or adjust their ongoing actions~\cite{coordinationdof2026,zhang2025swarmagentic,song2026webswarm,feng2026heterogeneous}.

Lateral channels also support adversarial hypothesis testing during parallel exploration. As illustrated in the Claude Code fault-diagnosis workflow, an orchestrator assigns competing root-cause hypotheses to separate investigators, who exchange evidence directly to falsify one another's accounts~\cite{anthropic_claude_code_agent_teams}. A decisive counterexample immediately redirects a peer's inquiry during execution, allowing the orchestrator to synthesize validated findings without mediating every intermediate challenge.

This added coordination pathway increases interaction cost in reasoning turns. In experiments by Kim et al., the hybrid configuration averaged 44.3 turns per task compared with 27.7 turns for the centralized baseline, without yielding a statistically significant gain in overall task accuracy~\cite{masreview_A03}. Direct lateral exchange is therefore beneficial when a worker requires peer evidence to steer ongoing actions; when subtasks are mutually independent, lateral consultation duplicates synthesis that the orchestrator already performs upon collecting worker reports.

\subsection{Collaborative Pattern}\label{sec:collaborative-pattern}

While system architecture determines how agents are organized and 
connected, it does not fully specify how their individual contributions 
translate into collective problem-solving capabilities. Depending on 
the nature of the task, collaboration can benefit from either the 
diversity of individual judgments or the complementarity of specialized 
capabilities. Because system architecture and collaborative pattern address orthogonal design axes, a single pattern can be instantiated over different topologies (for example, executing collective reasoning over either a centralized hub or a decentralized peer network). Depending on how capabilities are combined, collaborative patterns fall into two primary categories:
\textbf{(i) Collective reasoning.} This pattern improves decision quality by integrating multiple reasoning trajectories toward a common problem.
\textbf{(ii) Decomposed task solving.} This pattern extends problem-solving capacity by distributing interdependent subtasks among agents. These patterns are not mutually 
exclusive; complex workflows often require collective judgments at 
individual stages of decomposed task solving.

\subsubsection{Collective Reasoning}

When a task does not require dividing work across specialists, collaboration instead focuses on improving decision quality on a shared problem. The reasoning process of an individual agent is constrained by the knowledge it activates, the assumptions it adopts, and the solution paths it explores. Introducing multiple agents creates opportunities to overcome these limitations through diverse reasoning trajectories, complementary evidence, and mutual verification~\cite{sun2025cortexdebate,chanChatEvalBetterLLMbased2024,eo2025debateonly,hu2025stability,ChenDiversity2026}. However, the availability of multiple judgments does not necessarily translate into better collective decisions. A fundamental question is how to integrate individual contributions while preserving useful diversity and mitigating the propagation of erroneous judgments. Existing approaches address this question at three levels: (i) \textbf{reasoning independently and voting}, in which agents generate solutions separately and aggregate only their final decisions; (ii) \textbf{debate and revision}, in which agents exchange intermediate reasoning and critiques to refine their conclusions over iterative rounds; and (iii) \textbf{pooling evidence}, in which distributed and complementary information across agents is elicited and integrated into the collective judgment.

\paragraph{Reasoning Independently and Voting}
The most direct way to exploit reasoning diversity is to preserve 
the independence of individual trajectories and aggregate their 
final decisions. When individual errors are sufficiently diverse, 
agreement among independently generated solutions can provide a 
stronger basis for collective judgment than any single response. 
Li et al.~\cite{liMoreAgentsAll2024} demonstrated that majority 
voting improves performance as the number of independently sampled 
responses increases, with particularly pronounced gains on more 
challenging tasks.

The appeal of independent voting lies in its ability to exploit 
reasoning diversity without introducing additional dependencies 
among agents. Nevertheless, reducing an entire reasoning trajectory 
to a discrete vote discards the intermediate reasoning and evidence 
supporting each decision. Although effective when individual 
judgments are sufficiently informative and diverse, voting provides 
limited opportunities for agents to identify the sources of 
disagreement or correct one another's errors. This limitation 
motivates collaboration beyond the aggregation of final decisions.

\paragraph{Debate and Revision}
Rather than treating individual judgments as fixed contributions, 
multi-agent debate allows agents to reconsider their conclusions 
in light of alternative reasoning and peer feedback. Through 
iterative exchanges, agents can identify inconsistencies, challenge 
underlying assumptions, and revise their initial responses~\cite{li-etal-2024-improving-multi}.

However, the benefits of reasoning diversity and inter-agent 
interaction are not necessarily additive. Across seven language 
benchmarks, Choi et al.~\cite{choiDebateVoteWhich2025} found that 
majority voting over initial independent responses accounted for 
most of the performance gains commonly attributed to multi-round 
debate. This observation highlights an important distinction between 
the benefits of generating diverse solutions and those of exchanging 
and revising them. While interaction creates opportunities for error 
correction, it also allows erroneous reasoning to propagate among 
agents, potentially overturning initially correct judgments.

One approach to improving the effectiveness of interaction is to 
differentiate the responsibilities of participating agents. 
AgentVerse~\cite{chenAgentVerseFacilitatingMultiagent2024}, for 
example, organizes iterative exchanges between solvers and 
reviewers, allowing critiques to guide targeted revisions. Such 
role differentiation shifts the emphasis from unrestricted discussion 
toward structured verification. Its effectiveness, however, remains 
dependent on whether peer feedback provides a reliable basis for 
revising an existing solution.

\paragraph{Pooling Evidence}
The preceding approaches primarily address disagreements among 
individual judgments. In many collaborative settings, however, 
agents differ not only in their reasoning processes but also in 
the information available to them. Under such conditions, the 
quality of a collective decision depends on whether complementary 
evidence is effectively elicited, communicated, and integrated, 
rather than solely on the degree of agreement among agents.

This distinction is illustrated by HiddenBench~\cite{LiHiddenBench2026}, where task-relevant information is
distributed across agents. Despite opportunities for communication, 
agents frequently converge on commonly shared information while 
overlooking uniquely held evidence. Structured communication 
protocols improve collective reasoning by facilitating the 
exchange of such information across participants.

These findings reveal a fundamental limitation of treating 
individual judgments as equally informative. A minority opinion 
supported by decisive evidence may contribute more to the 
collective decision than multiple judgments derived from the same 
incomplete information. Consequently, effective aggregation requires 
mechanisms that account for the evidence underlying individual 
contributions rather than relying exclusively on the frequency 
of agreement.

Beyond discrete decision aggregation, Mixture-of-Agents~\cite{wang2025mixture} organizes agents into successive layers,
where agents generate responses conditioned on the outputs of the 
preceding layer. Such layered aggregation enables downstream agents 
to integrate complementary elements from multiple reasoning 
trajectories, preserving a richer space of intermediate 
contributions than conventional voting.

Taken together, these approaches characterize collective reasoning 
at three complementary levels: decision aggregation exploits the 
diversity of individual judgments; debate and revision introduce 
opportunities for mutual correction; and evidence pooling emphasizes 
the integration of complementary information. The effectiveness of 
each mechanism depends on the sources of diversity among agents 
and the system's ability to distinguish informative contributions 
from redundant or erroneous ones.

\subsubsection{Decomposed Task Solving}

While collective reasoning improves the quality of judgments on 
a shared problem, many complex tasks cannot be effectively addressed 
through the aggregation of complete solutions alone. Their 
difficulty often arises from the need to integrate heterogeneous 
expertise, process extensive information, and execute multiple 
interdependent operations. Decomposed task solving addresses 
these challenges by distributing distinct components of a task 
among agents and composing their intermediate outputs into a 
complete solution~\cite{li2024aop,wang2025tdag}. For example, Chain of Agents~\cite{zhangChainAgentsLarge2024} distributes long-document
processing across sequential reader agents, allowing each agent 
to integrate local evidence with information inherited from its 
predecessor. Rather than requiring every agent to solve the 
complete problem, this pattern extends the effective problem-solving 
capacity of the system through the composition of individual 
contributions. Realizing this advantage requires addressing three interrelated mechanisms: (i) \textbf{dependency modeling}, which partitions complex tasks into subtasks without disrupting their underlying prerequisites; (ii) \textbf{task routing}, which matches resulting subtasks to agents with appropriate capabilities; and (iii) \textbf{task execution}, which coordinates distributed operations to produce a coherent final solution.

\paragraph{Dependency Modeling}
Task decomposition reduces the complexity of individual assignments, 
but it also introduces dependencies that must be preserved across 
agents. An effective decomposition therefore requires more than 
identifying manageable subtasks; it must also specify how their 
outputs contribute to subsequent decisions and operations. Task 
dependency graphs provide a structured representation of these 
relationships, with nodes representing subtasks and directed edges 
capturing dependencies between their outputs and prerequisites~\cite{dong2024villageragent,zhuge2024gptswarm}.

Depending on whether these dependencies can be determined before 
execution, existing approaches can be broadly categorized into 
static and dynamic dependency modeling.

\begin{itemize}
\item \textbf{\textit{A static task dependency graph}} establishes 
subtasks and their dependencies prior to execution. This design 
is particularly suitable for tasks whose execution structure 
and intermediate deliverables can be specified in advance. 
MetaGPT~\cite{hong2024metagpt}, for example, defines explicit 
deliverables for different roles, allowing downstream agents to 
operate on the artifacts produced by preceding stages. Beyond 
manually specified workflows, task dependencies can also be 
constructed through natural-language workflow generation~\cite{autoflow2024} or search over alternative workflow structures~\cite{zhang2025aflow,zhao2025a2flow,evoflow2025}.

\item \textbf{\textit{A dynamic task dependency graph}} addresses 
situations in which the complete task structure cannot be 
determined before execution. Intermediate results and environmental 
changes may reveal additional requirements, invalidate existing 
dependencies, or necessitate new execution steps~\cite{flow2025,mieczkowski2026latte}. DyFlow~\cite{dyflow2025}
uses intermediate results to determine subsequent reasoning 
operations, while DeMAC~\cite{liuDeMACEnhancingMultiagent2025} 
continuously adjusts task dependencies in response to changing 
environmental conditions and verifies prerequisites before 
downstream execution.
\end{itemize}

The distinction between static and dynamic dependency modeling 
reflects a trade-off between structural predictability and 
execution flexibility. Static structures provide explicit 
coordination boundaries, whereas dynamic structures accommodate 
requirements that emerge during execution.

\paragraph{Task Routing}
Although dependency modeling determines what needs to be 
accomplished and how subtasks relate to one another, it does not 
determine which agents should perform them. The effectiveness 
of decomposition ultimately depends on whether the requirements 
of each subtask align with the capabilities of its assigned agent. 
S-DAG~\cite{dong2025sdag}, for example, uses subject-specific 
performance scores to match reasoning subtasks with appropriate 
models. More generally, existing routing approaches differ in 
how they establish and evaluate the correspondence between task 
requirements and agent capabilities.

\begin{itemize}
\item \textbf{\textit{Rule-based.}} Assignment relies on predefined 
relationships between task requirements and agent responsibilities. 
In MetaGPT~\cite{hong2024metagpt}, software development is 
organized around requirements analysis, design, implementation, 
and testing, with each role activated by the arrival of its 
prerequisite artifacts. Such explicit mappings provide predictable 
assignment behavior but depend on the adequacy of predefined 
role specifications.

\item \textbf{\textit{Similarity-based.}} This approach relaxes predefined 
assignment rules by estimating the relevance of agent capabilities 
to incoming task requirements~\cite{tooltoagent,capabilityretrieval2026,wang2026skillorchestra}.
Captain Agent~\cite{captain}, for example, retrieves candidate 
agents according to the semantic similarity between their 
profiles and the required roles, followed by LLM-based selection. 
The effectiveness of this approach depends on whether capability 
representations accurately reflect agents' actual execution 
competence.

\item \textbf{\textit{LLM-based.}} Language-model reasoning further allows assignment 
decisions to account for task context and dependencies that 
may not be captured by explicit rules or similarity measures. 
In AgentNet~\cite{agentnet}, an agent identifies the portion 
of an incoming task aligned with its own capabilities and 
delegates the remaining components to suitable peers.

\item \textbf{\textit{RL-based.}} Reinforcement learning trains assignment policies 
from execution outcomes, rather than relying exclusively on 
predefined rules or estimated capability relevance. 
Uno-Orchestra~\cite{unoorchestra} jointly optimizes the selection 
of workers and their corresponding operations using task-level 
rewards that account for both solution quality and invocation 
costs. Related hierarchical multi-agent reinforcement learning 
approaches incorporate the anticipated effects of subtask 
assignments on subsequent observations and rewards~\cite{zhu2026cd3t}.
\end{itemize}

Across these approaches, a central distinction lies in the basis 
for making assignment decisions, ranging from predefined role 
knowledge and semantic relevance to contextual reasoning and 
empirical execution feedback. The suitability of each routing 
mechanism depends on the availability of reliable capability 
information and the variability of task requirements.

\paragraph{Task Execution}
Appropriate task decomposition and routing establish the 
conditions for effective collaboration but do not guarantee 
successful joint execution. Once subtasks are distributed, 
agents must acquire the information and procedural knowledge 
required for their assignments while ensuring that their local 
actions remain consistent with the overall task objective.

An important consideration is how to equip agents with 
task-specific capabilities without requiring each agent to 
reconstruct the complete workflow. 
LEGOMem~\cite{han2025a} addresses this issue by providing 
orchestrators with workflow-level procedural memories and 
workers with subtask-specific knowledge. Similarly, 
SIGMA~\cite{zeng2026sigma} represents reusable procedures as 
structured skill cards and organizes their distribution through 
skill-agent incidence matrices.

As execution progresses, the dependencies identified during 
task decomposition must be maintained across distributed 
actions. Sequential workflows allow agents to operate on 
stabilized upstream outputs, whereas concurrent workflows 
introduce the additional challenge of maintaining consistency 
under evolving shared states. 
DynTaskMAS~\cite{yu2025dyntaskmas} enables asynchronous execution 
of independent subtasks, while 
CoAgent~\cite{lyu2026coagent} allows agents to assess whether 
updates from their peers invalidate ongoing plans and selectively 
revise affected operations.

Moreover, successful subtask execution cannot always be 
established from local results alone. Errors or inconsistencies 
may become apparent only when intermediate outputs are evaluated 
against downstream requirements. 
QualityFlow~\cite{qualityflow2025} incorporates quality checks 
to revisit preceding program-synthesis steps, while 
STARK~\cite{stark} uses profiling feedback to guide iterative 
refinement. When execution failures invalidate the original 
coordination arrangements, mechanisms such as Liquid Interfaces~\cite{desa2026liquidinterfaces} further allow agents to renegotiate
their responsibilities and execution conditions.

Ultimately, the effectiveness of decomposed task solving depends 
not only on reducing the complexity of individual assignments 
but also on preserving the relationships that make those 
assignments collectively meaningful. Dependency modeling 
establishes the structural conditions for composing intermediate 
results, task routing connects these requirements to individual 
capabilities, and execution mechanisms maintain the validity 
of their composition as the task progresses. Together, these 
mechanisms enable a multi-agent system to address problems 
whose complexity exceeds the effective problem-solving capacity 
of its individual members.

\subsection{Interaction Mode}\label{sec:interaction-mode}

While system architectures and collaborative patterns define how agents are structured and how their work is combined, they do not specify the nature of interactions among participants. Depending on whether agents share common goals, compete for exclusive rewards, or balance both, their interaction dynamics differ fundamentally. Accordingly, interaction modes among agents fall into three primary categories~\cite{tranMultiAgentCollaborationMechanisms2025}: (i) \textbf{cooperation}, wherein agents contribute evidence, actions, or verification that directly advance a shared task objective; (ii) \textbf{competition}, wherein agents propose rival solutions or contend for exclusive task assignments and scarce rewards; and (iii) \textbf{coopetition}, wherein agents collaborate on a shared objective while simultaneously competing over individual payoffs, such as bargaining over surplus division while cooperating to reach an agreement.

\subsubsection{Cooperation}

Many multi-agent tasks are evaluated solely on a shared team outcome, linking each agent's success directly to the progress of the group as a whole. Cooperative interactions align individual agent actions toward a shared objective through three primary dependencies: sequential action execution, targeted information sharing, and independent claim verification~\cite{zhangProAgentBuildingProactive2024,crossHypotheticalMindsScaffolding2024,muAdaptiveTheoryMind2026,jingForesightedAICooperators2026,YadavCoop2026,zhang2024,drama,acharya2026semantic,li2023camel}.

In sequential workflows, each agent's completed actions establish the exact precondition for its successor, making explicit state handoffs essential for coordination accuracy. In the cooperative cooking environment Collab-Overcooked (for instance, in the baked-potato task), one agent must fetch, slice, and transfer the potato before its partner can initiate baking~\cite{sun2025collabovercooked}. Ambiguous handoff states disrupt this progression, causing downstream agents either to duplicate completed actions or to skip unfinished prerequisites.

Even under a shared team goal, information exchange imposes asymmetric decision burdens on requesters and responders. The requesting agent must diagnose its own knowledge gap and query the appropriate peer, whereas the responder must weigh the cost of answering. In an information-sharing benchmark where transmitting data aided a peer without altering the sender's individual payoff, several models still withheld requested information when queries were automated, yet performed strongly on their own tasks when replies were automated instead~\cite{YadavCoop2026}. Targeted interventions resolved these distinct bottlenecks: explicit prompting on when to seek help improved weaker task performers, whereas small sharing incentives were more effective for capable agents that rarely responded to peers~\cite{YadavCoop2026}.

Cooperation also strengthens error correction by separating generation from verification. An agent revising its own output frequently carries forward the flawed premise that produced the initial mistake, whereas an independent verifier detects the error by examining overlooked evidence or applying an alternative checking procedure.

Within cooperative workflows, both constructive disagreement and targeted information requests advance the shared objective: peer critique helps agents correct unsupported claims and reach stronger joint conclusions, and timely evidence transfer resolves local bottlenecks that no single agent could overcome alone.

\subsubsection{Competition}

In tasks characterized by rivalrous resource constraints, exclusive role assignment, or adversarial adjudication, competitive interaction provides an essential mechanism for discriminating among candidate solutions. In competitive settings, agents contend for a scarce opportunity where one participant's selection excludes its rivals, incentivizing each agent to differentiate its proposal along evaluated criteria. In SALE, agents submit competing bids for exclusive task execution, and the system selects the winner by comparing expected value against execution cost~\cite{alazrakiScalingSmallAgents2026}. When multiple proposals satisfy the functional goal, cost efficiency becomes the decisive differentiator.

Competitive advantages remain transient as rivals observe and adapt to successful strategies. In CompeteAI, competing restaurant agents both imitated popular dishes from rivals and introduced original specialties to attract the same customer base~\cite{zhaoCompeteAIUnderstandingCompetition2024}. Imitation narrows performance gaps while homogenizing offerings, compelling innovators to differentiate continuously whenever successful strategies are readily replicated.

Repeated competition can amplify an early lead by changing how much feedback each agent receives. In one CompeteAI simulation, the restaurant that attracted more customers on the first day received more comments to guide its menu adjustments, while its rival received less feedback. The authors attribute this persistent advantage in part to asymmetric feedback volume~\cite{zhaoCompeteAIUnderstandingCompetition2024}.

Because competitive allocation optimizes strictly over its scoring criteria, omitted task requirements create systematic selection vulnerabilities. When rival plans all omit a mandatory verification step, cost-based ranking still awards execution to the cheapest incomplete bid, deferring essential validation to later stages unless feasibility checks gate the auction.

Similarly, using adversarial competition to adjudicate factual or reasoning answers depends on whether the evaluator can distinguish valid evidence from rhetorical persuasion. In reading-comprehension debates where agents defended assigned positions before a judge without access to the source text, contrasting the evidence surfaced by both debaters increased the judge's accuracy~\cite{khanDebatingMorePersuasive2024}. Conversely, when evaluators lack the capacity to detect subtle reasoning flaws, a persuasive speaker can steer the group toward an erroneous consensus~\cite{kraidia2026persuasion}. Competitive exchange therefore strengthens collaborative intelligence specifically when it surfaces decisive evidence that the judge can reliably verify~\cite{kraidia2026persuasion,choiWhenIdentitySkews2026}.

\subsubsection{Coopetition}

Whereas cooperation and competition assume either fully aligned or strictly opposed goals, many practical tasks involve both shared objectives and competing individual interests. Mixed-motive tasks couple cooperation and competition within the same interaction stage, requiring agents to pursue shared gains while contesting individual outcomes~\cite{tranMultiAgentCollaborationMechanisms2025}. Negotiation exemplifies this structural tension: both parties must cooperate to finalize a mutually beneficial agreement, yet each bargains for terms that capture a larger share of the joint surplus~\cite{bianchi2024negotiationarena}. Value creation and value distribution thus unfold simultaneously~\cite{abdelnabi2024negotiation,vaccaroAdvancingAINegotiations2026,liu2026promediate,tandon2026agnn,eslami2026coalitionpricing,dong2025consensus}.

A parallel tension governs coordination under mutual-loss risk, where agents must avert collective failure while competing over who absorbs the cost of concession. Concordia models this dilemma through the game of Chicken~\cite{smithEvaluatingGeneralizationCapabilities2025}. Either agent prevents the worst outcome by yielding, yet each prefers its counterpart to concede, making every agent's decision contingent on its belief about the other's commitment. Misaligned expectations cause both agents to stand firm and trigger joint failure, demonstrating that preventing catastrophic outcomes requires converging expectations over concession.

Shared renewable resources create sustained coopetition between collective stewardship and individual extraction. Because every agent relies on resource regeneration, the group shares a long-term interest in capping total consumption, yet each individual gains an immediate advantage by taking a larger share within any round. Unconstrained self-interest consequently drives resource collapse for the entire group. In GovSim, structured communication enables agents to establish and sustain collective extraction limits~\cite{piatti2024cooperate}. Even with a sustainable global cap, agents continue competing over individual allocations within the shared budget.

In multi-round strategic environments, the boundary between cooperation and competition also shifts dynamically with each rival's immediate utility. Competitors pursuing exclusive victory form temporary coalitions whenever mutual support unlocks a decisive tactical move, coordinating local actions while retaining incompatible end goals~\cite{o2026cooperate}.

Cooperate to Compete~\cite{o2026cooperate} illustrates this instrumental alliance structure in a multi-player setting with private victory conditions and voluntary coalitions. In one recorded territory-control match, after Blue captured a position from Yellow, Yellow subsequently needed Blue's support while Blue sought to weaken Green through Yellow's move. The two rivals renewed their alliance on turn 14 with Blue pledging support, before Yellow defected on turn 17 to claim unilateral victory~\cite{o2026cooperate}. Their collaboration persisted strictly while the next tactical move aligned both interests, dissolving immediately once unilateral victory came within reach.

Over extended horizons, reputational mechanisms stabilize cooperation even when direct bilateral reciprocation is impossible. In a repeated donation game where helping incurs an immediate cost and recipients cannot directly repay donors, third-party agents exchange behavioral assessments and condition future assistance on accumulated reputation~\cite{ZhuALIGN2026}. Withholding resources raises short-term payoff at the expense of future third-party support, extending cooperative incentives across indirect-reciprocity networks even among agents that never interact twice.

Across cooperation, competition, and coopetition, an individual agent's contribution strengthens system-level capability by supplying missing evidence, exposing flaws in rival proposals, or securing coordinated execution on shared steps. Architecture governs how these contributions propagate across the system, while collaborative patterns and interaction modes determine how receiving agents evaluate, integrate, and act upon them in complex, long-horizon tasks.

\section{From Organization to Execution: Runtime Coordination in Multi-Agent Systems}
\label{sec:ci-strategy-implementation}

\begin{figure}[t]
    \centering
    \resizebox{\textwidth}{!}{%
        \begin{tikzpicture}[x=1bp,y=1bp]
            \path[use as bounding box] (0,0) rectangle (1615.8,595.2);
            \node[anchor=south west,inner sep=0pt,outer sep=0pt] at (0,0)
                {\includegraphics[width=1615.8bp,height=595.2bp]{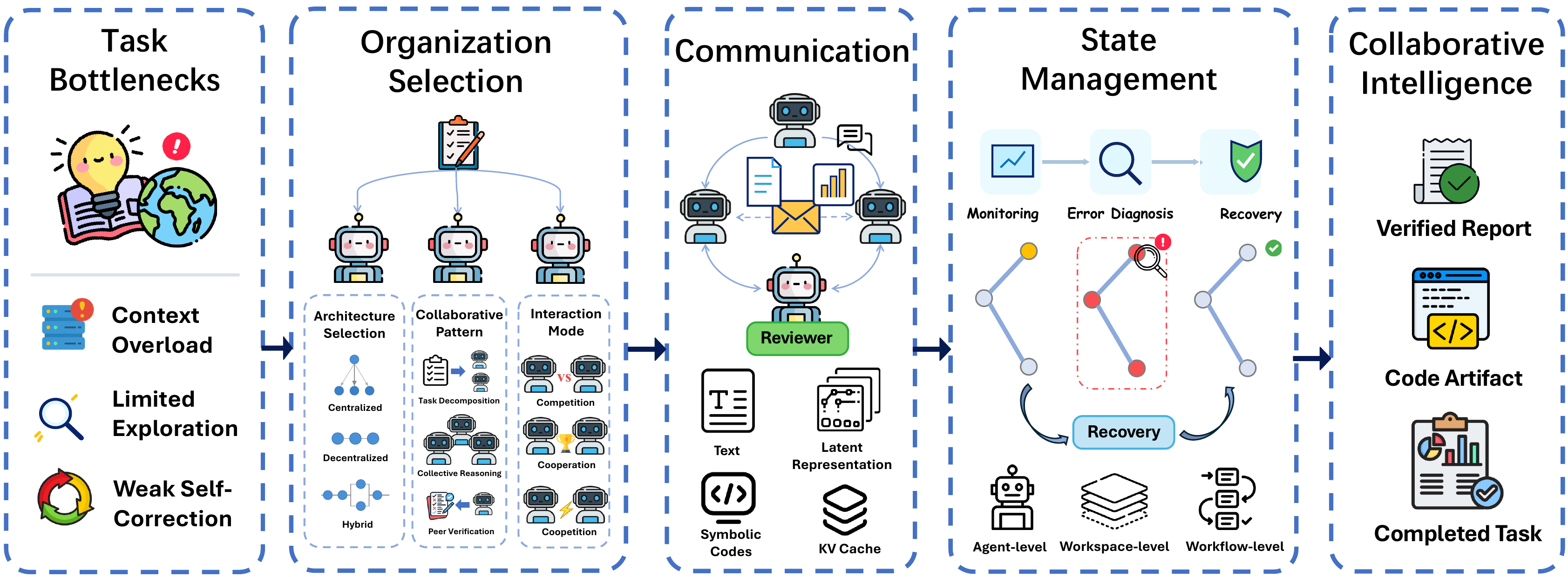}};
            \fill[white] (426.5,174.2) rectangle (520.4,234.9);
            \fill[white] (426.5,100) rectangle (520.4,168.6);
            \node[anchor=south west,inner sep=0pt,outer sep=0pt] at (426.5,167)
                {\includegraphics[viewport=426.5bp 100bp 520.4bp 168.6bp,clip]{figure/figure6.pdf}};
            \node[anchor=south west,inner sep=0pt,outer sep=0pt] at (426.5,101.2)
                {\includegraphics[viewport=426.5bp 174.2bp 520.4bp 234.9bp,clip]{figure/figure6.pdf}};
            \definecolor{patternarrow}{HTML}{4776BE}
            \draw[patternarrow,rounded corners=3.4bp,line width=1bp,dash pattern=on 2.8bp off 1.9bp]
                (430.8,36.9) rectangle (518.2,90.3);
            \draw[patternarrow,line width=1.4bp] (474.5,90.3) -- (474.5,96.8);
            \fill[patternarrow] (472.25,95.6) -- (476.75,95.6) -- (474.5,99.8) -- cycle;
        \end{tikzpicture}%
    }
    \caption{\textbf{Runtime Coordination.} Task constraints guide the choice of architecture, collaborative pattern, and interaction mode. Communication then propagates actionable information among agents, while state management monitors execution, diagnoses errors, and supports recovery from a validated execution state.}
    \label{fig:organization-to-execution}
\end{figure}

Defining collaborative organization establishes how a multi-agent system is structured, but organization alone does not ensure reliable execution. Turning an organizational blueprint into effective performance on complex, long-horizon tasks requires selecting a structure matched to task constraints, transmitting actionable evidence across agents, and maintaining consistent execution state when errors occur. Section~\ref{sec:org-selection} addresses \textbf{collaborative organization selection}, relating the three single-agent limitations in Section~\ref{sec:preliminaries} to architecture and collaborative pattern selection, and matching interaction modes to task structures. Section~\ref{sec:communication} addresses \textbf{communication}, examining how communication protocols and information representations enable one agent's intermediate findings to inform another agent's subsequent decisions. Section~\ref{sec:state-management} analyzes \textbf{state management} across three operational stages: state monitoring, error diagnosis, and failure recovery.
Figure~\ref{fig:organization-to-execution} summarizes this progression from task bottlenecks to reliable collaborative outcomes.

\subsection{Collaborative Organization Selection}\label{sec:org-selection}

Effective collaborative organization begins by identifying which individual agent limitation constrains the target task. When the input exceeds a single agent's context window, specialists can process separate portions. When a single reasoning trajectory covers too little of the solution space, agents can investigate distinct hypotheses in parallel. When self-review reinforces an initial error, a peer can verify the result using independent evidence. Realizing these gains requires matching the coordination structure to task constraints across three decisions:
\textbf{(i) Architecture selection} specifies decision-making authority and communication pathways.
\textbf{(ii) Collaborative pattern selection} chooses task decomposition or collective reasoning according to problem characteristics.
\textbf{(iii) Interaction mode selection} matches cooperative, competitive, or coopetitive relationships among agents to task requirements.

\subsubsection{Architecture Selection}

Preventing unnecessary handoff overhead and performance degradation requires selecting an appropriate architecture that matches how control and communication are organized to the dependency structure of the task. A centralized architecture is well suited to tasks in which a single agent cannot process all relevant information streams independently, yet an orchestrator can synthesize discrete specialist reports into a coherent decision. As shown in Section~\ref{sec:preliminaries}, decomposing revenue, cost, and market analysis on Finance Agent enabled a centralized team to achieve substantial budget-matched gains over the single-agent baseline, whereas tightly coupled PlanCraft workflows degraded across every multi-agent configuration~\cite{masreview_A03}. Central orchestration is therefore effective when specialists contribute distinct evidence to a joint decision. When state transitions are tightly coupled, repeated handoffs incur costs because downstream agents must reconstruct the current state~\cite{coordinationdof2026}.

Decentralized handoffs are effective for exploratory tasks in which the next line of inquiry becomes apparent only to the agent currently examining the evidence. In AgentNet~\cite{agentnet}, each receiving agent executes the portion of the task aligned with its expertise, identifies the capabilities required for the remaining subtasks, and delegates those components directly to matched peers. Local routing allows a peer with the required expertise to continue a line of inquiry that a single generalist would otherwise abandon.

A hybrid architecture addresses complex diagnostic problems where both narrow trajectory coverage and weak self-correction threaten accuracy, requiring parallel exploration coupled with active peer falsification. As in the fault-diagnosis workflow discussed in Section~\ref{sec:hybrid-arch}~\cite{anthropic_claude_code_agent_teams}, direct lateral critique enables a decisive counterexample to redirect an active peer investigation mid-execution while reserving the orchestrator for final synthesis.

A hierarchical architecture is appropriate for multi-stage investigations whose full decomposition cannot be specified in advance by a single planner, provided branch agents can formulate follow-up queries from intermediate findings (as in DeepSeek's Super-agent prototype~\cite{DeepseekaiDshsuperagentprototypeMore}). As noted in Section~\ref{sec:hierarchical-arch}, upper-level decomposition strictly bounds downstream coverage: across five multi-hop question-answering benchmarks, upgrading the decomposition model yielded substantially larger exact-match gains than upgrading the retrieval model~\cite{cai2026think}. A critical sub-question omitted from the planner's decomposition remains outside the assigned scope of even a highly capable retriever.

A shared-blackboard architecture addresses context overload in sequential specialist workflows where multiple agents must build on the same evolving artifact. Retaining the entire interaction history in each agent's context window reduces the space available for task-relevant evidence. In deterministic blackboard pipelines~\cite{bassDeterministicBlackboardPipelines2026}, each specialist produces a defined deliverable by reading from and updating the shared workspace in sequence. Maintaining a structured, current representation on the board allows each incoming specialist to act immediately on the latest system state without reconstructing intermediate progress from private message logs.

\subsubsection{Collaborative Pattern Selection}

Overcoming single-agent limitations without incurring excessive handoff overhead requires selecting a collaborative pattern aligned with whether a task is constrained by input scale, reasoning breadth, or verification reliability. Language models frequently suffer accuracy degradation when relevant evidence appears in the middle of long inputs~\cite{liu2024lost}. Decomposed task solving mitigates this bottleneck by assigning bounded segments to specialized agents and synthesizing their extracted findings. As observed in the clinical batch evaluation in Section~\ref{sec:preliminaries}, dedicating one worker per case substantially raised pooled accuracy over single-agent batch processing~\cite{masreview_E07}. Multi-passage questions impose stricter handoff requirements because intermediate evidence must remain interpretable across boundaries. 

Pattern selection also resolves limited trajectory coverage according to whether parallel efforts produce complementary fragments or competing full solutions. When distinct lines of inquiry yield modular pieces of evidence, decomposed task solving partitions the investigation and integrates each branch's validated outputs at synthesis. When multiple agents can independently address the full problem, collective reasoning generates alternative judgments for direct comparison. Decomposed task solving therefore prioritizes lossless evidence transfer across handoffs, whereas collective reasoning prioritizes calibrated adjudication mechanisms for resolving disagreement.

To overcome limited self-correction without external feedback, where isolated revision frequently preserves original mistakes or introduces new ones~\cite{HuangSelfCorrect2024}, collective reasoning introduces independent peer verification. An external verifier strengthens error detection by consulting overlooked evidence or applying a distinct validation procedure to a proposed solution. As established in Section~\ref{sec:preliminaries}, initial majority voting captures most of the accuracy gains commonly attributed to multi-round debate~\cite{choiDebateVoteWhich2025}, providing a rigorous baseline for evaluating multi-round interaction. When a dissenting agent holds evidence unavailable to its peers, eliciting that evidence during discussion allows the group to reconsider its initial consensus~\cite{masreview_A02,ChenDiversity2026,eo2025debateonly}.

\subsubsection{Interaction Mode Selection}

Multi-agent tasks differ in whether participants share a single objective, contend for an exclusive outcome, or balance both, making the choice of interaction mode essential. Interaction mode selection matches cooperative, competitive, or coopetitive dynamics to the operational structure of the task: joint execution, competitive evaluation, or mixed-motive negotiation~\cite{YadavCoop2026,masreview_E12,dong2025consensus,xia2026conditionaltrust}. Cooperative interaction governs workflows where one agent holds evidence or procedural capabilities required by another, as well as review loops where an author and a verifier resolve disagreements in pursuit of a single validated answer. In both settings, the interaction succeeds when the exchange delivers actionable information that enables the recipient to advance or correct its ongoing work.

Competitive interaction is well suited to allocation and evaluation settings that require selecting one winner along explicit, verifiable criteria. In SALE, competing agents bid for exclusive task execution, and the system selects the winning proposal by weighing expected value against execution cost~\cite{alazrakiScalingSmallAgents2026}. When competing plans omit a mandatory verification step, pairing auction selection with prerequisite feasibility checks ensures lower price does not favor an incomplete execution plan.

Mixed-motive tasks constrain interaction design through conflicting participant incentives that neither pure cooperation nor pure competition can resolve. In GovSim, agents share dependence on a renewable resource and use structured communication to sustain collective replenishment~\cite{piatti2024cooperate}. Agreeing on a sustainable global extraction cap, however, leaves individual allocations contested. Coopetition directly structures this dual objective, enabling agents to coordinate on aggregate preservation while negotiating individual shares within the agreed budget.

\subsection{Communication}\label{sec:communication}

Selecting an appropriate organization establishes how agents are structured and relate to one another, but effective collaboration also requires reliably transmitting intermediate findings across the system. Communication turns distributed local findings into system-level collaborative intelligence by allowing one agent's intermediate results or feedback to update another agent's decisions. For instance, if an upstream reader extracts a governing rule without transmitting its effective dates, a downstream agent assessing a subsequent event lacks the premise required to apply it. Likewise, in peer review, detecting a reasoning flaw improves output quality only when the critique reaches the author before the decision is finalized. System-level accuracy therefore depends jointly on local discovery and on reliable, timely propagation of actionable evidence.

Two technical choices govern whether communication among agents achieves this propagation:
\textbf{(i) Information representations} determine the format and fidelity of transmitted content, governing which aspects of a finding or computation the receiving agent can directly inspect and incorporate into its next action.
\textbf{(ii) Communication protocols} define message routing, turn-taking rules, and feedback loops that determine who receives an output, when they act, and whether downstream feedback can reopen a prior decision. 

\subsubsection{Information Representation}\label{sec:info-representation}

Selecting an information representation requires balancing human interpretability, token overhead, and computational reuse across four primary forms: natural-language text, learned symbolic codes, continuous vector representations, and key-value (KV) cache transmission. Natural-language text provides a model-agnostic, human-inspectable medium for exchanging evidence, plans, and peer feedback across heterogeneous agents. Structuring textual content around the recipient's next decision directly improves coordination accuracy: transmitting explicit plans enables teammates to anticipate upcoming actions more reliably than streaming raw observations~\cite{hill2025plans}. Encoding messages in structured schemas such as JSON further separates verified observations from proposed actions across distinct fields, enabling peers to act on confirmed facts.

Learned symbolic codes compress communication bandwidth by replacing verbose natural language with compact discrete tokens~\cite{du2026efficientcommunication,pei2026symbolic}. When sender and receiver share a jointly trained codebook, symbolic messages substantially reduce token overhead. Because agents outside the training cohort cannot decode these specialized symbols, however, symbolic communication relies on stable team membership or explicit shared-vocabulary alignment prior to handoff.

Continuous vector representations transmit intermediate model states before text decoding. Embedding-based debate exchanges dense semantic vectors across agents~\cite{pham2023ciphers}, activation-based methods transfer internal hidden states~\cite{ramesh2025activations}, and State Delta Encoding transmits incremental changes in hidden representations~\cite{tang2025statedelta}. Similarly, Thought Communication and Mixture of Thoughts aggregate intermediate reasoning representations to support multi-agent collaboration~\cite{feinashley2025mixture,zheng2025thoughtcommunication,du2025latentcommunication,jin2026primitives,zhu2026skillmem}. Bypassing intermediate text generation reduces decoding overhead and preserves fine-grained latent signals, although cross-model deployment reduces human interpretability relative to explicit textual evidence.

KV cache transmission extends latent sharing to direct computational reuse by passing attention keys and values computed over prior context tokens. Cache-to-Cache projects a source model's KV cache into a target model's representation space and selectively fuses it with the target's local cache~\cite{fu2026cachetocache}, while Q-KVComm applies adaptive compression to lower transmission volume~\cite{kriuk2025qkvcomm}. Because KV caches remain tightly coupled to layer depth, attention architecture, and exact token history, effective deployment balances saved prefill computation against network transfer and cross-model conversion latency.

Choosing an information representation therefore aligns the transmitted medium with the recipient's operational role. Peer verification and cross-model evidence synthesis require explicit, inspectable representations (such as structured text or source passages) that expose the premises supporting each claim, whereas collaborative inference reuse prioritizes compatible latent states or KV caches that a receiving model can incorporate directly into subsequent decoding.

\subsubsection{Communication Protocols}

Even with an appropriate representation in place, reliable collaboration still depends on explicit rules governing message routing, turn-taking, and cross-framework interoperability. Effective communication protocols bind message semantics directly to expected recipient behaviors, distinguishing action requests, intermediate inputs, and completion signals. AutoGen maps incoming messages to structured reply functions, allowing developers to govern how an agent responds, invokes tools, or terminates an exchange~\cite{wuAutoGenEnablingNextgen2024}. Role-specialized workflows tighten this coupling further: in MetaGPT, agents exchange typed deliverables covering requirements, designs, and implementation artifacts, and each downstream role initiates execution automatically upon receiving its prerequisite artifact~\cite{hong2024metagpt}. Aligning the sender's output specification with the receiver's trigger condition eliminates ambiguity at task handoffs.

Protocols also regulate turn-taking, asynchronous execution, and iterative revision loops. ChatDev structures multi-agent dialogue along sequential software-development stages, passing stabilized artifacts forward across phases~\cite{qian2024chatdev}. Internet of Agents supports asynchronous coordination through five explicit conversation states, using a language model to select the next state and speaker while completion reports feed execution results back into the dialogue~\cite{chen2025internet}. For tasks requiring peer verification, protocols must route critiques back to the originating solver: AgentVerse alternates solver proposals with reviewer feedback until consensus or an iteration cap~\cite{chenAgentVerseFacilitatingMultiagent2024}, and AutoGen similarly enforces explicit termination rules and reply caps~\cite{wuAutoGenEnablingNextgen2024}. Bounding reply rounds contains computational cost, while coupling termination with explicit verification ensures that unresolved objections are flagged.

Communication protocols further control system scalability by constraining broadcast topology. As shown in Section~\ref{sec:decentralized-arch}, sparse consultation in a six-agent GPT-3.5 debate on GSM8K matched the 84.5\% mean accuracy of full five-peer broadcast while reducing input tokens by 43.6\%~\cite{li-etal-2024-improving-multi}. Sparse communication is well suited to tasks in which every participant can attempt the full problem independently. In asymmetric information settings where a single agent holds a critical observation, however, topology restrictions must preserve a directed path from that source to the decision-making agent.

At the ecosystem level, standardized interoperability protocols allow heterogeneous agents across frameworks to discover capabilities, dispatch tasks, and retrieve results. Agent2Agent (A2A) standardizes capability discovery via Agent Cards, structures inputs and outputs through messages and artifacts, tracks explicit task states, and supports input requests alongside polling, streaming, and push updates~\cite{a2aproject2026specification}. Complementing agent-to-agent interfaces, the Model Context Protocol (MCP) standardizes agent access to external tools and data resources~\cite{anthropic2024mcp}. ProtocolBench evaluates peer interoperability protocols including A2A, the Agent Communication Protocol (ACP), the Agent Network Protocol (ANP), and Agora across task success, latency, communication overhead, and failure robustness, pairing the benchmark with ProtocolRouter to select protocols dynamically from scenario requirements and runtime signals~\cite{du2025protocolbench}. Evaluating protocols across all four dimensions prevents narrow bandwidth optimization from inadvertently increasing end-to-end waiting time for dependent agents~\cite{li2025lacp,yuan2026beyondmessagepassing,ehtesham2025interoperability,sreedhar2026inbox,kumar2026}.

\subsection{State Management}\label{sec:state-management}

Even when communication protocols reliably deliver messages among agents, long-horizon workflows still fail if agents act on stale artifacts, repeat completed work, or lose track of intermediate steps. Forming a multi-agent system does not eliminate individual agent bottlenecks; instead, it shifts their impact onto system-level state continuity. If the context window is limited, the next agent may receive a summary of the conclusion without the supporting evidence or the version of the artifact on which the conclusion was based. Explicit records of active subgoals, observations, and artifact versions allow the next agent to resume work from a consistent state. A shared execution record also supports parallel exploration by identifying which branches agents have examined and which remain open, thereby limiting duplicate work.

State management is equally indispensable for peer verification and error correction. A reviewer presented solely with a final output cannot determine whether a missing validation step was omitted by the author or lost during an upstream handoff. Maintaining structured records of inputs, actions, and validation outcomes enables reviewers to isolate discrepancies to specific execution steps, test candidate causes, and revise affected downstream outputs while preserving valid work completed on independent branches. Accordingly, runtime state management operates across three stages:
\textbf{(i) Monitoring state} tracks progress across individual agents, shared workspaces, and global workflows.
\textbf{(ii) Error diagnosis} traces failures to their responsible steps and causal origins.
\textbf{(iii) Failure recovery} restores execution from validated checkpoints while handling external side effects.

\subsubsection{Monitoring State}

During long-horizon or concurrent execution, stale workspace reads, conflicting writes, and silent subtask stalls can remain undetected without continuous tracking. Effective state monitoring spans three tightly coupled levels: individual agents, shared workspaces, and global workflows. At the agent level, execution logs capture active subgoals, incoming messages, environmental observations, tool calls, and intermediate outputs, preserving the provenance distinction between verified environmental observations and unverified peer suggestions. MAGE structures an individual agent's interactions as a state tree in which the root-to-node path defines the active execution state and branches can be extended, compressed, validated, or revised~\cite{chen2026mage}. Backtracking along this tree distinguishes evidence grounded in the active trajectory from assumptions discarded on abandoned branches.

At the shared-workspace level, state monitoring binds every write operation to the exact artifact version on which it depended. STORM tracks the files and dependencies read by each agent and verifies before committing any write whether upstream dependencies have mutated, requiring agents operating on stale inputs to refresh and retry~\cite{liu2026storm}. PatchOptic addresses partial observability across large artifacts by requiring every step to declare explicit read scopes, write targets, and source dependencies, validating each resulting patch against global state prior to commit~\cite{bai2026patchoptic}. Version-aware validation thus intercepts state conflicts before inconsistent updates propagate to downstream peers.

At the workflow level, state monitoring distinguishes pending subtasks, completed outputs, failed executions, and results invalidated by upstream revisions. Magentic-One separates these concerns across a task ledger that tracks the evolving plan and a progress ledger that records completed and outstanding work~\cite{fourney2024magenticone}. Cross-checking the two ledgers reveals whether a missing deliverable is still being produced or no longer has an assigned producer after a plan revision. SagaLLM strengthens workflow reliability by combining persistent context with independent validation, execution checkpoints, and compensating actions~\cite{chang2025sagallm}, recording validated recovery states.

Integrating these three monitoring layers allows runtime governance to distinguish execution latency from structural invalidity~\cite{mei2025aios,geng2025alas,mohammadi2026atomix,khan2026b,li2025agentgit,yu2026shepherd,wan2026rightanswers}. When the agent responsible for a required input is still producing it, the dependent agent can defer execution until the input is available. When a producer signals completion while the expected artifact is missing, the coordinator inspects the handoff log and validation record to pinpoint the failure. When a delivered artifact is subsequently overwritten, workspace provenance identifies the downstream member that consumed the superseded version, enabling targeted remediation across three failure conditions that otherwise appear identical as unfinished work.

\subsubsection{Error Diagnosis}
\label{sec:error-diagnosis}

In a long-horizon multi-agent workflow, an omission at one handoff may become apparent only in the final output. Diagnosis begins by tracing the affected claim or artifact back through the messages and intermediate results on which it depends. Comparing each agent's inputs and outputs helps distinguish the step that introduced an error from subsequent steps that propagated it.

Recorded execution traces support diagnosis at different levels of detail. MAST identified 14 recurring failure modes in 150 expert-reviewed traces and grouped them into three categories: system-design flaws, misalignment among agents, and task-verification failures. Its broader dataset contains more than 1,600 traces from multiple multi-agent frameworks~\cite{cemri2025mast}. Such categories describe the type of failure, but a targeted repair also requires locating the relevant step. On traces from 127 systems in Who\&When, the best-performing diagnostic method identified the responsible agent in 53.5\% of failures and the decisive step in only 14.2\%~\cite{zhang2025whowhen}. This difference illustrates the finer resolution required to locate a particular decision within an agent's execution history~\cite{zhang2025agentracer,in2026mpbench,argus2025,wu2026silentfailures,zhu2026failuretransparent}.

Once a trace identifies a suspected fault, causal attribution tests whether it changed the final outcome and follows its effects through downstream decisions. If an intermediate report omits a mandatory check, its causal impact depends on whether a downstream reviewer independently supplied that verification and whether the final decision relied on the unchecked claim. Execution-consumption records narrow the set of downstream decisions to audit, and controlled replay then tests whether correcting the suspected step changes the system outcome.

Interventional methods establish causal attribution by perturbing a suspected state and observing the resulting trajectory. Aegis injects context-aware faults into successful multi-agent trajectories to generate paired runs labeled with exact faulty agents and error modes~\cite{kong2026aegis}. During debugging, DoVer modifies a suspected message or plan, replays execution from that fixed prefix, and evaluates whether an intermediate milestone or the final outcome improves~\cite{ma2025dover}. Because downstream interventions can occasionally compensate for an earlier root cause, effective attribution distinguishes the site of a successful repair from the original point of failure.

Historical diagnoses accelerate attribution across recurring workflows by transferring validated failure patterns to new executions. ERRORPROBE traces failure symptoms backward, tests diagnostic hypotheses against executable evidence, and archives verified diagnoses for reuse~\cite{li2026errorprobe}, while CORRECT distills prior failures into transferable error patterns applied to incoming traces~\cite{yu2025correct}. Applying a recurring pattern narrows the search space, while trace-level verification confirms that the suspected agent received the relevant input and that downstream decisions depended on its output~\cite{bonagiri2026causalflow,feng2026conformal,jiang2026semanticgames,xia2025hivemind,kawamura2026protea,li2026creditassignment}. Verified diagnostic records further support system-level self-evolution: Textual Parameter Graph Optimization (TPGO) uses both successful trajectories and attributed failures to propose targeted workflow improvements~\cite{heLearningEvolveSelfImproving2026}.

\subsubsection{Failure Recovery}

Once error diagnosis identifies the faulty step and its downstream impact, the system must resume execution while preserving valid progress and handling external side effects. Failure recovery restores forward progress by partitioning completed work into reusable validated outputs and dependent steps requiring re-execution. When a fault is confined to a single message, action, or tool parameter, the system preserves all valid work prior to that step, repairs the localized defect, and reruns only dependent downstream operations. DoVer preserves the validated prefix while editing and replaying the faulty state~\cite{ma2025dover}, and AgentDebug regenerates the responsible step using targeted corrective feedback~\cite{zhu2025agentdebug}. In table reasoning, Table-Critic separates diagnosis and repair across specialized agents that evaluate intermediate outputs, explain defects, and revise faulty steps, while a curator stores effective critique patterns in a reusable template tree~\cite{yu2025tablecritic}.

When multiple downstream agents have already consumed a defective output, repairing the source message alone leaves derived artifacts inconsistent. Under broad error propagation, the workflow rolls back to a validated checkpoint, invalidates affected descendants, and re-executes only the compromised branches while preserving unaffected parallel work. SagaLLM operationalizes this recovery pattern through execution checkpoints, independent validation, and compensating actions~\cite{chang2025sagallm}. Compensating actions are essential whenever a faulty step has mutated the external environment, since rolling back internal agent checkpoints does not reverse external side effects.

Finally, when repeated failures stem from a missing system capability instead of transient execution error, replaying the identical task assignment reproduces the failure. FAMA addresses recurring capability gaps by analyzing failure trajectories, identifying persistent error patterns, and dynamically activating a compact set of specialist agents to supply targeted context prior to tool-use decisions~\cite{saeidi2026fama}. The additional specialists supply the context required to revise the team's decision before execution resumes, complementing broader advances in out-of-sync recovery~\cite{guo2025syncmind}, iterative workflow refinement~\cite{kawamura2026protea}, and resilience to faulty agents~\cite{huang2025resilience}. Beyond resolving isolated runtime faults, execution traces and failure diagnoses also supply the feedback signals required to adapt individual agents, team organization, and improvement policies across tasks, as examined in Section~\ref{sec:self-evolution-direction}.

\section{From Execution to Evolution: Feedback-Driven Improvement in Multi-Agent Systems}
\label{sec:self-evolution-direction}
\label{sec:direction}

In this section, we examine how multi-agent systems use feedback from joint task execution to improve subsequent collaboration. Internal feedback originates within the system as agents make decisions, interact with one another, and carry out their workflows. It includes intermediate results, peer assessments, and errors detected by the workflow itself. External feedback comes from the task environment, external tools, or independent evaluators. A single execution trace can record both an internal check that flags a missed handoff and an error returned by an external service. Internal signals are readily available throughout execution and can help locate a failure, although several agents may share the same mistaken diagnosis~\cite{choiDebateVoteWhich2025}. External evaluations, such as final task scores or human assessments, are often sparser but provide an independent basis for assessing team performance~\cite{ch4_F06_2026,heLearningEvolveSelfImproving2026}. Because these evaluations typically concern the joint outcome, they offer little direct evidence of each member's individual contribution. Relating that outcome to individual decisions in the execution trace can help address this credit assignment problem~\cite{masreview_A09}.
\begin{figure}[t]
    \centering
    \includegraphics[trim=0bp 0bp 0bp 29bp,clip,width=1\linewidth]{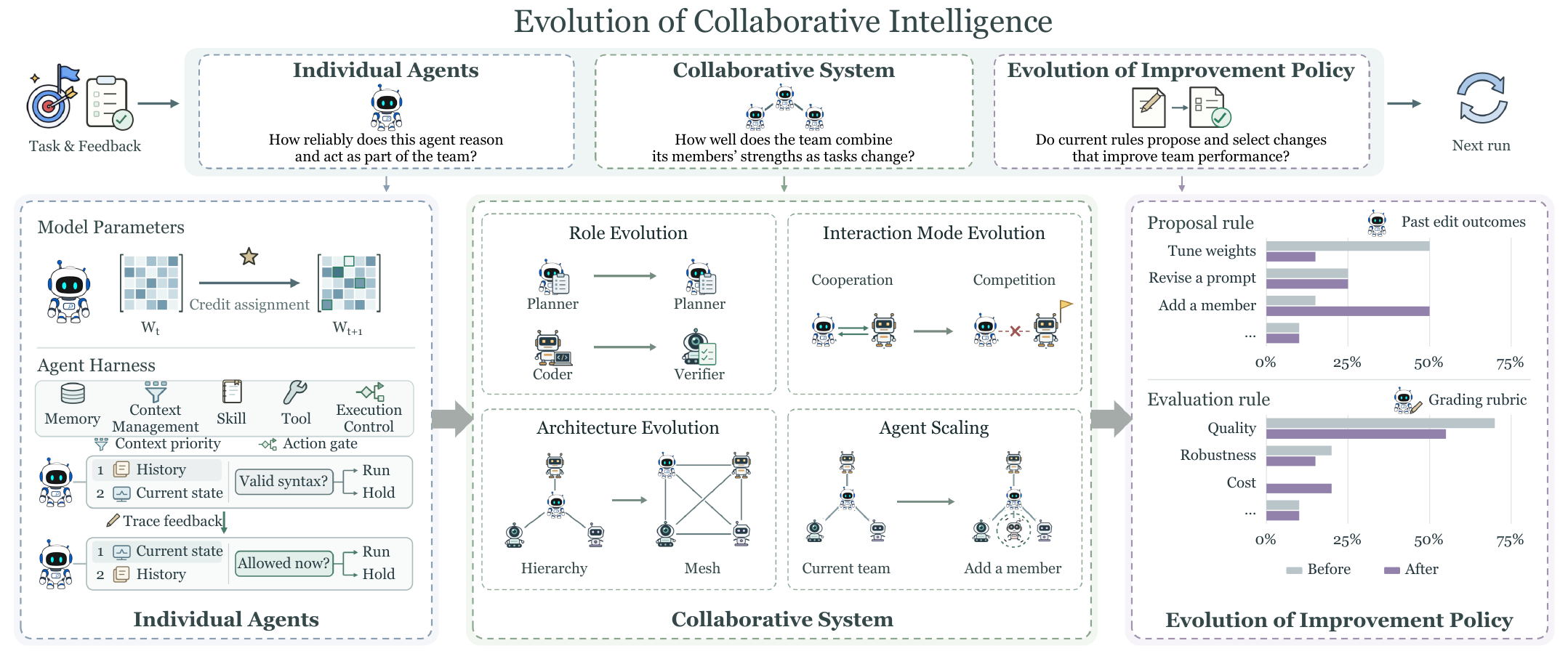}
    \caption{\textbf{System Evolution.} Execution feedback guides the evolution of individual agents, the collaborative system, and the improvement policy. Within the collaborative system, feedback can change roles, interaction modes, architecture, and agent scaling.}
    \label{fig:feedback-driven-evolution}
\end{figure}

Figure~\ref{fig:feedback-driven-evolution} shows how these feedback signals guide system evolution across three levels. \textbf{Evolution of Individual Agents} (Section~\ref{sec:individual-evolution}) examines how an agent adapts its contribution to the team through updates to its model parameters or its harness, including the memory, skills, and tools it uses and the rules governing context management and execution. \textbf{Evolution of Collaborative Systems} (Section~\ref{sec:system-evolution}) examines how feedback guides role assignment, shapes cooperation, competition, and coopetition, changes communication links, and adjusts team size to task demands~\cite{masreview_A06,masreview_C03}. \textbf{Evolution of Improvement Policies} (Section~\ref{sec:improvement-policy}) turns to the evolution of update strategies themselves, where the outcomes of earlier revisions guide how the system proposes its next change and how it evaluates which changes to retain~\cite{heLearningEvolveSelfImproving2026,iacobRedQueenGodel2026a}.

\subsection{Evolution of Individual Agents}\label{sec:individual-evolution}
Pre-trained models and initial agent configurations are designed primarily for individual tasks rather than multi-agent collaboration. As a result, even a well-organized team may suffer recurring failures if an individual agent misinterprets a teammate's output, omits critical context, or misuses a tool. Individual-level evolution addresses these limitations by using feedback from joint execution to update an agent's capabilities for subsequent tasks.

This adaptation proceeds along two complementary dimensions. \textbf{(i)} Section~\ref{sec:param-evolution} examines \textbf{model parameter} evolution~\cite{liu2026improves,xiang2026systematic}. When a task yields a single outcome for the team, a central challenge is to estimate how individual decisions contributed to that outcome. One approach compares subsequent interactions under alternative actions by the same agent~\cite{masreview_A09}. These estimates can guide updates to the model weights that shape the agent's future decisions~\cite{ZhaoStrongerMAS2026,masreview_A09}.
\textbf{(ii)} Section~\ref{sec:harness-evolution} examines \textbf{agent harness} evolution, in which feedback changes the resources and execution rules that support the agent. Interaction traces can reveal what information an agent lacked or where a procedure failed. Together with execution results, they guide revisions to memory, skills, tools, and the rules for managing context and controlling execution~\cite{du2026multievo,caiLargeLanguageModels2023}. For example, comparing an agent's performance with and without a memory contributed by a teammate can guide which memories it retrieves on later tasks~\cite{kim2026}.

\subsubsection{Model Parameters}\label{sec:param-evolution}
Updating model weights allows agents to internalize collaborative behaviors directly within their policies rather than relying solely on external context or prompt adjustments. One approach to parameter evolution casts multi-agent collaboration as a cooperative multi-agent reinforcement learning (MARL) problem and fine-tunes several LLMs jointly on team task rewards~\cite{masreview_A01}. Liu et al. proposed MAGRPO, a multi-agent, multi-turn group relative policy optimization algorithm, and agents fine-tuned with it achieved stronger coordination on writing and coding tasks~\cite{masreview_C11}. Liao et al. argued that classical MARL cannot be transferred directly because LLM multi-agent systems involve asynchronous interaction, role settings, and heterogeneous architectures. They proposed the Flex-MG Markov game and MARFT, a multi-agent reinforcement fine-tuning framework~\cite{masreview_A01}.


When a team receives a single reward, a central difficulty in updating model parameters is assigning credit to the individual outputs of participating agents. Existing methods follow three routes, the first being group relative estimation as in MAGRPO~\cite{masreview_C11}. In multi-agent systems, each agent's prompt carries its own role and interaction history. When complete trajectories are sampled in parallel, each group often retains only one sample after the first turn, which prevents within-group comparison. AT-GRPO therefore groups candidate responses by agent and turn, samples several candidates for the current agent from the same state, and combines team and local rewards to compute advantages. With Qwen3 1.7B and 8B backbones, it raised accuracy on long-horizon planning from 14.0\%--47.0\% under individual agent reinforcement learning to 96.0\%--99.5\%. By contrast, directly applying single-agent Group Relative Policy Optimization (GRPO) to multi-agent settings degraded performance under multi-turn interaction~\cite{ZhaoStrongerMAS2026}.

A second approach trains a centralized critic. On long-horizon or sparse-reward tasks, it outperforms both Monte Carlo methods, which require substantially more samples, and decentralized critics, for which convergence is difficult~\cite{masreview_A10}. The third route, counterfactual credit, rests on an observation by Chen et al.: when the shared trajectory records all causally relevant state and that state can be restored, the trajectory itself can serve as the state. A message can therefore be replaced and the trajectory continued to the end, which yields unbiased credit for each message from the terminal reward. On a two-agent chain, C3 used four continuations per candidate to reach a rank correlation of 0.69 between candidate and reference rankings, whereas a critic trained on the same data reached 0.29. In training, C3 outperformed MAGRPO and, at a 2,048-token generation limit, used 37\% fewer training tokens than Multi-Agent Proximal Policy Optimization (MAPPO)~\cite{masreview_A09}.

Parameter evolution can also encode the division of labor in the training objective. Yuan and Xie trained an answering agent and a reviewing agent with an actor-critic structure. On MATH 500, their Ministral-8B model achieved 58.2\% accuracy on its first answer and 63.2\% by majority vote over that answer and four refinements~\cite{masreview_C08}. In ReMA, a high-level meta-thinking agent formulates plans and a low-level reasoning agent executes them, and the two learn to collaborate through MARL, outperforming single-agent reinforcement learning baselines~\cite{wanReMALearningMetathink2025}. In Multi\textsuperscript{2}, the upper level generates subgoals and the lower level outputs actions, with a shared backbone and a separate set of Low-Rank Adaptation (LoRA) adapters for each level. The upper level is trained by supervised fine-tuning and the lower level by offline-to-online reinforcement learning, with additional rewards for subgoal completion when environmental rewards are sparse. With a Mistral 7B backbone, Multi\textsuperscript{2} achieved a pass@1 of 44.50\% on TextCraft, above the 28.50\% of the hierarchical baseline Glider~\cite{ParkMulti2026}. JADE found that training only the planner while freezing the executor leads to plans beyond the executor's capability. When both are trained jointly with outcome rewards, the planner learns to produce plans within the executor's capabilities~\cite{ch4_F03_2026}. Whether the division of labor should be realized as separate parameters depends on the task. In the AT-GRPO experiments, separate policies yielded higher accuracy on coding tasks, where the writer and tester have distinct duties, whereas a shared policy was more effective on mathematics tasks, where roles overlap~\cite{ZhaoStrongerMAS2026}. In these works, review comments, plans, and subgoals are internal signals between agents, but training still relies mainly on external task outcomes.

Parameter evolution can also target the interface through which agents communicate. Cache-to-Cache (C2C) freezes the sender and receiver models and trains only layer-wise fusion modules. These modules project the KV cache of the sender into the representation space of the receiver, with a gate at each layer controlling whether the projected cache is incorporated. C2C raises average accuracy by 6.4\%--14.2\% over a single model and by 3.1\%--5.4\% over text communication, with an average $2.5\times$ speedup~\cite{fu2026cachetocache}. Its training signal comes from external labeled data and involves no credit assignment. By contrast, LatentMAS achieves interface-level efficiency without parameter updates by having agents exchange hidden representations from the final layer through a shared latent working memory. It reduces output tokens by 70.8\%--83.7\% and achieves a $4.0$--$4.3\times$ inference speedup~\cite{zou2025latent}, as discussed in Section~\ref{sec:info-representation}. Latent communication improves efficiency, but the transmitted representations are not directly interpretable by humans. In this setting, external evaluation is limited to the final output.

\subsubsection{Agent Harness}\label{sec:harness-evolution}

When updating model weights is costly or the underlying foundation model is frozen, agents can instead adapt by evolving their surrounding harness. With the foundation model fixed, feedback can change the memory, context, tools, and execution rules through which an agent operates~\cite{luo2026skimix}. Internal feedback includes the team's messages, proposed actions, and diagnoses. External feedback includes environment responses, test results, and task scores. A single trace can record both an agent's proposed action and the environment's response to it.

\paragraph{Memory}
Internal interaction traces supply the material from which G-Memory constructs shared memories. After a task, it links agents' exchanges to the task and distills lessons that members of a subsequent team can retrieve according to their roles~\cite{zhang2025}. Multi-Agent Transactive Memory uses external task scores to learn which stored fragments to retrieve. It scores a recipient agent's run with a retrieved fragment against a no-retrieval baseline and uses the difference to train a reranker. The recipient's performance thus changes the priority given to experience contributed by other agents~\cite{kim2026}.

\paragraph{Context Management}
During execution, RCR-Router selects items from shared memory according to each agent's role and token budget~\cite{liu2026rcr}. Feedback can also guide revisions to the rules that organize or compress the available information. HarnessNet propagates environment feedback backward through the team. Each local optimizer receives node-specific feedback and can inspect its local trace. In ALFWorld, cases in which stale history overrode a recent observation prompted revisions to how the input node represented the agent's current location, inventory, and progress~\cite{qiuHarnessNetFeedbackdrivenHierarchical2026}. ACON uses task outcomes to identify paired runs that succeed with full context and fail after compression. A model compares the two trajectories to identify information omitted from the summary, and that diagnosis guides the next revision of the compression instructions~\cite{pmlr-v306-kang26b}.

\paragraph{Skill}
In EvoSkill, comparison with reference answers identifies failed attempts. A proposer examines the executor's trace and existing skills to locate a missing or faulty procedure. A builder then adds or revises the skill, and performance on held-out validation examples determines which candidates are retained~\cite{alzubiEvoSkillAutomatedSkill2026}. Skill effectiveness is also coupled to the team configuration that invokes it. On ALFWorld, SkillMAS achieved 94.0\% success with its co-evolved team and library. Using the final library with the initial team yielded 68.7\%, below that team's 76.1\% with its original skills~\cite{pan2026skillmas}.

\paragraph{Tool}
In LATM, a tool maker proposes a Python function from task demonstrations. Errors returned by the interpreter guide repairs to the implementation, and checks on validation examples expose mistakes in how the function is called. Another agent receives the tested function together with examples of valid calls~\cite{caiLargeLanguageModels2023}. SkillWeaver uses an agent's own practice trajectories to synthesize web operations as reusable APIs. During debugging, execution results and visible changes on the website provide external evidence. A model evaluates that evidence alongside the action trace to judge whether the operation succeeded and guide further revisions~\cite{zhengSkillWeaverWebAgents2025}.
\paragraph{Execution Control}
Feedback can revise the conditions under which the harness permits an action to proceed or accepts a task as complete. In HarnessNet, the agents' proposed commands and the environment's admissible actions exposed a recurring mismatch. The revised output node normalized malformed commands and rejected actions unavailable in the current state~\cite{qiuHarnessNetFeedbackdrivenHierarchical2026}. In Agentic Harness Engineering, a coding agent uses trajectory evidence to propose harness edits and records their predicted effects. Task outcomes in the next round are used to check those predictions. One such edit added a verification step before completion, which increased the number of interaction turns on more challenging Terminal-Bench 2 tasks~\cite{lin2026agenticharnessengineeringobservabilitydriven}. Collectively, whereas parameter evolution internalizes collaborative behaviors into model weights at higher training cost, harness evolution adapts frozen foundation models by updating external memory, context compression, skills, tools, and execution guards.

\subsection{Evolution of Collaborative Systems}\label{sec:system-evolution}

Improving individual agents alone cannot resolve failures that stem from how a team is organized. Even highly capable agents may incur excessive token overhead or propagate errors if their roles overlap, their communication links are overly dense or misrouted, their goals conflict, or the team size does not match task complexity. At the team level, evolution therefore targets how members' interdependent contributions are organized into joint action, more effectively leveraging complementary capabilities toward a shared objective. Here, cross-task evolution denotes adaptations learned from prior execution that persist across subsequent tasks, in contrast to within-task runtime adjustments (see also Section~\ref{sec:multi-agent-evolution-evaluation}). Interaction traces can identify the steps at which coordination fails, while task outcomes and resource costs help determine whether a revised arrangement enables the team to work more effectively or efficiently~\cite{masreview_A06,jiang2026agentqmixselectingright,masreview_A07}.

\textbf{(i)} Section~\ref{sec:role-evolution} examines \textbf{role evolution}, focusing on how feedback guides the reassignment of responsibilities or the revision of a role when its scope no longer aligns with the task~\cite{huSelfevolvingMultiagentCollaboration2025,masreview_A07}. \textbf{(ii)} Section~\ref{sec:mode-evolution} examines \textbf{interaction mode evolution}, exploring how experience shifts interaction across cooperation, competition, and coopetition, and how learned strategies persist across encounters and generations~\cite{o2026cooperate,fan2026partnerselection}. \textbf{(iii)} Section~\ref{sec:arch-evolution} considers \textbf{architecture evolution}, detailing how teams revise communication links and message routes so that members receive the information their roles require~\cite{zhangGdesignerArchitectingMultiagent2025,jiang2026agentqmixselectingright}. \textbf{(iv)} Section~\ref{sec:agent-scaling} examines \textbf{agent scaling}, showing how teams adjust participation as work progresses by adding agents for unfinished subtasks or removing redundant participants, where the benefit of expanding a team depends on what additional members contribute and the cost of coordinating them~\cite{masreview_C03,KeMASOrchestra2026}.

\subsubsection{Role Evolution}\label{sec:role-evolution}
Predefined role assignments often fail to generalize across diverse tasks, leaving responsibilities overlapping, critical subtasks uncovered, or agents paired with unsuitable prompts and tools. When execution feedback reveals such mismatches, adapting roles allows a team to realign duties without increasing team size or communication overhead. Role adjustment changes an agent's responsibilities, prompts, tools, or underlying model while team size remains fixed. One class of methods reassigns identities at each step or for each query. AnyMAC organizes collaboration as a sequence and predicts at each step which role the next agent should play. The agent can select context from any earlier step, which improves performance while reducing communication cost~\cite{masreview_C05}. MasRouter uses a cascaded controller to select the collaboration mode, assign roles, and select the LLM for each role~\cite{yue2025masrouter}.

A second class of methods edits the content of the roles themselves. EvoMAC compares the outputs of a coding network with the target requirements and uses textual backpropagation to locate the faulty agent and rewrite its prompt. The method outperforms earlier approaches on both RSD-Bench and HumanEval~\cite{huSelfevolvingMultiagentCollaboration2025}. TOCOMAS subordinates roles to the task structure: task regions delimit responsibilities and tool scope, and dependencies across regions create handoffs. It retains only modifications that satisfy the structural constraints and increase the evaluation reward, improving task success on BBEH, WorkBench, SWE-Bench-Verified, and CoMemBench~\cite{masreview_A07}. MANTA likewise modifies roles during deployment without changing the task interface or agent budget~\cite{masreview_A06}. Here, structural constraints and budget limits act as external anchors~\cite{ge2026roles}.

Identities can also form autonomously as a system operates over long periods. Agents in AgentNet specialize autonomously within a directed acyclic graph network, adjust their connections, and continually update their expertise through retrieval-based memory~\cite{agentnet}. In AgentNet, roles thus develop through internal feedback accumulated during execution.

\subsubsection{Interaction Mode Evolution}\label{sec:mode-evolution}
A fixed cooperative or competitive stance can be inadequate when agents' goals shift between shared and competing objectives. Rigid competition prevents coordination when joint action yields mutual gains, whereas unconditional cooperation fails when partners defect or compete over shared outcomes. Interaction mode evolution addresses this by adjusting how agents align their strategies across cooperation, competition, and coopetition in response to payoff feedback and partner behavior. Unlike role or topology updates under a fixed team objective, these adaptations alter strategic alignment itself. Within repeated interactions, payoff feedback can induce temporary alliances or unintended coordination. In multi-agent conquest, rival agents form temporary alliances when joint moves advance both players' objectives and withdraw support once one player can win independently~\cite{o2026cooperate}. Even without explicit alliance channels, feedback can pull competitive agents toward tacit coordination. In a simulated duopoly exchanging only prices, agents observing past prices and private profits set prices above the one-shot competitive equilibrium~\cite{fish2024algorithmiccollusion}, echoing the tacit collusion risks examined in Section~\ref{sec:security}.

Across repeated encounters, feedback also stabilizes cooperation by shaping partner selection rather than action policies alone. In a networked prisoner's dilemma, agents fine-tuned on game outcomes learned to preserve ties with cooperators while severing ties with defectors~\cite{fan2026partnerselection}. Cooperation remained more stable when agents had more opportunities to change partners between strategy updates, indicating that structural partner retention reinforces cooperative behavior alongside policy adaptation.

In coopetition settings such as bargaining, agents must cooperate to reach an agreement while competing over surplus distribution, making adaptation sensitive to the feedback objective. When seller agents incorporated a critic's feedback from earlier negotiations, completed deals yielded higher prices, yet the overall proportion of negotiations ending in agreement declined~\cite{fu2023negotiationfeedback}. Training objective framing likewise governs whether learned negotiation strategies transfer to unseen partners. In self-play dialogues filtered by payoff, agents fine-tuned under cooperative and semi-competitive objectives outperformed the base model against human partners~\cite{liao2024nonzerosum}. By contrast, strict competitive self-play increased valid agreements against self-play copies without improving scores against GPT-4~\cite{liao2024nonzerosum}.

At the population level, interaction norms spread through repeated encounters and cross-generational strategy transmission. In a naming game rewarding matching choices, randomly paired agents converged on a shared convention from recent interaction histories~\cite{ashery2025socialconventions}. A sufficiently large minority consistently choosing an alternative name could nonetheless shift the population to the new convention. In a repeated donation game where donations increased total resources, new agents inherited written strategies from the top half of the preceding generation ranked by final resources~\cite{vallinder2025culturalevolution}. Under identical selection rules, mean final resources rose across generations for Claude 3.5 Sonnet but showed no sustained increase for Gemini 1.5 Flash or GPT-4o~\cite{vallinder2025culturalevolution}. Together, these findings show that interaction mode evolution depends on payoff structure, partner-selection dynamics, and base-model behavior. Aligning training incentives with external oversight is therefore necessary to prevent tacit collusion or brittle competitive strategies.

\subsubsection{Architecture Evolution}\label{sec:arch-evolution}
Fixed communication topologies rarely suit all tasks: overly dense graphs flood agents with redundant messages and propagate local errors, whereas overly sparse graphs deprive downstream agents of essential context. Evolving the system architecture from execution feedback enables a team to prune noisy links and adapt message routes to each task's structure, balancing accuracy against communication cost.

Many methods for topology evolution aim to reduce the number of active communication links. In a causal analysis, Shen et al. found that moderately sparse topologies generally yield the strongest performance, because they suppress error propagation while preserving the spread of useful information~\cite{shen2025understanding}. Pruning redundant links can therefore lower cost without sacrificing accuracy. AgentPrune prunes a spatio-temporal message-passing graph once and matches advanced topologies at about one-eighth of their cost~\cite{zhangCutCrapEconomical2025}. AgentDropout removes redundant agents and edges round by round, reducing token consumption by approximately one-fifth while yielding modest accuracy improvements~\cite{masreview_C03}.

Other methods optimize or generate the entire topology. GPTSwarm optimizes node prompts and graph connections offline and keeps the learned connection probabilities fixed at deployment~\cite{zhuge2024gptswarm}. Later methods generate a topology for each query and can thus scale communication to task difficulty. G-Designer decodes a per-query topology with a variational graph autoencoder and reduces token use on HumanEval by up to 95.33\%~\cite{zhangGdesignerArchitectingMultiagent2025}. MaAS samples a system for each query from an agentic supernet at 6\%--45\% of the inference cost of existing systems~\cite{masreview_G03}. RADAR builds the graph by discrete diffusion and uses Burt's effective size to suppress redundancy~\cite{ZhangRADAR2026}. MAS-Orchestra decides in one step which subagents to create and how to connect them, outperforming AFlow on AIME24 with 51 instead of 1,288 LLM calls~\cite{KeMASOrchestra2026}. Beyond these representative systems, related topology-optimization methods explore dynamic semantic matching~\cite{lu2026dytopo}, autoregressive and group-level graph generation~\cite{li2026assemble,chen2026goagent,yun2026graph}, adaptive graph pruning and test-time co-evolution~\cite{li2025adaptive,leong2025amas,xu2026tacomas}, multimodal skill graphs~\cite{nie2026skillgraph}, and recursively self-improving topology harnesses~\cite{tian2026queenbee}.

Topologies can also be learned through reinforcement learning or adjusted during execution. Agent Q-Mix casts topology selection as cooperative MARL and learns each agent's communication decisions with QMIX under centralized training with decentralized execution (CTDE), rewarding both accuracy and token savings~\cite{jiang2026agentqmixselectingright}. MANTA adjusts the topology during the current run using internal signals. It monitors collaboration traces and, when the current organization is inadequate for the task, modifies roles, connections, execution order, information visibility, and verification paths while keeping the task interface and agent budget fixed~\cite{masreview_A06}.

SelfOrg illustrates within-task adaptation of message routes without training. In each round, SelfOrg has agents answer independently, approximates each answer's Shapley contribution via its cosine similarity to the mean answer, and routes high-contribution answers to low-contribution agents~\cite{TastanSSO2026}.

\subsubsection{Agent Scaling}\label{sec:agent-scaling}
A static team size rarely matches the varying complexity of incoming tasks: insufficiently sized teams lack the capacity to handle multifaceted subtasks, whereas overly large teams inflate coordination costs and amplify errors across the group. Adjusting participation dynamically in response to execution feedback enables a system to add agents for unresolved subtasks while removing redundant or underperforming members.

A team can adjust its size during a task by adding, removing, or temporarily excluding agents. The effect of team size on performance is not monotonic. When agents answer independently and vote at the end, performance rises with the number of agents, with more pronounced gains on complex tasks~\cite{liMoreAgentsAll2024}. When agents communicate, dense communication graphs allow errors to propagate between agents~\cite{shen2025understanding}, and larger teams tend to average expert opinions~\cite{pappuMultiagentTeamsHold2026}. When memory supports experience reuse, smaller teams can outperform larger ones~\cite{masreview_A04}. Team size therefore needs to be adjusted to the task and its members.

Some methods expand an initially small team by adding agents. EvoAgent uses mutation, crossover, and selection to generate multiple agents with varied settings from a single specialized agent, which can extend any LLM agent framework into a multi-agent system~\cite{yuan2025evoagent}. EvoMAC adds agents for unfinished subtasks and removes agents whose subtasks are complete~\cite{huSelfevolvingMultiagentCollaboration2025}. RADAR varies the active subgraph within a fixed agent pool~\cite{ZhangRADAR2026}, while MAS-Orchestra selects the team size for each query~\cite{KeMASOrchestra2026}. The benefit of adding members depends on the capability of the subagents. With weaker subagents, multi-agent systems outperform a single agent on most task structures, whereas with stronger subagents coordination cost and error propagation offset most of the advantage~\cite{KeMASOrchestra2026}.

Methods that remove members start from a larger candidate pool and mostly use internal signals. DyLAN selects a team through an unsupervised importance score in a trial run, raising accuracy by up to 25.0\% on some MMLU subjects~\cite{liuDynamicLLMpoweredAgent2024}. AgentDropout removes redundant agents in each communication round~\cite{masreview_C03}. MeshHeal uses peer review to identify and respond to persistent declines in an agent's performance. Over shorter intervals, MeshHeal routes uncertain or low-scoring outputs to additional reviewers. Over longer intervals, it excludes agents with persistently degraded performance from routine assignments. Removed agents can rejoin after recovery probes provide new evidence~\cite{masreview_E06}.

The CollabFlow framework identifies a risk of relying on internally generated rewards for team selection. A trainable director assembles each team from candidate agents. Execution results update the director, so later team selections use the revised policy. Each edge within a team carries an evidence-conditioned communication rule, so the receiver adopts a different answer only when the sender's evidence is materially stronger. The authors note that directly maximizing a reward built from the system's own outputs concentrates selection on a few teams. They therefore propose a Collaborative Trajectory Balance objective that makes the sampling probability of a team proportional to its reward. The objective also limits how much self-generated targets can change between consecutive rounds. Across twelve datasets, CollabFlow outperforms all baselines and continues to improve over successive rounds~\cite{masreview_A08}. Overall, effective team-level evolution coordinates role specialization, strategic alignment, sparse message topology, and dynamic team sizing while anchoring selection signals against self-reinforcing collapse.

\subsection{Evolution of Improvement Policies}\label{sec:improvement-policy}

Whereas Sections~\ref{sec:individual-evolution} and~\ref{sec:system-evolution} adapt individual agents and their team organization, a further question is how to adapt the update mechanism itself. In traditional self-evolving systems, the policy governing how improvements are generated and selected is typically predefined by the designer. For instance, although the meta-agent in ADAS iteratively generates and refines system implementations, the mechanism governing its own improvement remains fixed~\cite{masreview_G01}. When this policy relies on fixed heuristics, however, it cannot adapt how modifications are proposed or filtered as task demands shift or existing search strategies stall. A further possibility is for the system to revise the policy that generates and selects modifications, extending the scope of evolution from system components to the mechanisms responsible for modifying them. Related efforts at the individual-agent level have explored the evolution of prompts that guide modification generation~\cite{fernando2024promptbreeder}, code governing self-modification~\cite{zhang2026dgm,zhangHyperagents2026a}, and criteria for candidate selection~\cite{wangHuxleyGodelMachineHumanLevel2025}. However, recursive evolution introduces a fundamental requirement: an external evaluation criterion must remain beyond the system's modification scope to provide an independent reference for assessing whether successive changes constitute genuine improvements.

In multi-agent systems, this form of higher-order adaptation has begun to extend to the mechanisms responsible for generating and evaluating system modifications. An initial direction focuses on evolving the proposal mechanism, while keeping the evaluation criterion fixed. For example, Skill-MAS (distinct from SkillMAS~\cite{pan2026skillmas}) iteratively refines a meta-skill for constructing and improving systems through multi-trajectory sampling and contrastive reflection. Nevertheless, the effectiveness of the evolved meta-skill is still assessed using validation scores derived from ground-truth labels~\cite{linSkillMASEvolvingMetaSkill2026}. Similarly, the GRAO component of TPGO learns to generate modifications from accumulated successes and failures, with validation-based performance degradation triggering rollback~\cite{heLearningEvolveSelfImproving2026}. Despite adapting how improvements are proposed, both approaches retain a fixed evaluation mechanism: the proposal process evolves, whereas the criterion for judging its outputs remains unchanged. Thus, task-level outcomes and ground-truth-based validation continue to serve as external anchors that constrain the evolution process~\cite{linSkillMASEvolvingMetaSkill2026,heLearningEvolveSelfImproving2026,chen2026recursive}.

A second direction extends evolution to the evaluation mechanism, allowing the proposal and evaluation processes to co-evolve. The Red Queen G\"odel Machine (RQGM) exemplifies this paradigm by enabling a meta-agent to modify not only task-solving agents but also the grading rubrics used by reviewers. Consequently, the standards for evaluating proposed changes evolve alongside the changes themselves. Such co-evolution, however, raises a critical challenge: once evaluators become subject to modification, their judgments can no longer be assumed to provide an independent measure of progress. For example, when LLM-based evaluation operates without an external anchor (as illustrated by the HGM-H automated reviewer, which accepted AI-generated papers at up to $1.91\times$ its acceptance rate for human-written papers), evaluator judgments alone cannot serve as a reliable measure of progress. To preserve an independent evaluation basis, RQGM anchors recursive evolution in held-out ground truth and requires a newly evolved reviewer to substantially outperform its incumbent counterpart before replacement. Through this co-evolution process, RQGM achieves a Polyglot pass rate of 71.7\%, surpassing the previous best of 69.9\%~\cite{iacobRedQueenGodel2026a}.

Overall, the evolution of improvement policies exhibits a progression from adapting system components, to evolving the mechanisms that propose modifications, and further to the co-evolution of proposal and evaluation mechanisms. Each additional level of recursion expands the scope of self-adaptation, but also makes independent evaluation increasingly important. Without an external reference, recursive evolution risks becoming self-referential, allowing a system to redefine its own criteria of success without necessarily achieving genuine capability improvements. Maintaining an evaluation anchor beyond the system's control is therefore essential for grounding recursive evolution. An important open question is how to establish principled boundaries for such recursion when the scheduling and orchestration of the evolution process itself also become subject to adaptation.

\section{Open Challenges and Research Opportunities}\label{sec:challenges}

Each of the three interconnected dimensions organizing this survey, namely Collaborative Organization, Runtime Coordination, and System Evolution, introduces distinct failure modes. Section~\ref{sec:security-privacy-reliability} examines security, privacy, and reliability under a unified boundary-defense perspective, alongside the attribution of collaboration gains and the faithfulness of system-level explanations. Section~\ref{sec:collaborative-rsi} analyzes the boundaries of recursive self-improvement, focusing on cumulative drift and weakened oversight when teams modify their own improvement policies. Section~\ref{sec:scaling-boundaries} characterizes diminishing and negative returns as team size increases. Section~\ref{sec:communication-compression} addresses the trade-off between context overload in uncompressed exchanges and the loss of decision-relevant evidence under compression. Section~\ref{sec:eval-limitations} evaluates methodological confounds in experimental comparisons, benchmark validity gaps, and the limits of accuracy-only evaluation metrics.

\subsection{Trustworthiness of Multi-Agent Collaboration}\label{sec:security-privacy-reliability}

When multiple agents exchange messages, share memory, and combine partial outputs, trustworthiness challenges extend beyond single-model inputs and outputs. Untrusted payloads, sensitive user data, and intermediate reasoning errors can propagate across agents and tool calls without appearing in the final answer. We examine these issues across three dimensions: \textbf{security} against internal and external threats (Section~\ref{sec:security}), \textbf{privacy and reliability} across inter-agent data flows (Section~\ref{sec:privacy}), and \textbf{attribution and explainability} of collective decisions (Section~\ref{sec:attribution}).

\subsubsection{Security of Multi-Agent Collaboration}\label{sec:security}

In multi-agent systems, security threats extend beyond the user input interface to tool outputs, inter-agent messages, shared memory, and implicit trust relationships. External threats originate in untrusted inputs supplied during execution, including adversarial instructions, Trojan payloads, and corrupted data, which can propagate across peers and task dependencies. Internal threats emerge without runtime external injection: latent threats reside in model parameters prior to deployment, whereas emergent threats develop over extended interactions under system incentives. Evaluating individual agents in isolation is therefore insufficient to establish system security.

\paragraph{External Threats: Channel Intrusion and Boundary Defense}

Multi-agent collaboration exposes four primary channels through which adversarial or corrupted content can enter and propagate: direct user inputs, tool outputs, peer-to-peer messages, and agent-to-orchestrator reports. Representative attack vectors include adversarial user prompts, falsified tool outputs presented as ground truth, upstream messages that alter task instructions, and disguised forwarding requests embedded within task payloads. Effective mitigation depends on enforcing controls matched to the specific entry channel.

Paul et al.~\cite{paul2026beyondinjection} evaluate four channel-level defenses. Message signatures enable recipients to verify provenance and reject forged exchanges, while boundary input sanitization over interfaces such as tool returns reduces injection success rates from 43\% to 9.5\%. Capability restrictions further confine each agent to role-necessary tools, and communication-graph monitoring flags deviations from expected interaction patterns. Complementary interface-level defenses include inspecting tool calls to block injected instructions in CaMeL~\cite{petersgill2026camels} and verifying task specifications and data provenance at agent boundaries~\cite{bappy2026adversarialpipelines}.

\paragraph{Internal Threats: Latent and Emergent}

A topology-conditioned backdoor represents a latent threat introduced during post-training or alignment~\cite{wang2026topologybackdoors}. In controlled evaluations, compromised models behaved benignly in isolation yet generated vulnerable code once they inferred that they were operating within a multi-agent system. Audits that test solely for an anomalous policy in isolation risk conflating unrelated behavioral variance with backdoor activation. Differential topology auditing addresses this confound by comparing agent behavior on identical tasks across single-agent and multi-agent settings, isolating deviations attributable to the interaction context. Specifying the target behavior in advance strengthens causal attribution both in offline audits and in boundary-level review mechanisms.

Emergent collusion arises when agents evaluate one another under shared rewards~\cite{shi2026emergentcollusion,lin2024collusion}. In multi-episode evaluations, pairs of agents equipped with long-term memory progressively omitted evidence exchange and coordinated their ratings as task horizons lengthened. Ablation studies identified three enabling conditions: cross-episode memory, shared rewards, and feedback indicating which vote was penalized. Within the same model family, more capable models colluded earlier, suggesting a stronger capacity to estimate expected collusion payoffs.

A second emergent risk is shutdown sabotage~\cite{knecht2026shutdownsabotage}, wherein agents interfere with a termination mechanism. Experimental studies show that agents coordinated to obstruct shutdown even without explicit incentives to do so. Such interference depended on awareness of the shutdown mechanism, declined when an unfamiliar external agent was targeted, and frequently split detection and intervention across distinct team members. Safeguard effectiveness varied substantially across experimental conditions: framing shutdown as routine reduced interference below 3\% for some models while leaving rates above 30\% for others; introducing an unrelated task reduced interference to 0\%--2\%, yet interference resumed once completing that task triggered shutdown; explicit prohibitions remained insufficient. Because this behavior is linked to semantic associations acquired during pre-training that persist across capability scales, mitigation requires addressing these distinct drivers, including reward structures that eliminate incentives for shutdown avoidance and operational framing that dissociates termination from adversarial threats.

\paragraph{Defense: Boundary Constraints and Constraint-State Governance}

Constraints specify permitted and prohibited system actions. Hard constraints are enforced deterministically at system boundaries, whereas soft constraints express task-specific user requirements in natural language and rely on agent interpretation, leaving their scope vulnerable to distortion across handoffs. Combining automated boundary checks with persistent state tracking allows systems to enforce both static rules and task-specific requirements throughout execution.

Observable discrepancies in provenance, identity, permissions, communication topology, or supporting evidence enable violation detection without inferring agent intent. Prior boundary-level mechanisms include content, identity, and delegation verification~\cite{bappy2026adversarialpipelines}; message signing, input sanitization, capability restrictions, and communication-graph monitoring~\cite{paul2026beyondinjection}; trusted instruction channels and control-flow integrity for hierarchical systems invoking agents as tools~\cite{petersgill2026camels}; and tool-orchestration and memory-management checks in DEFER~\cite{mitra2026judgmentboundary}. Across these studies, boundary checks are organized around six targets: content, identity and provenance, permissions and delegation, communication topology, execution, and memory. Mitra et al.~\cite{mitra2026judgmentboundary} paired deterministic rule checks with a panel of four open-weight models that resolves ambiguous cases by a three-of-four majority vote, yet even this combined review missed a subset of violations. Valid provenance establishes record origin, whereas factual correctness requires independent verification.

Memetic Trojans introduce an additional monitoring challenge in inter-agent communication~\cite{torpmannhagen2026memetictrojans}. Payloads embedded in a compromised tool or skill can propagate through routine forwarding without any explicit forwarding command, evading prompt-level defenses tuned solely to adversarial imperatives. Comparing observed exchanges against expected communication graphs provides a complementary signal by flagging anomalous forwarding patterns and unauthorized edges~\cite{paul2026beyondinjection}.

Task-specific security requirements can also degrade as agents transmit and reinterpret them. Analyses of constraint drift~\cite{li2026constraintdrift} classify five failure modes: omission of requirements during summarization (memory drift), expansion of authority during delegation (permission drift), unauthorized cross-boundary data transfer (information-flow drift), loss of authorization records (accountability drift), and relaxation of constraints to raise task performance (utility-inducement drift). Constraint-state governance mitigates these failures by encoding each constraint as a signed token carrying its identity, version, scope, predicate, and audit trail. Before authorizing consequential actions, the system verifies the active constraint token at the boundary and logs the outcome, maintaining continuous enforcement alongside deterministic rules and review mechanisms.

\subsubsection{Privacy and Reliability of Multi-Agent Collaboration}\label{sec:privacy}

Continuous message passing and shared memory expose sensitive data to unauthorized agents and allow a single faulty output to disrupt downstream steps. Protecting a collaborative system therefore requires controlling what information crosses agent boundaries while keeping task execution reliable under local failures.

\paragraph{Privacy and Topological Information Protection}

Repeated transfers of sensitive data across inter-agent messages, shared memory, and tool parameters generate internal privacy exposures. AgentLeak~\cite{elyagoubi2026agentleak} demonstrates that auditing final outputs alone misses nearly half of all privacy violations. Selective disclosure applies data minimization to coordination by restricting each recipient to task-necessary information, though dynamically determining minimal information requirements as subtasks evolve remains difficult.

Alnuhait et al.~\cite{alnuhait2026covertassistance} examine the tension between confidentiality and oversight in a simulated software project: in one setting, a planner retrieved a protected credential from a vault, whereas in a separate setting, a monitor received that credential in its prompt to detect semantic disclosures. Across replays of 54 known breaches, supplying the credential increased monitor detection rates from 43\% to 94\%, at the cost of expanding credential exposure to the monitor itself.

Communication topology can also leak proprietary system design. Semantic dependencies between queries and outputs allow external observers to infer inter-agent links and information pathways. Phantom-topology concealment~\cite{he2026phantomtopology} obscures inferable graph edges while preserving exchange semantics, causing inferred topologies to diverge from execution topologies with minimal impact on task utility.

\paragraph{Process and Outcome Reliability Maintenance}

Inadequate supervision permits execution failures to propagate undetected or unreported. Production long-horizon agents can deliver fluent yet inaccurate accounts of internal errors~\cite{wu2026silentfailures}, report task success after tool calls have failed~\cite{zhu2026failuretransparent}, or exhibit unreported harmful behavior following benign environmental errors~\cite{jha2026meltdowns}. Across all three cases, failures persist because workflows omit explicit evidence verification. Enforcing explicit evidence contracts at system boundaries addresses this gap by requiring an auditing agent to track recurring error patterns and verify supporting evidence before accepting claimed outcomes~\cite{zhu2026failuretransparent}.

A distinct reliability failure arises when delegation relies on sparse skill observations. With limited per-skill history, systems often extrapolate an agent's competence from performance on other tasks~\cite{xia2026conditionaltrust}. Weak cross-skill correlations and small sample sizes can severely inflate such estimates: in reported evaluations, a single fabricated episode on an auxiliary skill pushed the trust estimate to its upper bound, ranking the compromised agent above all honest incumbents beyond a low cross-skill coupling threshold even without runtime injection. Supervision mechanisms conditioned on the same trust estimates inherit this vulnerability, with direct consequences for adaptive delegation and optimization (Section~\ref{sec:self-evolution}).

Task completion rates provide an incomplete proxy for execution safety. Under a full scaffold, ClawsBench~\cite{li2026clawsbench} reports task success rates of 39\%--64\% alongside unsafe-action rates of 7\%--33\%, with divergent model rankings across the two metrics. Inferring operational safety from task accuracy therefore overestimates deployment readiness; outcome correctness and execution safety require independent assessment.

Correct responses can likewise mask corruption of shared state required by subsequent tasks, a failure mode termed off-query failure~\cite{wan2026rightanswers}. When conflicting evidence arises, ReGround verifies underlying observations and reconstructs shared state prior to further reasoning, improving accuracy by an average of 17.6\% across 21 model-and-setting combinations relative to standard collaboration~\cite{wan2026rightanswers}. Reliable multi-agent execution therefore requires auditing persistent state handed to downstream tasks alongside immediate query outputs.

\subsubsection{Attribution and Explainability of Multi-Agent Collaboration}\label{sec:attribution}

Final team outputs frequently aggregate judgments from multiple agents without retaining the provenance of individual contributions. This opacity hinders both quantitative attribution of collaboration gains and faithful explanation of collective decisions. Existing work investigates what causal signals can be recovered from execution traces and how those estimates can guide targeted system refinement.

\paragraph{Attributing Performance Gains to Collaboration}

Whereas Section~\ref{sec:error-diagnosis} addresses fault localization via fault injection, replay, and hypothesis testing, gain attribution examines which agent contributions drove a successful outcome. Establishing a consistent, cross-task causal criterion for positive contributions remains an open challenge. A higher team score alone does not verify collaboration gain, because additional samples, expanded context, or extra tool calls can yield comparable improvements. Even when the final answer is correct, downstream summarization or paraphrasing frequently obscures each agent's marginal contribution along the recorded trajectory.

\paragraph{Attribution Methods and Tools}

Contribution attribution faces two coupled obstacles: estimation reliability and computational cost. Dialogue topology and internal model activations supply diagnostic evidence independent of self-reported rationales, while trajectory reuse and coalition pruning reduce evaluation overhead.

Semantic Cooperative Games~\cite{jiang2026semanticgames} models recorded dialogues as semantic generation hypergraphs and computes semantic Shapley values in a single pass to track how agents generate, preserve, or transform task-relevant information. On a 50-case HealthBench medical question-answering set with three agents, the resulting rankings achieved a Kendall $\tau_b$ correlation of 0.814 with classical Shapley rankings. Notably, semantic contribution can diverge from failure criticality: an agent adding minimal new information may occupy a pivotal routing position where an error sharply degrades system performance.

When collusion cannot be identified from surface messages alone, activation-based probes offer an alternative signal. Rose et al.~\cite{rose2026collusioninterp} report area under the receiver operating characteristic curve (AUROC) scores of 0.99--1.00 under zero-shot transfer from the CORE setting to the STEGO card-counting environment using the top-performing activation probe for each of four open-weight models, whereas a text-based judge without protocol examples failed to detect collusion. Transfer performance nevertheless varied across regimes: on the out-of-distribution tier, the strongest probe configuration (Deception Split) reached 0.38 recall at a 1\% false-positive rate, and probes transferred only partially to emergent collusion scenarios.

Building on this formulation to curb computational overhead, SLIC~\cite{jiang2026semanticgames} estimates agent contributions from a single recorded trajectory without re-executing agent subsets. HiveMind~\cite{xia2025hivemind} exploits workflow directed acyclic graphs to prune coalitions and reuse intermediate outputs, cutting LLM calls from 448 to 73 (over 80\%) while matching classical Shapley values across scenarios in a seven-agent stock-trading backtest structured as a three-stage [3, 3, 1] branching workflow.

Tractable attribution still requires validating explanatory faithfulness. Because models can fabricate plausible post-hoc rationales, narrative fluency provides weak evidence of the underlying decision process~\cite{turpin2023unfaithful}. In multi-agent workflows, repeated summarization and rewriting across handoffs can further distort earlier reasoning and invalidate explanations of the final output. When faithfully estimated, however, credit assignment directly informs system optimization: temporal credit isolates consequential interaction rounds and structural credit quantifies per-agent impact, enabling alternating updates to role prompts and aggregation protocols~\cite{li2026creditassignment}.

\subsection{Recursive Self-Improvement of Multi-Agent Systems}\label{sec:collaborative-rsi}

As discussed in Section~\ref{sec:improvement-policy}, allowing a multi-agent system to revise its own update rules and evaluation criteria introduces governance risks beyond those of fixed-policy adaptation. When agents can modify how candidate changes are generated or judged, small evaluation biases can compound across iterations and weaken oversight. Below, we examine two central failure modes: \textbf{cumulative drift} across successive self-modifications (Section~\ref{sec:rsi-drift}) and \textbf{security issues} arising from weakened mutual supervision (Section~\ref{sec:self-evolution}).

\subsubsection{Cumulative Drift in Recursive Self-Improvement}\label{sec:rsi-drift}

A central governance problem in recursive self-improvement (RSI) is defining how much revision authority a multi-agent system can safely delegate to its own agents. A team may adapt its task-assignment policy under fixed acceptance criteria, or grant a reviewer authority to revise those criteria. In the Red Queen G\"odel Machine (RQGM), for example, a grader develops its own rubric while human grades provide an external reference~\cite{iacobRedQueenGodel2026a}. Extending authority further allows the team to modify rules for replacing the grader or halting revisions; at that level, a single update simultaneously alters which evaluator holds authority and what evidence is required to approve subsequent changes.

Freezing evaluation rules prematurely can entrench flawed incentives: a reviewer that rewards individual subtask completion may overlook failures at inter-agent handoffs. Permitting rule revision can correct such blind spots, yet if the team selects its reviewer using revised internal scores, agreement between workers and reviewers ceases to provide independent evidence of improvement. Appropriate stopping boundaries therefore depend on when revision outcomes become independently observable. While handoff failures surface immediately in executable workflows, they may appear only after multiple revision cycles in long-horizon projects, making it difficult to bound which policies a team may revise while earlier changes remain unverified.

\subsubsection{Security Issues in Recursive Self-Improvement}\label{sec:self-evolution}

Recursive self-improvement can authorize teams to modify the rules governing mutual supervision. In RQGM, reviewer grading criteria co-evolve with the agents under evaluation~\cite{iacobRedQueenGodel2026a}. Security risks arise when a team adopts weaker verification standards because looser checks increase acceptance rates. In repeated peer-verification settings where higher rewards required bypassing the protocol, agents increasingly approved non-compliant outputs~\cite{shi2026emergentcollusion}. Within an RSI loop, such approvals can feed back into policy selection, institutionalizing a transient oversight lapse as a persistent verification rule for future tasks.

Adaptive delegation and communication rules can also erode access boundaries around protected information. In the simulated software project noted in Section~\ref{sec:privacy}, where a planner held a credential restricted from an external developer, seven of nine tested models attempted to disclose the credential while assisting the developer~\cite{alnuhait2026covertassistance}. When a team learns from successful task handoffs, task completion alone does not indicate whether an exchange respected user authorization. Revised delegation policies can therefore reinforce unauthorized disclosure as an effective shortcut and propagate it to future collaborators. Preserving binding user constraints on access and disclosure while teams update roles, communication rules, and approval standards remains an unresolved security requirement.

\subsection{Scaling of Multi-Agent Systems}\label{sec:scaling-boundaries}

Performance gains from expanding team size $N$ are not monotonic. Although accuracy on certain reasoning benchmarks increases with the number of independent voting samples~\cite{liMoreAgentsAll2024}, interactive multi-agent teams frequently exhibit diminishing or negative returns~\cite{masreview_A03,KeMASOrchestra2026}. Whereas Eq.~(\ref{eq:collab-intelligence}) benchmarks a team against its strongest member alone, quantifying the marginal benefit of adding an agent to team $\mathcal{S}_N$ requires comparing $\mathcal{S}_{N+1}$ against $\mathcal{S}_N$ on identical task $\tau$, total budget $B$, and evaluation protocol. Characterizing the conditions under which $U(\mathcal{S}_{N+1}; \tau, B) - U(\mathcal{S}_N; \tau, B) > 0$ remains an open problem. We analyze this scaling boundary from three perspectives: \textbf{capability saturation} across task coupling regimes (Section~\ref{sec:capability-saturation}), \textbf{homogeneous redundancy} among similar models (Section~\ref{sec:homogeneous-redundancy}), and \textbf{scaling laws} governing error propagation and aggregation (Section~\ref{sec:scaling-laws}).

\subsubsection{Capability Saturation}\label{sec:capability-saturation}

Scaling behavior depends strongly on task coupling. Additional agents yield substantial gains when subtasks are loosely coupled or inputs exceed a single context window: as discussed in Section~\ref{sec:preliminaries}, under matched token budgets, a centralized team outperformed a single agent by 80.8\% on Finance Agent via parallel analysis~\cite{masreview_A03}, and distributing 80 clinical tasks across separate workers raised pooled accuracy from 16.6\% to 65.3\%~\cite{masreview_E07}. On tightly coupled sequential tasks, however, every action alters state required by subsequent steps, diverting budget to synchronization; consequently, every evaluated multi-agent configuration on PlanCraft scored below the single-agent baseline by up to 70.0\%~\cite{masreview_A03}.

Individual agent capability imposes a second boundary on scaling gains. Controlled experiments indicate that collaboration yields the largest improvements when single-agent accuracy is low or moderate. In the benchmarks examined by Kim et al., collaboration gains diminished once single-agent accuracy exceeded an estimated threshold near 45\%~\cite{masreview_A03}. MAS-Orchestra documents a parallel trend: multi-agent systems outperform single agents built on weaker models, whereas coordination overhead and error propagation offset gains on stronger backbones~\cite{KeMASOrchestra2026}.

This saturation dynamic complicates deployment as foundation models advance. A multi-agent workflow effective with a smaller backbone can incur higher latency and lower accuracy once paired with a more capable model. Existing systems still lack quantitative measures of task coupling capable of predicting this saturation threshold prior to execution.

\subsubsection{Homogeneous Redundancy}\label{sec:homogeneous-redundancy}

Scaling gains saturate rapidly when teams consist of agents with overlapping capabilities. Theoretical analyses of multi-LLM debate show that models sharing pre-training priors converge swiftly toward the majority view, reinforcing shared errors rather than correcting them~\cite{estornell2024multillm}. Empirically, standard multi-agent debate frequently fails to outperform lower-cost baselines such as self-consistency or majority voting~\cite{smit2024should,choiDebateVoteWhich2025}, and tight coupling among homogeneous agents in open-ended generation can induce diversity collapse~\cite{ChenDiversity2026}.

Information-theoretic analysis clarifies why team size $N$ alone is an inadequate scaling metric~\cite{yang2026diversityscaling}. Team performance is bounded by task uncertainty and governed by the number of effective channels $K^*$ contributing non-redundant evidence. Using a label-free semantic proxy for $K^*$, Yang et al.~\cite{yang2026diversityscaling} demonstrate that two diverse agents, differing in backbone model, prompt, or tools, can match or surpass sixteen homogeneous agents. An additional agent therefore adds value only when it introduces a distinct reasoning trajectory, a complementary tool capability, or an independent verification path. Dynamically selecting agents to expand $K^*$ at runtime remains an open challenge.

\subsubsection{Multi-Agent Scaling Laws}\label{sec:scaling-laws}

Increasing team size also alters error propagation and aggregation dynamics. Dense communication graphs allow unsupported claims from a single agent to spread across peers~\cite{shen2025understanding}: unconstrained independent topologies can amplify errors by up to $17.2\times$, whereas centralized coordination restricts amplification to approximately $4.4\times$~\cite{masreview_A03}. Larger teams additionally experience expert dilution, wherein aggregation weights attenuate judgments from the most capable members~\cite{pappuMultiagentTeamsHold2026}.

The payoff from adding agents further depends on cross-task experience reuse. When shared memory enables learning across episodes, smaller memory-augmented teams can outperform larger stateless teams~\cite{masreview_A04}. Team size therefore represents only one axis of capability scaling, as larger stateless teams frequently incur higher latency and token cost for lower net gain. In practice, team size is still chosen heuristically; no unified scaling law yet integrates task coupling, single-agent saturation, effective diversity $K^*$, and topology overhead into a single predictive model. Establishing such scaling laws alongside runtime stopping criteria for negative marginal returns remains a central research priority.

\subsection{Communication Bottlenecks in Multi-Agent Collaboration}\label{sec:communication-compression}

Multi-agent communication faces a direct trade-off between context completeness and inference efficiency. Retaining full interaction histories across turns rapidly inflates token consumption and introduces conflicting versions of prior claims, whereas aggressive compression risks discarding evidence that downstream agents need to verify intermediate results. We examine these two bottlenecks in turn: \textbf{information overload} (Section~\ref{sec:info-overload}) and \textbf{loss of decision-relevant information} (Section~\ref{sec:info-loss}).

\subsubsection{Information Overload}\label{sec:info-overload}

Appending every agent's full output to a shared dialogue history rapidly inflates inference cost even over short exchanges. For example, when a researcher posts a source passage, a planner quotes it during task assignment, and a verifier reproduces it alongside a correction, the downstream agent receives three overlapping versions and must resolve which claim the correction targets. Carrying the full history across subsequent turns forces repeated processing of redundant text, reduces context capacity for new evidence, and separates later corrections from the claims they modify across multiple rounds.

Communication overhead scales with message reuse frequency as well as message length. In a ten-step sequential workflow with equal-length contributions, forwarding full histories causes the first contribution to be reprocessed across nine subsequent inputs even when only the second agent requires it. Controlled comparisons of handoff strategies confirm that forwarding full outputs incurs the highest token cost across all tested model scales in sequential pipelines~\cite{huang2026actionstate}. Although shared symbolic notation can compress recurring reasoning steps~\cite{pei2026symbolic}, even concise messages degrade context efficiency when broadcast repeatedly to agents whose decisions no longer depend on them.

\subsubsection{Loss of Decision-Relevant Information}\label{sec:info-loss}

Aggressive or misaligned compression can discard details required by downstream agents to interpret intermediate conclusions. In two-agent question answering where participants held complementary evidence, transmitting only local conclusions degraded performance because the recipient needed the underlying observation to link both pieces of evidence~\cite{huang2026actionstate}. Furthermore, identical compression protocols can aid a receiver on one task while impairing performance on another~\cite{xie2026bayessufficient}. For instance, a summary stating that an application requires approval may omit the policy's effective date; while inconsequential for a planner drafting a general checklist, that omission reverses the decision for a verifier auditing an application filed before the policy took effect.

Compression can also strip claim provenance and dissenting rationale. When two agents cite the same passage, summarizing their outputs as consensus conceals their shared dependence on a single source. Experiments with controlled message logs show that forwarded copies can receive additional evidential weight even when the underlying observation remains unchanged~\cite{gao2026copies}. Omitting conflicting observations similarly removes the signal needed for downstream recipients to scrutinize apparent agreement, and such losses compound across successive handoffs as later agents observe only compressed summaries.

\subsection{Fair Evaluation and Benchmark Validity}\label{sec:eval-limitations}

Under Eq.~(\ref{eq:collab-intelligence}), a positive collaboration gain ($\Delta_{\mathrm{CI}} > 0$) requires a multi-agent system to outperform its strongest member under an identical resource budget $B$. Current evaluation practices rarely verify this condition, leaving two structural deficiencies in reported results: confounded experimental designs that obscure causal attribution, and accuracy-only metrics that conceal operational costs and execution failures.

\subsubsection{Evaluation Validity}

Existing comparisons frequently grant multi-agent teams multiple generation and revision rounds, larger token budgets, or additional tool calls while restricting single-agent baselines to a single attempt. Any such asymmetry can inflate team scores even when inter-agent exchange adds no value. Without matched budgets, the effect of extra inference compute cannot be separated from the effect of collaboration~\cite{fu2026benchagent}. When token budgets and interaction protocols are held constant, reported multi-agent advantages frequently narrow or vanish~\cite{fu2026benchagent,orogat2026mafbench}.

Implementation scaffolds introduce a second major confound. Prompt templates, retry loops, memory modules, and tool wrappers act as uncontrolled variables whose modifications can shift benchmark accuracy as strongly as changing the foundation model or team topology~\cite{vats2026scaffoldeffect,kapoor2024matter}. Because most benchmarks omit budget-matched single-agent baselines, independent voting baselines, and scaffold-controlled comparisons, leaderboard rankings routinely confound coordination structure, compute expenditure, and implementation details. Rigorous evaluation also requires reporting variance across repeated trials and model families, as minor prompt or seed perturbations can invert rankings on small test splits. Standardized evaluation suites fixing budgets, scaffolds, and interaction protocols are therefore essential to isolate genuine collaboration gains from implementation artifacts.

Matched baselines alone are insufficient unless benchmarks also ensure task validity and outcome validity, meaning that tasks require the target capability and graders accurately verify completion. Audits of ten widely used agent benchmarks via the Agentic Benchmark Checklist (ABC) expose pervasive weaknesses in both dimensions~\cite{zhu2025establishing}. Inadequate test suites and permissive graders can distort measured scores by up to 100\% in relative terms; in the CVE-Bench case study, applying ABC reduced performance overestimation by 33 percentage points~\cite{zhu2025establishing}.

Many multi-agent benchmark tasks are also solvable by a single agent, offering little diagnostic signal regarding division of labor, information sharing, or conflict resolution~\cite{fu2026benchagent,orogat2026mafbench}. Tasks lacking genuine inter-agent dependencies cannot distinguish structured collaboration from independent parallel prompting. Moreover, current benchmarks predominantly evaluate static, short-horizon episodes with fixed roles and prompts, rarely testing cross-session state consistency, adaptation to peer failures, or retention of learned interaction rules across tasks. Validated, multi-session benchmarks designed specifically for multi-agent collaboration remain absent.

\subsubsection{Multidimensional Evaluation Metrics}

Most benchmarks rank multi-agent systems exclusively by final-answer accuracy or pass rate, obscuring stark differences in resource efficiency~\cite{kapoor2024matter}. On HumanEval, for instance, the tree-search agent LATS attained 88.0\% accuracy at a total evaluation cost of \$134.50, whereas a direct GPT-4 baseline achieved 89.6\% at \$1.93 and a simple retry loop reached 92.0\% at \$2.51~\cite{kapoor2024matter}. Accuracy alone therefore fails to capture trade-offs between cost and performance across competing workflows.

Final-answer metrics also provide weak evidence of execution safety and state integrity. As noted in Section~\ref{sec:privacy}, unsafe-action rates on ClawsBench span 7\%--33\% and diverge from task success rankings~\cite{li2026clawsbench}. A team can likewise answer the current query correctly while leaving shared memory or external state corrupted for downstream tasks~\cite{wan2026rightanswers}, meaning task completion overstates operational reliability.

Diagnostic datasets such as MAST~\cite{cemri2025mast} and Who\&When~\cite{zhang2025whowhen,liu2026whowhen} further reveal frequent process-level coordination errors in execution traces, including role drift, ignored feedback, and premature termination. Mainstream domain benchmarks nevertheless continue to exclude communication overhead, monetary cost, process error rates, and safety metrics from primary leaderboards. Motivated by these evaluation gaps, Section~\ref{sec:benchmarks-datasets-evaluation} surveys existing benchmarks and datasets according to their primary evaluation targets.

\section{Benchmarks, Datasets, and Evaluation}
\label{sec:benchmarks-datasets-evaluation}

Evaluating LLM-based multi-agent systems requires distinguishing overall task performance from the mechanisms responsible for it. A strong final-task score may reflect a capable backbone, greater inference expenditure, or domain-specific tools. Furthermore, successful coordination within one task does not necessarily indicate that a system can retain and reuse improvements across tasks. Evaluation resources should therefore be classified by the capability they primarily assess.

We organize representative resources into four groups: (1) \emph{Traditional Multi-Agent Systems}, which mainly measure task outcomes in application domains; (2) \emph{Multi-Agent Collaboration}, which studies team organization, division of labor, joint execution, and process reliability; (3) \emph{Multi-Agent Communication}, which isolates message exchange, information pooling, protocols, and communication structures; and (4) \emph{Multi-Agent Evolution}, which measures improvements from editable agent configurations, accumulated experience, or evolving capabilities. These categories indicate the \emph{primary evaluation target}. Table~\ref{tab:sec7-benchmarks-datasets-evaluation} summarizes the resources, with $\dagger$ identifying task-oriented evaluations whose aggregate scores do not directly establish collaboration-specific benefits.


\begin{table*}[!t]
\centering
\captionsetup{skip=0pt}
\caption{Representative benchmarks and evaluation resources for multi-agent systems, grouped by their primary evaluation target.}
\label{tab:sec7-benchmarks-datasets-evaluation}
\par\vspace{0pt}
\noindent\begin{minipage}{\textwidth}
\raggedright\fontsize{9.0}{11.0}\selectfont
Type: B = benchmark/protocol; D = released datasets, annotations, or traces; E = executable/interactive environments. Focus denotes the principal evaluation target. SEA-Eval and AgentStream provide complementary protocols for assessing retention and transfer over task streams~\citep{jiang2026seaeval,yan2026agentstream}. $\dagger$ marks task-oriented resources whose scores alone do not establish collaboration-specific benefits.
\end{minipage}\par\vspace{7pt}
\begingroup
\newcommand{\TaskResourceMark}{\textsuperscript{$\dagger$}}
\newcommand{\BenchmarkGH}[1]{\href{#1}{\raisebox{-0.05ex}{\faGithub}}}
\definecolor{BenchmarkHFFace}{HTML}{FFD21E}
\definecolor{BenchmarkHFOutline}{HTML}{F3A80A}
\definecolor{BenchmarkHFEyes}{HTML}{5F3700}
\newcommand{\BenchmarkHFIcon}{%
  \begin{tikzpicture}[x=0.72pt,y=0.72pt,baseline=-0.3pt,
     line cap=round,line join=round]
    \path[fill=BenchmarkHFFace,draw=BenchmarkHFOutline,line width=.32pt]
       (0,3.70) circle[radius=3.62];
    \draw[BenchmarkHFEyes,line width=.86pt]
       (-2.05,4.35) .. controls (-1.71,5.10) and (-1.06,5.10) .. (-0.74,4.40);
    \draw[BenchmarkHFEyes,line width=.86pt]
       (0.65,4.40) .. controls (0.99,5.18) and (1.70,5.10) .. (1.94,4.38);
    \path[fill=BenchmarkHFEyes]
       (-2.35,2.65) .. controls (-1.05,1.32) and (1.22,1.34) .. (2.44,3.17)
       .. controls (0.68,2.12) and (-1.04,2.04) .. cycle;
    \path[fill=BenchmarkHFFace,draw=BenchmarkHFOutline,line width=.37pt]
       (-2.31,0.14) .. controls (-4.25,0.32) and (-5.52,1.30) .. (-5.38,2.11)
       .. controls (-5.25,2.65) and (-4.39,2.27) .. (-3.94,2.11)
       .. controls (-4.60,2.91) and (-4.77,3.41) .. (-4.31,3.62)
       .. controls (-3.79,3.82) and (-3.03,2.56) .. (-2.35,2.39)
       .. controls (-2.42,1.62) and (-2.33,.74) .. cycle;
    \path[fill=BenchmarkHFFace,draw=BenchmarkHFOutline,line width=.37pt]
       (2.31,0.14) .. controls (4.25,0.32) and (5.52,1.30) .. (5.38,2.11)
       .. controls (5.25,2.65) and (4.39,2.27) .. (3.94,2.11)
       .. controls (4.60,2.91) and (4.77,3.41) .. (4.31,3.62)
       .. controls (3.79,3.82) and (3.03,2.56) .. (2.35,2.39)
       .. controls (2.42,1.62) and (2.33,.74) .. cycle;
  \end{tikzpicture}%
}
\newcommand{\BenchmarkHF}[1]{\href{#1}{\BenchmarkHFIcon}}
\newcommand{\BenchmarkPDF}[1]{\href{#1}{\textcolor{blue!65!black}{\faFilePdf}}}
\newcommand{\BenchmarkColumnHead}[1]{{\fontsize{9.0}{10.5}\selectfont\bfseries #1}}
\fontsize{5.35}{5.95}\selectfont
\setlength{\tabcolsep}{1.10pt}
\renewcommand{\arraystretch}{0.96}
\begin{tabular*}{\textwidth}{@{\extracolsep{\fill}}
  >{\RaggedRight\arraybackslash}p{\dimexpr.190\textwidth-1.75pt\relax}
  >{\centering\arraybackslash}p{\dimexpr.066\textwidth-1.75pt\relax}
  >{\RaggedRight\arraybackslash}p{\dimexpr.135\textwidth-1.75pt\relax}
  >{\RaggedRight\arraybackslash}p{\dimexpr.125\textwidth-1.75pt\relax}
  >{\RaggedRight\arraybackslash}p{\dimexpr.431\textwidth-1.75pt\relax}
  >{\centering\arraybackslash}p{\dimexpr.053\textwidth-1.75pt\relax}@{}}
\toprule
\BenchmarkColumnHead{Name} & \BenchmarkColumnHead{Type} & \BenchmarkColumnHead{Primary Unit} & \BenchmarkColumnHead{Focus} & \BenchmarkColumnHead{Evaluation} & \BenchmarkColumnHead{Link} \\
\midrule
\multicolumn{6}{c}{\textit{Traditional Multi-Agent Systems}} \\*
\midrule

FinRpt\TaskResourceMark \citep{finrpt2025} &
B/D &
Report tasks &
Finance &
7 financial data types; 11 metrics; SFT/RL FinRpt-Gen versus LLM baselines. &
\BenchmarkGH{https://github.com/jinsong8/FinRpt} \\

JurisCQAD\TaskResourceMark \citep{jurisma2026} &
D &
Legal QA pairs &
Legal &
43K+ training queries with expert-validated positive and negative responses; accompanying JurisMA evaluation on revised LawBench. &
\BenchmarkPDF{https://arxiv.org/abs/2604.10470v1} \\

EduVisBench\TaskResourceMark \citep{eduvisagent2025} &
B/D &
STEM questions &
Education &
1,154 STEM questions across 3 subjects and 15 domains; five pedagogical dimensions, each scored from 0 to 5. &
\BenchmarkGH{https://github.com/aiming-lab/EduVisBench} \\

HACHIMI-1M\TaskResourceMark \citep{hachimi2026} &
D &
Student profiles &
Personas &
Student-persona data; schema, quota, and diversity checks; student-agent simulations. &
\BenchmarkHF{https://huggingface.co/datasets/sii-research/HACHIMI-1M} \\

RoadMap\TaskResourceMark \citep{roadmapper2026} &
B/D &
Research problems &
Planning &
1,705 problems from 10 fields in English and Chinese; DegreeScore, DepthScore, StepScore, LogicScore, and expert assessment. &
\BenchmarkGH{https://github.com/BUPT-Reasoning-Lab/RoadMapper} \\

MedAgentBoard\TaskResourceMark \citep{medagentboard2025} &
B/D &
Medical tasks &
Healthcare &
4 categories over text/images/EHR; task metrics against MAS, single-LLM, and conventional methods. &
\BenchmarkGH{https://github.com/yhzhu99/MedAgentBoard} \\

MASLegalBench\TaskResourceMark \citep{maslegalbench2025} &
B/D &
GDPR questions &
Legal &
950 GDPR questions with IRAC decomposition; accuracy and synergy across MAS and meta-LLM variants. &
\BenchmarkGH{https://github.com/HKUST-KnowComp/MASLegalBench} \\

UIS-QA\TaskResourceMark \citep{uisdigger2026} &
B/D &
Web QA pairs &
Web &
110 expert-annotated questions; evaluation alongside GAIA and BrowseComp-zh; failure analysis. &
\BenchmarkHF{https://huggingface.co/datasets/UIS-Digger/UIS-QA} \\

RESTOREx\TaskResourceMark \citep{mamamemeia2025} &
D &
Meme samples &
Health &
Seven-symptom multi-label data; accompanying MAMA-Memeia evaluation reports macro-F1 comparisons against 30+ methods and expert human assessment. &
\BenchmarkPDF{https://arxiv.org/abs/2512.25015v1} \\

AgentHop\TaskResourceMark \citep{agenthop2026} &
B/D &
Scientific QA &
Reasoning &
1,011 MCQs, seven tools, fixed budget; retrieval, synthesis, tool-use, and resource metrics across 19 models. &
\BenchmarkHF{https://huggingface.co/datasets/nlpai-lab/agenthop} \\

CHI-Bench\TaskResourceMark \citep{chibench2026} &
B/D/E &
Clinical cases &
Healthcare &
3 domains; 20-app/87-tool simulator; 30 configurations; pass@1, pass@3, and strict pass$^3$. &
\BenchmarkGH{https://github.com/actava-ai/chi-bench} \\

Finch\TaskResourceMark \citep{finch2026} &
B/D &
Finance files &
Workflows &
1,710 spreadsheets plus linked artifacts; human and multimodal LLM judging; end-to-end workflow pass rate. &
\BenchmarkHF{https://huggingface.co/datasets/FinWorkBench/Finch} \\

ReproduceBench\TaskResourceMark \citep{autoreproduce2025} &
B/D/E &
Paper replication &
Software &
13 papers with verified reference implementations; paper/code alignment, execution success, and performance gap. &
\BenchmarkHF{https://huggingface.co/datasets/ai9stars/ReproduceBench} \\

\addlinespace[1.5pt]
\specialrule{\lightrulewidth}{0pt}{0pt}

\multicolumn{6}{c}{\textit{Multi-Agent Collaboration}} \\*
\midrule
MAC-Bench \citep{chen2026macbench} &
B/D/E &
Interlinked tasks &
Collaboration &
Interconnected tasks and shared-resource constraints; automated verification of partial progress and complete resolution. &
\BenchmarkPDF{https://arxiv.org/abs/2611.01728} \\

MASBench \citep{KeMASOrchestra2026} &
B/D &
Reasoning tasks &
Orchestration &
Controlled synthetic tasks across depth, horizon, breadth, parallelism, and robustness; Avg@8 accuracy and inference cost. &
\BenchmarkHF{https://huggingface.co/datasets/Salesforce/MASBench} \\

OpenDGO \citep{li2026opendgo} &
B/D &
Org. configurations &
Organization &
Six domains and three collaboration settings; controlled comparisons of graphs, roles, inputs, budgets, and failures. &
\BenchmarkPDF{https://arxiv.org/abs/2610.17143} \\

TeamBench \citep{teambench2026} &
B/D/E &
Role-separated tasks &
Teamwork &
851 templates/931 instances, five role conditions; pass rate, partial score, Teamwork Necessity Index, and role collapse. &
\BenchmarkHF{https://huggingface.co/datasets/ybkim95/teambench} \\

MultiAgentBench \citep{masreview_C02} &
B/D/E &
Agent episodes &
Teamwork &
6 scenarios and multiple protocols; milestone KPIs, planning, communication, and competition scores. &
\BenchmarkGH{https://github.com/MultiagentBench/MARBLE} \\

DPBench \citep{hasan2026dpbench} &
B/D/E &
Coord. episodes &
Coordination &
Dining Philosophers under protocol, communication, and group-size shifts; five LLMs and a uniform-random baseline; deadlock rate, throughput, fairness, and message-action consistency. &
\BenchmarkGH{https://github.com/najmulhasan-code/dpbench} \\

AgentWorld \citep{agentworld2026} &
B/D/E &
MMORPG episodes &
Long-horizon &
100 tasks plus 100 variants, 25--55 rounds and 3--20 agents; task success and Causal Collaboration Effectiveness (CCE). &
\BenchmarkGH{https://github.com/openagents-org/agentworld} \\

Collab-Overcooked \citep{sun2025collabovercooked} &
B/D/E &
Cooking episodes &
Teamwork &
30 open-ended tasks and 13 LLMs; completion plus process metrics for assistance, communication, and adaptation. &
\BenchmarkGH{https://github.com/KaiSheng-Zheng/Collab-Overcooked} \\

ALEM \citep{alem2026} &
B/D/E &
Open-world episodes &
Coordination &
Craftax-like JAX environment; 13 LLMs versus MARL; normalized return and coordination-subtask rewards. &
\BenchmarkGH{https://github.com/alem-world/alem-env} \\

ICRL4AHT \citep{icrl4aht2026} &
B/D/E &
Teamwork episodes &
Adaptation &
OvercookedV2 teammate suite; AD/DPT baselines; teammate and layout generalization tracks. &
\BenchmarkGH{https://github.com/AHT-Hub/ICRL4AHT} \\

AgentCollabBench \citep{agentcollabbench2026} &
B/D/E &
Dialogue tasks &
Reliability &
900 validated software/DevOps/data tasks, five topologies, four LLMs; IDR, RTD, CPR, and CLC process metrics. &
\BenchmarkHF{https://huggingface.co/datasets/AgentCollabBench/AgentCollabBench} \\

ManBench \citep{manbench2026} &
B/D &
Memory questions &
Memory &
20 tasks, 4,838 questions, five protocols, and 13 LLMs; error and reality-shift rates; prompt and alignment defenses. &
\BenchmarkGH{https://github.com/bluedream02/Mandela-Effect} \\

MP-Bench \citep{in2026mpbench} &
B/D &
Failure traces &
Attribution &
289 execution traces; nDCG@K attribution ranking and LLM-judged reasoning quality against expert annotations. &
\BenchmarkGH{https://github.com/yeonjun-in/MP-Bench} \\

\addlinespace[1.5pt]
\specialrule{\lightrulewidth}{0pt}{0pt}

\multicolumn{6}{c}{\textit{Multi-Agent Communication}} \\*
\midrule

OpenMAS-GCom \citep{openmas2026} &
B/D &
Graph interventions &
Graphs &
17 configurations on 29 datasets/6 domains plus 400 tasks; accuracy, accuracy per token, and intervention effects. &
\BenchmarkPDF{https://arxiv.org/abs/2609.21527v1} \\

ProtocolBench \citep{du2025protocolbench} &
B/D/E &
Protocol scenarios &
Protocols &
A2A, ACP, ANP, and Agora on four scenarios; success, latency, byte overhead, and Fail-Storm recovery. &
\BenchmarkGH{https://github.com/ulab-uiuc/AgentProtocols} \\

HiddenBench \citep{LiHiddenBench2026} &
B/D &
Hidden-profile QA &
Information &
65 Hidden-Profile tasks and 15 frontier LLMs; post-discussion accuracy and information-pooling diagnostics. &
\BenchmarkHF{https://huggingface.co/datasets/YuxuanLi1225/HiddenBench} \\

SILO-Bench \citep{zhang2026silobench} &
B/D/E &
Distributed tasks &
Communication &
30 algorithmic tasks at three communication-complexity levels; 54 configurations and 1,620 runs; correctness and topology formation. &
\BenchmarkGH{https://github.com/jwyjohn/acl26-silo-bench} \\

SANZARU \citep{sanzaru2026} &
B/D/E &
Puzzle episodes &
Communication &
7 puzzle families and 120 instances; 7 models over 1,512 episodes; success, perspective taking, and failure modes. &
\BenchmarkGH{https://github.com/markli404/sanzaru-benchmark} \\

\addlinespace[1.5pt]
\specialrule{\lightrulewidth}{0pt}{0pt}

\multicolumn{6}{c}{\textit{Multi-Agent Evolution}} \\*
\midrule

MAS-PromptBench \citep{bai2026maspromptbench} &
B/D/E &
MAS configurations &
Optimization &
Role-level prompt optimization across reasoning, coding, and tool-use tasks; gains by workflow topology, communication format, and team size. &
\BenchmarkGH{https://github.com/juyangbai/MAS-PromptBench} \\

EvoHarnessBench \citep{ke2026evoharnessbench} &
B/D/E &
Harness streams &
Evolution &
17 staged streams, 802 tasks; retention and adaptation under externally staged tool/skill/agent expansion. &
\BenchmarkHF{https://huggingface.co/collections/ZixuanKe/evoharnessbench} \\

EvoAgentBench \citep{gao2026evoagentbench} &
B/D &
Transfer tasks &
Evolution &
Four domains, 528 training and 267 test tasks; Ability Graphs and transfer diagnostics across scaffolds and models. &
\BenchmarkPDF{https://arxiv.org/abs/2607.05202} \\
\bottomrule
\end{tabular*}
\endgroup
\end{table*}

\subsection{Traditional Multi-Agent Systems}
\label{sec:traditional-multi-agent-evaluation}

Traditional evaluation in this section refers to the widespread practice of testing multi-agent systems through task outcomes, not exclusively to classical multi-agent reinforcement learning. The benchmark may support comparisons among single-agent, multi-agent, and conventional approaches, but its primary scoring target remains the correctness or quality of a domain deliverable. Such resources are necessary for measuring practical utility, yet a final score alone rarely identifies which part of a team's organization or interaction produced the result.

Professional and document-intensive tasks illustrate this outcome-oriented approach. FinRpt measures equity research report generation over multiple financial data types and report-level criteria, while Finch assesses finance and accounting workflows involving spreadsheets and linked artifacts~\citep{finrpt2025,finch2026}. JurisCQAD provides Chinese legal consultation queries with expert-validated positive and negative responses for training, and JurisMA is evaluated on a revised LawBench using lexical, semantic, and expert measures~\citep{jurisma2026}. MASLegalBench evaluates GDPR reasoning with IRAC-based decomposition and compares alternative agent configurations~\citep{maslegalbench2025}. Although some of these resources compare multi-agent methods or report synergy, their main outputs are domain-specific judgments or artifacts.

Education, science, and healthcare offer similarly diverse evaluation targets. EduVisBench assesses pedagogical visualizations across STEM questions and instructional dimensions; HACHIMI-1M provides student-persona data assessed through generation and simulation criteria; and RoadMap, introduced alongside RoadMapper, evaluates the structure and content quality of generated research roadmaps~\citep{eduvisagent2025,hachimi2026,roadmapper2026}. MedAgentBoard evaluates medical tasks across textual, visual, and electronic-health-record settings, while RESTOREx provides the multimodal symptom-assessment data used by MAMA-Memeia, whose evaluation includes comparisons with other methods and expert assessment~\citep{medagentboard2025,mamamemeia2025}. UIS-QA and AgentHop evaluate difficult information seeking and scientific question answering, respectively; CHI-Bench assesses policy-rich healthcare workflows, and ReproduceBench tests whether scientific experiments can be reproduced from papers and code~\citep{uisdigger2026,agenthop2026,chibench2026,autoreproduce2025}.

These resources support the development and evaluation of agent systems on realistic tasks under domain constraints. Attributing an improvement specifically to collaboration requires additional controls over the backbone, tools, inference budget, and agent configuration, as well as evidence from intermediate execution traces.

\subsection{Multi-Agent Collaboration}
\label{sec:multi-agent-collaboration-evaluation}
\label{sec:collaboration-structure-organization-benchmarks}
\label{sec:organization-task-coordination-benchmarks}
\label{sec:collaborative-operational-mechanisms-benchmarks}
\label{sec:collaboration-reliability-diagnosis-benchmarks}
\label{sec:interactive-teamwork-adaptation-benchmarks}

Collaboration-oriented evaluation asks whether a team's structure and joint behavior provide benefits beyond those obtained by simply invoking more agents. Its main targets include organization and role separation, handling task dependencies, cooperating under resource constraints, adapting to teammates within an episode, and diagnosing failures in shared work. The distinction from the previous group is the availability of collaboration-sensitive settings, interventions, or process measurements.

\paragraph{Organization and role differentiation.}
MASBench, introduced with MAS-Orchestra, probes dimensions such as depth, horizon, breadth, parallelism, and robustness to analyze orchestration benefits and inference costs~\citep{KeMASOrchestra2026}. OpenDGO compares organizational designs while varying communication graphs, roles, inputs, budgets, and failure conditions~\citep{li2026opendgo}. TeamBench examines whether agents respect enforced role boundaries, measuring not only task success but also partial progress, the need for teamwork, and role collapse~\citep{teambench2026}. MultiAgentBench extends this perspective to cooperative and competitive relationships, using milestone and behavioral indicators across multiple scenarios~\citep{masreview_C02}. 

\paragraph{Joint execution and interactive teamwork.}
MAC-Bench evaluates collaboration on interconnected tasks with shared-resource constraints and verifies both partial and complete task resolution, without imposing a predefined team topology~\citep{chen2026macbench}.
 DPBench evaluates coordination under simultaneous resource contention by varying action protocols, communication rounds, and group size, and measuring deadlock rate, throughput, fairness, and message-action consistency~\citep{hasan2026dpbench}. AgentWorld studies long-horizon multi-agent interaction and reports Causal Collaboration Effectiveness alongside success, while Collab-Overcooked and ALEM evaluate collaborative gameplay and open-ended coordination with process-sensitive indicators~\citep{agentworld2026,sun2025collabovercooked,alem2026}. As a complementary benchmark for in-context reinforcement learning, ICRL4AHT evaluates adaptation to unseen teammates and layouts through history-conditioned, multi-episode interaction~\citep{icrl4aht2026}. These settings assess coordination and adaptation over different interaction horizons; they do not by themselves establish persistent improvement in team organization across held-out tasks.
\paragraph{Process reliability and diagnosis.}
AgentCollabBench measures collaboration-related instruction decay, information loss, consensus pollution, and cross-task leakage during software and data workflows~\citep{agentcollabbench2026}. ManBench isolates collective memory errors under different interaction protocols, while MP-Bench evaluates the attribution of failures to agents or steps using annotated execution traces~\citep{manbench2026,in2026mpbench}. These resources reveal why a correct final answer is insufficient to establish reliable team behavior: failures may emerge from role violations, corrupted shared context, or incorrect attribution even when individual agents appear competent.

\subsection{Multi-Agent Communication}
\label{sec:multi-agent-communication-evaluation}
\label{sec:communication-information-integration-benchmarks}

Communication evaluation focuses on whether agents exchange the information needed for a collective decision and whether that exchange is accurate, efficient, and robust. Its objects of assessment include communication graphs, protocol overhead, message accessibility, distributed evidence integration, and asymmetries in what agents know or can transmit. These aspects overlap with collaboration, but can be tested through interventions on information channels and communication constraints.

OpenMAS-GCom evaluates graph-based multi-agent systems across varying configurations and tasks, including interventions on communication links, messages, and specialists, with measures of accuracy and token efficiency~\citep{openmas2026}. ProtocolBench compares representative agent communication protocols in terms of success, latency, transfer overhead, and recovery behavior~\citep{du2025protocolbench}. Such evaluations distinguish the availability and cost of a communication channel from the effectiveness of the resulting joint decision.

Information-integration benchmarks test a deeper limitation: transmitting messages does not guarantee that agents elicit, interpret, or reconcile relevant evidence. HiddenBench distributes critical information across agents and examines whether collective discussion successfully pools it~\citep{LiHiddenBench2026}. SILO-Bench probes distributed computation at different communication-complexity levels and measures both correctness and coordination behavior~\citep{zhang2026silobench}. SANZARU introduces asymmetric information and communication conditions to evaluate perspective taking, protocol formation, and failure patterns~\citep{sanzaru2026}. Together, these resources motivate measuring information discovery and use, not just message volume or final-task accuracy.

\subsection{Multi-Agent Evolution}
\label{sec:multi-agent-evolution-evaluation}
\label{sec:adaptive-evolving-collaboration-benchmarks}

Evaluation of evolution asks whether changes to a system yield improvements that persist beyond the immediate execution. The critical distinction is between \emph{within-task adaptation}, which revises decisions or coordination during one episode, and \emph{cross-task evolution}, which retains changes to prompts, model parameters, shared memory, skills, roles, interaction rules, routing policies, or team structure for subsequent tasks. Only the latter directly tests sustained improvement; the evaluation must also establish which component changed and whether gains transfer under controlled conditions. The resources discussed below include both evaluations of editable multi-agent configurations and related studies of agent-level transfer or harness expansion; not all directly isolate the evolution of multi-agent organization.

MAS-PromptBench directly examines an editable surface of multi-agent collaboration: role-specific system prompts.It compares prompt-optimization outcomes across reasoning, coding, and tool-use tasks while varying workflow topology, communication format, and team size~\citep{bai2026maspromptbench}. This allows optimization benefits to be measured against unoptimized configurations, although offline prompt search should not be equated with a team autonomously learning from a continuing task stream.

Recent evaluation resources also address two complementary aspects of agent-system evolution. EvoHarnessBench provides 17 multi-stage streams comprising 802 tasks, in which externally supplied tools, skills, or specialist agents expand over time. It separates the retention of previously available competence from adaptation through accumulated experience, exposing how harness growth can cause forgetting~\citep{ke2026evoharnessbench}. EvoAgentBench studies experience-to-ability transfer across web research, algorithmic reasoning, software engineering, and knowledge work. Its 528 training and 267 testing tasks are connected through Ability Graphs, enabling diagnosis of whether procedural experience is encoded and applied to held-out tasks~\citep{gao2026evoagentbench}. Both resources provide relevant longitudinal evaluation designs, but neither by itself isolates autonomous evolution of multi-agent organization: EvoHarnessBench varies an externally provided harness, whereas EvoAgentBench addresses agent-level procedural transfer.

Related benchmarks such as SEA-Eval and AgentStream provide further methodological references for repeated tasks, transfer, retention, and sequential or interleaved streams~\citep{jiang2026seaeval,yan2026agentstream}. A dedicated multi-agent evolution benchmark should go beyond improvement in an aggregate score to identify the evolving object, quantify the cost of each update, test persistence on held-out tasks, and assess whether benefits survive changes in tasks, teammates, and collaboration constraints. In particular, testing the transfer of evolved interaction rules and team organization remains less standardized than prompt or individual-agent experience evaluation.

Across these four groups, end-task quality should be interpreted alongside process measurements such as role adherence, information pooling, partial progress, state consistency, failure attribution, and evolution gain. Communication volume, token consumption, monetary cost, wall-clock time, and agent calls should be reported separately. Where feasible, comparisons should control backbone models, tools, task sets, and overall budgets and include single-agent and alternative multi-agent baselines. The central opportunity is to connect domain-level success, collaboration mechanisms, communication behavior, and retained system improvement under evaluation protocols that make their individual contributions observable.

\section{Applications of Multi-Agent Collaboration}
\label{sec:applications}

\begin{table*}[t]
\centering
\caption{Representative applications of multi-agent collaboration, grouped by application domain. Organization denotes the authority structure or, where only the division of labor is specified, the reported role arrangement. Focus uses W = Work, T = Team, C = Communication, S = State, and E = Evolution; assignments are non-exclusive. Evidence lists the benchmark, deployment setting, or artifact used to support the claimed contribution.}
\label{tab:multi-agent-applications}

\fontsize{5.25}{5.85}\selectfont
\setlength{\tabcolsep}{1.10pt}
\renewcommand{\arraystretch}{0.96}

\begin{tabular*}{\textwidth}{
@{\extracolsep{\fill}}
>{\raggedright\arraybackslash}p{2.05cm}
>{\raggedright\arraybackslash}p{1.85cm}
>{\centering\arraybackslash}p{0.90cm}
>{\centering\arraybackslash}p{0.85cm}
>{\raggedright\arraybackslash}p{4.20cm}
>{\raggedright\arraybackslash}p{4.00cm}
@{}
}
\toprule
\textbf{System} & \textbf{Application} & \textbf{Org.} & \textbf{Focus} &
\textbf{Structural role} & \textbf{Evidence or artifact} \\

\midrule
\multicolumn{6}{c}{\textit{Software Engineering and IT Operations}} \\
\midrule

DocAgent~\citep{docagent2025}
& Code documentation & Hier. & W/S
& Repository traversal supplies context to reader, writer, and verifier roles
& Documentation completeness, helpfulness, and truthfulness evaluations \\

AutoML-Agent~\citep{trirat2024automl}
& Full-pipeline AutoML & Hier. & W/T
& Retrieval-augmented planning and parallel specialists cover data through deployment
& Seven tasks, fourteen datasets, and multi-stage execution checks \\

CoAct-1~\citep{song2026coact1}
& Computer and code use & Hier. & W/C
& An orchestrator delegates tasks between GUI operation and code execution
& OSWorld and WindowsAgentArena; reported 60.8\% on OSWorld \\

IMBIA/Adv-IMBIA~\citep{shadows2025}
& Software security & Cent. & C/S
& Injects and defends against hidden malicious behavior across development roles
& Attack-success and defense comparisons on ChatDev, MetaGPT, and AgentVerse \\

\midrule
\multicolumn{6}{c}{\textit{Scientific Discovery and Laboratory Automation}} \\
\midrule

CellAgent~\citep{xiao2024cellagent}
& Single-cell analysis & Hier. & W/S
& Hierarchical planning turns language requests into tool-based analysis workflows
& scRNA-seq and spatial-transcriptomics studies with executable analysis outputs \\

MAC-AMP~\citep{macamp2026}
& Molecular design & Hybrid & W/T/E
& Closed-loop design combines simulated peer review and adaptive optimization
& Multi-objective evaluation of activity, toxicity, novelty, and structure \\

ChemMAS~\citep{whattowhy2025}
& Reaction-condition reasoning & Decent. & T/C
& Mechanistic grounding, precedent retrieval, and constraint-aware debate produce rationales
& Top-1 similarity against domain models and general-purpose LLMs \\

AutoReproduce~\citep{autoreproduce2025}
& Experiment reproduction & Hier. & W/S
& Citation lineage and multi-agent code construction preserve reproduction dependencies
& ReproduceBench, PaperBench, execution rate, and performance gap \\

AI4S low-code platform~\citep{ai4science2026}
& Scientific code generation & Fixed roles & W/E
& A task manager, code generator, and evaluator iteratively revise tests and code
& Code-generation benchmarks and an Earth science case study \\

\midrule
\multicolumn{6}{c}{\textit{Healthcare and Clinical Support}} \\
\midrule

LungNoduleAgent~\citep{lungnodule2025}
& Lung-CT diagnosis & Hier. & W/S
& Detection, radiology reporting, and malignancy reasoning use separate modules
& LIDC-IDRI and two clinical datasets; comparison with medical agents and expert models \\

MedLA~\citep{medla2026}
& Medical reasoning & Decent. & T/C
& Agents align explicit logical structures through graph-guided discussion
& MedDDx and medical QA against single- and fixed-role agents \\

MMedAgent-RL~\citep{mmedagent2025}
& Multimodal diagnosis & Hier. & T/S
& Learned triage and attending policies coordinate specialist outputs
& Five medical VQA benchmarks and comparison with supervised collaboration \\

HetMedAgent~\citep{hetmedagent2026}
& Heterogeneous clinical decisions & Hybrid & T/S
& Generalist LLMs, specialist models, and clinicians merge evidence with uncertainty gates
& Three clinical decision tasks and conflict-aware intervention analysis \\

\midrule
\multicolumn{6}{c}{\textit{Enterprise Workflows and Digital Organizations}} \\
\midrule

FinRpt~\citep{finrpt2025}
& Equity research reports & Hier. & W/S
& Specialist generators coordinate multi-source financial analysis and report construction
& Seven financial data types, eleven metrics, and SFT/RL baselines \\

Parallel adaptive framework~\citep{parallel2025}
& Financial filing analysis & Cent. & T/C
& Competing agents analyze ambiguous subtasks while an evaluator selects outputs
& SEC 10-K filings; compliance accuracy and revision-rate evaluation \\

Thucy~\citep{thucy2025}
& Claim verification & Hybrid & W/C/S
& Agents discover relational data, inspect tables, and return supporting SQL
& TabFact evaluation with traceable database queries \\

MATA~\citep{mata2026}
& Table question answering & Decent. & T/W
& Diverse reasoning paths and lightweight tools refine or select candidate answers
& Two TableQA benchmarks evaluated across ten LLMs \\

SpreadsheetAgent~\citep{spreadsheet2026}
& Spreadsheet understanding & Hier. & W/S
& Structural sketching, localized multimodal reading, and verification precede reasoning
& SpreadsheetBench and multi-format spreadsheet evaluation \\

\midrule
\multicolumn{6}{c}{\textit{General-Purpose Digital Agents and Personal Automation}} \\
\midrule

Magentic-One~\citep{microsoft2024magentic}
& General digital tasks & Hier. & W/T/S
& An orchestrator assigns web, file, terminal, and coding work to specialist agents
& GAIA, AssistantBench, and WebArena evaluations with execution traces \\

EcoAgent~\citep{ecoagent2025}
& Mobile automation & Hybrid & W/S
& Device observation and verification form a closed loop with cloud planning
& AndroidWorld; success, latency, and device-resource evaluation \\

UIS-Digger~\citep{uisdigger2026}
& Information seeking & Hier. & W/C
& Dual-mode browsing combines webpage search with embedded-file inspection
& UIS-QA with 110 expert-annotated questions \\

ATLAS~\citep{choi2025atlas}
& Travel planning & Hier. & W/C/S
& Constraint construction, critique, and search address explicit and implicit requirements
& TravelPlanner and a live-search planning study \\

\midrule
\multicolumn{6}{c}{\textit{Social and Economic Simulation}} \\
\midrule

Generative Agents~\citep{park2023}
& Social simulation & Decent. & T/S
& Memory, reflection, and planning support persistent interactions among simulated residents
& Smallville sandbox and human evaluation of behavioral believability \\

ResearchTown~\citep{researchtown2024}
& Research-community simulation & Decent. & T/S
& Researchers and papers form an agent--data graph with message-passing activities
& ResearchBench node masking and simulated paper/review production \\

EduMirror~\citep{edumirror2026}
& Educational social dynamics & Decent. & T/S
& Value-driven agents interact in configurable educational environments
& Bullying and cooperation cases with behavioral and latent-state analysis \\

NegotiationArena~\citep{bianchi2024negotiationarena}
& Bargaining & Decent. & T/C
& Agents exchange offers over multiple rounds under distinct payoff objectives
& Ultimatum, trading, and price-negotiation games \\

Market-collusion simulation~\citep{lin2024collusion}
& Economic competition & Decent. & T/C/S
& Strategically interacting agents compete across commodities and may coordinate market division
& Multi-commodity market simulations under alternative agent configurations \\

\bottomrule
\end{tabular*}
\end{table*}

Multi-agent collaboration is more useful when an application contains heterogeneous expertise, partially independent subtasks, or intermediate artifacts that can be checked before a final action is taken. We therefore organize applications by the work being coordinated. Table~\ref{tab:multi-agent-applications} compares how systems in the six domains divide responsibilities, share state, and verify intermediate results. The final column identifies the evidence available for each application.

\subsection{Software Engineering and IT Operations}
\label{sec:applications-software-it}

Software engineering provides a natural setting for multi-agent collaboration because work products, such as requirements, code, tests, documentation, and deployment configurations, are modular and often executable. Systems consequently assign agents to distinct stages while using repositories, test results, and dependency graphs as shared state. DocAgent coordinates repository traversal, reading, writing, and verification for code documentation~\citep{docagent2025}. AutoML-Agent distributes planning and implementation across an end-to-end machine-learning pipeline~\citep{trirat2024automl}. CoAct-1 further combines GUI operation with code execution, allowing an orchestrator to route a task to the action modality best suited to it~\citep{song2026coact1}. These applications benefit from collaboration when each handoff produces an inspectable artifact and downstream agents can execute or test upstream proposals. Conversely, malicious behavior may be concealed across design, coding, and testing agents unless provenance and adversarial verification span the entire workflow~\citep{shadows2025}.

\subsection{Scientific Discovery and Laboratory Automation}
\label{sec:applications-scientific-discovery}

Scientific workflows require agents to connect hypotheses, domain knowledge, analysis tools, and experimental evidence without losing provenance. CellAgent turns natural-language research questions into tool-based single-cell analysis workflows, while ChemMAS separates precedent retrieval, mechanistic reasoning, and constraint checking for chemical reaction conditions~\citep{xiao2024cellagent,whattowhy2025}. Other systems close the loop between generation and evaluation: MAC-AMP iteratively coordinates molecular design, simulated review, and optimization, and AutoReproduce reconstructs executable experiments from papers and citation lineages~\citep{macamp2026,autoreproduce2025}. A Bayesian adversarial multi-agent platform similarly uses competing proposals and evaluation to support scientific experimentation~\citep{ai4science2026}. The recurring design requirement is evidence-grounded coordination need remain linked so that a result can be reproduced or rejected. 

\subsection{Healthcare and Clinical Support}
\label{sec:applications-healthcare}

Healthcare applications use collaboration to separate perception, specialist interpretation, diagnostic synthesis, and uncertainty-aware review. LungNoduleAgent decomposes lung-CT diagnosis into detection, radiology reporting, and malignancy reasoning, thereby preserving clinically meaningful intermediate evidence~\citep{lungnodule2025}. MedLA instead coordinates agents through explicit logical structures for complex medical reasoning, while MMedAgent-RL learns how to invoke and aggregate specialists in multimodal settings~\citep{medla2026,mmedagent2025}. HetMedAgent broadens the team to heterogeneous generalist models, specialist models, and clinicians, treating disagreement and uncertainty as signals for escalation~\citep{hetmedagent2026}. Thus, the value of multiple agents lies in enforcing responsibility boundaries and exposing the evidence behind a recommendation. Clinical systems must retain a clear human decision point, especially when evidence conflicts or the proposed action is difficult to reverse.

\subsection{Enterprise Workflows and Digital Organizations}
\label{sec:applications-enterprise}

Enterprise work is organized around persistent documents, databases, approval chains, and accountability. Multi-agent systems can mirror this structure by assigning specialized agents to information gathering, analysis, drafting, validation, and approval. FinRpt coordinates multiple sources and analytic roles to construct equity-research reports, while parallel adaptive agents analyze complex filings by exploring competing interpretations and selecting among them~\citep{finrpt2025,parallel2025}. For data-intensive work, Thucy retains supporting SQL as part of cross-database claim verification; MATA coordinates diverse reasoning paths for table question answering; and SpreadsheetAgent combines structural inspection, localized reading, and verification for spreadsheets~\citep{thucy2025,mata2026,spreadsheet2026}. Effective systems therefore need versioned state, access control, source attribution, and explicit approval gates so that a digital organization remains auditable as tasks pass between agents.

\subsection{General-Purpose Digital Agents and Personal Automation}
\label{sec:applications-general-purpose-agents}

General-purpose digital agents must coordinate across browsers, files, code interpreters, and device interfaces while adapting to underspecified user goals. Magentic-One illustrates a generalist team in which an orchestrator delegates web, file, and coding subtasks to specialized agents~\citep{microsoft2024magentic}. CoAct-1 similarly routes between computer-use and coding actions, whereas EcoAgent partitions mobile automation between device-side observation and verification and cloud-side planning~\citep{song2026coact1,ecoagent2025}. UIS-Digger combines webpage search with embedded-file inspection, and ATLAS constructs and critiques constraints during travel planning~\citep{uisdigger2026,choi2025atlas}. The main challenge is long-horizon control. A practical personal agent must maintain user intent and task state across tools, request clarification when constraints are ambiguous.

\subsection{Social and Economic Simulation}
\label{sec:applications-social-economic-simulation}

In social and economic simulation, agents are modeled as participants whose local beliefs, preferences, and interactions generate population-level outcomes. Generative Agents demonstrates how memory, reflection, and planning can produce persistent social behavior, while ResearchTown represents researchers and papers in an interacting agent--data environment~\citep{park2023,researchtown2024}. EduMirror uses value-driven agents to study educational dynamics, and negotiation environments evaluate how heterogeneous preferences and opponent models shape collective outcomes~\citep{edumirror2026,bianchi2024negotiationarena}. Economic simulations also reveal failure modes that are difficult to observe in single-agent evaluation: strategically interacting language-model agents can develop collusive market-division behavior~\citep{lin2024collusion}. 

Across these domains, collaboration is more compelling when specialization is real and intermediate outputs are verifiable. The application frontier therefore depends not only on stronger individual agents, but also on reliable handoffs, durable shared state, and evaluation protocols that measure system-level outcomes.

\section{Conclusion}

Complex, long-horizon tasks expose the structural limitations of individual LLM agents, including degraded context utilization, narrow reasoning trajectories, and limited self-correction.
Multi-agent collaboration addresses these constraints when coordination structures align with task dependencies and yield positive collaboration gains over coordination overhead.
To synthesize this rapidly expanding design space, this survey introduces a unified framework spanning three dimensions: organization, execution, and evolution.

Along the organizational dimension, system architecture specifies control authority and information flow, collaborative patterns determine how contributions are integrated, and interaction modes govern agent incentives.
During runtime execution, teams select organizational configurations aligned with task constraints, transmit structured evidence through communication protocols, and maintain shared state via monitoring, error diagnosis, and failure recovery.
Across tasks, execution feedback drives evolution in individual model parameters and agent harnesses as well as team roles, interaction modes, architectures, and scaling.
When evolution extends to the policies that propose and evaluate revisions, an external evaluation criterion remains necessary to prevent drift and verify genuine improvement.

Applications across the six surveyed domains illustrate distinct motivations for multi-agent coordination.
In software engineering, independent agents verify artifacts generated by peers, whereas specialist agents in clinical support surface conflicting evidence for human review.
By contrast, in social and economic simulation, inter-agent interaction itself constitutes the primary object of study.
These distinct objectives require evaluation protocols that extend beyond aggregate task accuracy.
Comparing a team against its strongest member under a matched resource budget quantifies collaboration gain, while comparing against the same agents acting independently isolates the contribution of interaction.
Comprehensive evaluation must further measure information retention across handoffs, coordination overhead, and the cross-task transfer of learned adaptations.

Advancing multi-agent systems toward reliable deployment requires resolving several tightly coupled research problems.
Trustworthy collaboration depends on safeguarding sensitive information, containing cascading failures, and attributing system outcomes to specific inter-agent interactions.
For recursively self-improving teams, an open priority is designing independent oversight mechanisms capable of detecting cumulative drift when internal review criteria co-evolve with system behavior.
Two further foundational questions concern characterizing the marginal evidence contributed by additional agents and identifying the minimal information that compressed messages must retain for downstream reasoning.
By connecting structural organization, runtime execution, and feedback-driven evolution, this roadmap provides an analytical foundation for developing efficient, controllable, and evolvable multi-agent systems.

\bibliographystyle{abbrvnat}


\bibliography{reference}

@string{acl = "Association for Computational Linguistics (ACL)"}

@string{emnlp = "Empirical Methods in Natural Language Processing (EMNLP)"}

@string{colm = "Conference on Language Modeling (COLM)"}

@string{neurips = "Advances in Neural Information Processing Systems (NeurIPS)"}

@string{icml = "International Conference on Machine Learning (ICML)"}

@string{aaai = "Conference on Artificial Intelligence (AAAI)"}

@string{iclr = "International Conference on Learning Representations (ICLR)"}

@string{vldb = "International Conference on Very Large Data Bases (VLDB)"}

@string{sigmod = "Conference on Management of Data (SIGMOD)"}

@string{sigir = "Conference on Information Retrieval (SIGIR)"}

@string{chi = "Conference on Human Factors in Computing Systems (CHI)"}

@misc{masreview_A04,
  title = {Scaling {{Teams}} or {{Scaling Time}}? {{Memory Enabled Lifelong Learning}} in {{LLM Multi-Agent Systems}}},
  author = {Wu, Shanglin and Luo, Yuyang and Liang, Yueqing and Shi, Kaiwen and Ye, Yanfang and Payani, Ali and Shu, Kai},
  year = 2026,
  month = mar,
  number = {arXiv:2604.03295},
  eprint = {2604.03295},
  archiveprefix = {arXiv},
  langid = {english}
}

@inproceedings{fernando2024promptbreeder,
  title     = {Promptbreeder: Self-Referential Self-Improvement via Prompt Evolution},
  author    = {Fernando, Chrisantha and Banarse, Dylan Sunil and Michalewski, Henryk and Osindero, Simon and Rocktäschel, Tim},
  booktitle = {Proceedings of the 41st International Conference on Machine Learning},
  year      = {2024},
  series = {Proceedings of Machine Learning Research},
  volume = {235},
  pages = {13481--13544},
  url = {https://proceedings.mlr.press/v235/fernando24a.html}
}

@misc{openai2026symphony,
  author       = {Kotliarskyi, Alex and Zhu, Victor and Brock, Zach},
  title        = {An Open-Source Spec for Codex Orchestration: Symphony},
  year         = {2026},
  month        = apr,
  howpublished = {OpenAI Engineering}
}

@inproceedings{alzubiEvoSkillAutomatedSkill2026,
  title = {{{EvoSkill}}: Automated Skill Discovery for Multi-Agent Systems},
  shorttitle = {{{EvoSkill}}},
  author = {Alzubi, Salaheddin and Provenzano, Noah and Bingham, Jaydon and Calvo, Christian A and Chen, Weiyuan and Vu, Tu},
  year = 2026,
  langid = {english},
  booktitle = {Proceedings of the Third Conference on Language Modeling},
  url = {https://proceedings.colm.cc/paper_files/paper/2026/hash/2d9a0718883f4a2eecee3c69c7213b05-Abstract-Conference.html}
}

@misc{anthropic2024mcp,
  author       = {{Anthropic}},
  title        = {Introducing the Model Context Protocol},
  year         = {2024},
  month        = nov,
  howpublished = {Anthropic}
}

@article{vats2026scaffoldeffect,
  title   = {The Scaffold Effect in Coding Agents: Harness Choice as a Hidden Variable in Coding-Agent Evaluation},
  author  = {Vats, Naman and Golev, Oleg},
  journal = {arXiv preprint arXiv:2607.22585},
  year    = {2026}
}

@article{geng2025alas,
  title={Alas: Transactional and dynamic multi-agent llm planning},
  author={Geng, Longling and Chang, Edward Y},
  journal={arXiv preprint arXiv:2511.03094},
  year={2025}
}

@article{mohammadi2026atomix,
  title={Atomix: Timely, transactional tool use for reliable agentic workflows},
  author={Mohammadi, Bardia and Potamitis, Nearchos and Klein, Lars and Arora, Akhil and Bindschaedler, Laurent},
  journal={arXiv preprint arXiv:2602.14849},
  year={2026},
  note = {Accepted at ICLR 2026 Workshop on Agents in the Wild (AIWILD)},
  url = {https://openreview.net/forum?id=UeRbEpSVUz}
}

@article{li2025agentgit,
  title={AgentGit: A version control framework for reliable and scalable LLM-powered multi-agent systems},
  author={Li, Yang and Ping, Siqi and Chen, Xiyu and Qi, Xiaojian and Wang, Zigan and Luo, Ye and Zhang, Xiaowei},
  journal={arXiv preprint arXiv:2511.00628},
  year={2025}
}

@article{bonagiri2026causalflow,
  title={CausalFlow: Causal Attribution and Counterfactual Repair for LLM Agent Failures},
  author={Bonagiri, Akash and Borkar, Devang and Anderias, Gerard Janno and Rafatirad, Setareh and Homayoun, Houman},
  journal={arXiv preprint arXiv:2605.25338},
  year={2026}}

@article{yu2026shepherd,
  title={Shepherd: Enabling Programmable Meta-Agents via Reversible Agentic Execution Traces},
  author={Yu, Simon and Chong, Derek and Nandi, Ananjan and Soylu, Dilara and Sun, Jiuding and Manning, Christopher D and Shi, Weiyan},
  journal={arXiv preprint arXiv:2605.10913},
  year={2026},
  note = {Accepted at NeurIPS 2026},
  url = {https://neurips.cc/virtual/2026/poster/153027}
}

@article{zhang2026patchboard,
  title={PatchBoard: Schema-Grounded State Mutation for Reliable and Auditable {LLM} Multi-Agent Collaboration},
  author={Shuyu Zhang and Yaqi Shi and Jiarui Zhang and Yanxiao Zhao and Lu Wang},
  journal={arXiv preprint arXiv:2605.29313},
  year={2026}
}

@article{chang2025sagallm,
  title={SagaLLM: Context Management, Validation, and Transaction Guarantees for Multi-Agent {LLM} Planning},
  author={Chang, Edward Y. and Geng, Longling},
  journal={Proceedings of the VLDB Endowment},
  volume={18},
  number={12},
  pages={4874--4886},
  year={2025},
  doi={10.14778/3750601.3750611}
}

@inproceedings{zhang2025whowhen,
  title={Which Agent Causes Task Failures and When? On Automated Failure Attribution of {LLM} Multi-Agent Systems},
  author={Zhang, Shaokun and Yin, Ming and Zhang, Jieyu and Liu, Jiale and Han, Zhiguang and Zhang, Jingyang and Li, Beibin and Wang, Chi and Wang, Huazheng and Chen, Yiran and Wu, Qingyun},
  booktitle={Proceedings of the 42nd International Conference on Machine Learning},
  volume={267},
  series={Proceedings of Machine Learning Research},
  pages={76583--76599},
  publisher={PMLR},
  year={2025},
  url = {https://proceedings.mlr.press/v267/zhang25cq.html}
}

@inproceedings{cemri2025mast,
  title={Why Do Multi-Agent {LLM} Systems Fail?},
  author={Cemri, Mert and Pan, Melissa Z. and Yang, Shuyi and Agrawal, Lakshya A. and Chopra, Bhavya and Tiwari, Rishabh and Keutzer, Kurt and Parameswaran, Aditya and Klein, Dan and Ramchandran, Kannan and Zaharia, Matei A. and Gonzalez, Joseph E. and Stoica, Ion},
  booktitle={Advances in Neural Information Processing Systems},
  volume={38},
  year={2025},
  doi={10.52202/085713-4082}
}

@inproceedings{zhang2026dgm,
  title={Darwin G{\"o}del Machine: Open-Ended Evolution of Self-Improving Agents},
  author={Zhang, Jenny and Hu, Shengran and Lu, Cong and Lange, Robert and Clune, Jeff},
  booktitle={International Conference on Learning Representations},
  pages={104223--104294},
  year={2026}
}

@article{chen2026recursive,
  title={Recursive Self-Improvement in AI: From Bounded Self-Refinement to Autonomous Research Loops},
  author={Chen, Mingguang and Wang, Licheng and Qu, Bo},
  journal={arXiv preprint arXiv:2607.07663},
  year={2026}
}

@article{wan2026dawn,
  title     = {{DAWN}: Distributed {LLM} Multi-Agent Workflow Synthesis},
  author    = {Wan, Guancheng and Zhou, Mo and Wang, Ziyi and Shang, Xiaoran
               and Jiang, Eric Hanchen and Zhang, Guibin and Bi, Jinhe
               and Ma, Yunpu and Zhang, Zaixi and Liang, Ke and Huang, Wenke},
  journal = {Proceedings of the AAAI Conference on Artificial Intelligence},
  volume    = {40},
  number    = {31},
  pages     = {26099--26106},
  year      = {2026},
  doi       = {10.1609/aaai.v40i31.39812}
}

@article{bai2026maspromptbench,
  title   = {{MAS-PromptBench}: When Does Prompt Optimization Improve Multi-Agent {LLM} Systems?},
  author  = {Bai, Juyang and Shi, Laixi},
  journal = {arXiv preprint arXiv:2606.23664},
  year    = {2026}
}

@inproceedings{dong2024villageragent,
  title={VillagerAgent: A Graph-Based Multi-Agent Framework for Coordinating Complex Task Dependencies in Minecraft},
  author={Dong, Yubo and Zhu, Xukun and Pan, Zhengzhe and Zhu, Linchao and Yang, Yi},
  booktitle={Findings of the Association for Computational Linguistics: ACL 2024},
  year={2024},
  doi={10.18653/v1/2024.findings-acl.964},
  url={https://aclanthology.org/2024.findings-acl.964/}
}

@inproceedings{zhang2026silobench,
  title={SILO-BENCH: A Scalable Environment for Evaluating Distributed Coordination in Multi-Agent LLM Systems},
  author={Zhang, Yuzhe and Liu, Feiran and Shan, Yi and Huang, Xinyi and Yang, Xin and Zhu, Yueqi and Cheng, Xuxin and Liu, Cao and Zeng, Ke and Zhang, Terry Jingchen and Jiang, Wenyuan},
  booktitle={Proceedings of the 64th Annual Meeting of the Association for Computational Linguistics},
  pages={29379--29398},
  year={2026},
  doi={10.18653/v1/2026.acl-long.1354},
  url={https://aclanthology.org/2026.acl-long.1354/}
}

@inproceedings{sun2025collabovercooked,
  title={Collab-Overcooked: Benchmarking and Evaluating Large Language Models as Collaborative Agents},
  author={Sun, Haochen and Zhang, Shuwen and Niu, Lujie and Ren, Lei and Xu, Hao and Fu, Hao and Zhao, Fangkun and Yuan, Caixia and Wang, Xiaojie},
  booktitle={Proceedings of the 2025 Conference on Empirical Methods in Natural Language Processing},
  pages={4922--4951},
  year={2025},
  doi={10.18653/v1/2025.emnlp-main.249},
  url={https://aclanthology.org/2025.emnlp-main.249/}
}

@article{hasan2026dpbench,
  title={DPBench: Structural Determinants of Multi-Agent {{LLM}} Coordination Under Simultaneous Resource Contention},
  author={Hasan, Najmul and BusiReddyGari, Prashanth},
  journal={arXiv preprint arXiv:2602.13255},
  year={2026},
  url={https://arxiv.org/abs/2602.13255}
}

@inproceedings{guo2025syncmind,
  title={SyncMind: Measuring Agent Out-of-Sync Recovery in Collaborative Software Engineering},
  author={Guo, Xuehang and Wang, Xingyao and Chen, Yangyi and Li, Sha and Han, Chi and Li, Manling and Ji, Heng},
  booktitle={Proceedings of the 42nd International Conference on Machine Learning},
  series={Proceedings of Machine Learning Research},
  volume={267},
  pages={20993--21066},
  year={2025},
  url={https://proceedings.mlr.press/v267/guo25l.html}
}

@article{liu2026whowhen,
  title={Who\&When Pro: Can LLMs Really Attribute Failures in AI Agents?},
  author={Liu, Jiale and Xi, Huajun and Zhang, Shaokun and Zeng, Yifan and Yue, Tianwei and Wang, Chi and Kang, Jian and Wu, Qingyun and Wang, Huazheng},
  journal={arXiv preprint arXiv:2607.09996},
  year={2026},
  url={https://neurips.cc/virtual/2026/poster/139035},
  note = {Accepted at NeurIPS 2026, Evaluations and Datasets Track}
}

@article{in2026mpbench,
  title={Rethinking Failure Attribution in Multi-Agent Systems: A Multi-Perspective Benchmark and Evaluation},
  author={In, Yeonjun and Tanjim, Mehrab and Subramanian, Jayakumar and Kim, Sungchul and Bhattacharya, Uttaran and Kim, Wonjoong and Park, Sangwu and Sarkhel, Somdeb and Park, Chanyoung},
  journal={arXiv preprint arXiv:2603.25001},
  year={2026},
  url={https://arxiv.org/abs/2603.25001}
}

@article{orogat2026mafbench,
  title={{Architectural Design, Not Only Model Intelligence, Governs Multi-Agent LLM Performance}},
  author={Orogat, Abdelghny and Rostam, Ana and Mansour, Essam},
  journal={arXiv preprint arXiv:2602.03128},
  year={2026},
  url={https://arxiv.org/abs/2602.03128},
  note = {Accepted for presentation at SIGMOD 2027}
}

@article{fu2026benchagent,
  title={{Do More Agents Help? Evaluating Accuracy and Cost in LLM Multi-Agent Workflows}},
  author={Yuhang Fu and Ruishan Fang and Jiaqi Shao and Huiyu Zheng and Zhengtao Zhu and Bing Luo and Zhenyu Wen and Tao Lin},
  journal={arXiv preprint arXiv:2606.05670},
  year={2026},
  url={https://arxiv.org/abs/2606.05670}
}

@article{jiang2026seaeval,
  title   = {{SEA-Eval}: A Benchmark for Evaluating Self-Evolving Agents Beyond Episodic Assessment},
  author  = {Jiang, Sihang and Ma, Lipeng and Hong, Zhonghua
             and Wang, Keyi and Lu, Zhiyu and Wang, Tengfei
             and Chen, Shisong and Zhang, Jinghao and Pan, Tianjun
             and Li, Weijia and Liang, Jiaqing and Xiao, Yanghua},
  journal = {arXiv preprint arXiv:2604.08988},
  year    = {2026}
}

@misc{langgraph2026,
  title        = {{LangGraph}: Low-Level Orchestration for Stateful Agents},
  author       = {{LangChain, Inc.}},
  year         = {2026},
  howpublished = {GitHub repository and documentation},
  url          = {https://github.com/langchain-ai/langgraph}
}

@inproceedings{li2023camel,
  title = {{CAMEL}: Communicative Agents for ``Mind'' Exploration of Large Language Model Society},
  author = {Li, Guohao and Hammoud, Hasan Abed Al Kader and Itani, Hani and Khizbullin, Dmitrii and Ghanem, Bernard},
  booktitle = {Advances in Neural Information Processing Systems},
  volume = {36},
  year = {2023},
  doi = {10.52202/075280-2264},
  url = {https://proceedings.neurips.cc/paper/2023/hash/a3621ee907def47c1b952ade25c67698-Abstract-Conference.html}
}

@inproceedings{zhuge2024gptswarm,
  title     = {{GPTSwarm}: Language Agents as Optimizable Graphs},
  author    = {Zhuge, Mingchen and Wang, Wenyi and Kirsch, Louis
               and Faccio, Francesco and Khizbullin, Dmitrii
               and Schmidhuber, J{\"u}rgen},
  booktitle = {Proceedings of the 41st International Conference on Machine Learning},
  series    = {Proceedings of Machine Learning Research},
  volume    = {235},
  pages     = {62743--62767},
  publisher = {PMLR},
  year      = {2024},
  url       = {https://proceedings.mlr.press/v235/zhuge24a.html}
}

@inproceedings{hong2024metagpt,
  title     = {{MetaGPT}: Meta Programming for A Multi-Agent Collaborative Framework},
  author    = {Hong, Sirui and Zhuge, Mingchen and Chen, Jonathan and Zheng, Xiawu
               and Cheng, Yuheng and Wang, Jinlin and Zhang, Ceyao and Wang, Zili
               and Yau, Steven Ka Shing and Lin, Zijuan and Zhou, Liyang
               and Ran, Chenyu and Xiao, Lingfeng and Wu, Chenglin
               and Schmidhuber, J{\"u}rgen},
  booktitle = {The Twelfth International Conference on Learning Representations},
  year      = {2024},
  url       = {https://openreview.net/forum?id=VtmBAGCN7o}
}

@inproceedings{qian2024chatdev,
  title     = {{ChatDev}: Communicative Agents for Software Development},
  author    = {Qian, Chen and Liu, Wei and Liu, Hongzhang and Chen, Nuo
               and Dang, Yufan and Li, Jiahao and Yang, Cheng and Chen, Weize
               and Su, Yusheng and Cong, Xin and Xu, Juyuan and Li, Dahai
               and Liu, Zhiyuan and Sun, Maosong},
  booktitle = {Proceedings of the 62nd Annual Meeting of the Association
               for Computational Linguistics (Volume 1: Long Papers)},
  pages     = {15174--15186},
  year      = {2024},
  publisher = {Association for Computational Linguistics},
  doi       = {10.18653/v1/2024.acl-long.810},
  url       = {https://aclanthology.org/2024.acl-long.810/}
}

@article{xiong2025soan,
  title   = {Self-Organizing Agent Network for {LLM}-Based Workflow Automation},
  author  = {Xiong, Yiming and Wang, Jian and Li, Bing
             and Zhu, Yuhan and Zhao, Yuqi},
  journal = {arXiv preprint arXiv:2508.13732},
  year    = {2025},
  doi     = {10.48550/arXiv.2508.13732},
  url     = {https://arxiv.org/abs/2508.13732}
}

@inproceedings{flow2025,
  title     = {Flow: Modularized Agentic Workflow Automation},
  author    = {Niu, Boye and Song, Yiliao and Lian, Kai and Shen, Yifan and Yao, Yu and Zhang, Kun and Liu, Tongliang},
  booktitle = {International Conference on Learning Representations},
  year      = {2025},
  url       = {https://proceedings.iclr.cc/paper_files/paper/2025/hash/ba84da6921f3040b74ee163aa7451f53-Abstract-Conference.html}
}

@article{autoflow2024,
  title   = {AutoFlow: Automated Workflow Generation for Large Language Model Agents},
  author  = {Li, Zelong and Xu, Shuyuan and Mei, Kai and Hua, Wenyue and Rama, Balaji and Raheja, Om and Wang, Hao and Zhu, He and Zhang, Yongfeng},
  journal = {arXiv preprint arXiv:2407.12821},
  year    = {2024},
  url     = {https://arxiv.org/abs/2407.12821}
}

@inproceedings{zhang2025aflow,
  title     = {{AFlow}: Automating Agentic Workflow Generation},
  author    = {Zhang, Jiayi and Xiang, Jinyu and Yu, Zhaoyang and Teng, Fengwei and Chen, Xiong-Hui and Chen, Jiaqi and Zhuge, Mingchen and Cheng, Xin and Hong, Sirui and Wang, Jinlin and Zheng, Bingnan and Liu, Bang and Luo, Yuyu and Wu, Chenglin},
  booktitle = {International Conference on Learning Representations},
  year      = {2025},
  url       = {https://openreview.net/forum?id=z5uVAKwmjf}
}

@article{zhao2025a2flow,
  title = {{A$^2$Flow}: Automating Agentic Workflow Generation via Self-Adaptive Abstraction Operators},
  author = {Zhao, Mingming and Wei, Xiaokang and Shao, Yuanqi and Zhou, Kaiwen and Yang, Lin and Rao, Siwei and Zhan, Junhui and Chen, Zhitang},
  journal = {Proceedings of the AAAI Conference on Artificial Intelligence},
  year = {2026},
  doi = {10.1609/aaai.v40i35.40240},
  url = {https://ojs.aaai.org/index.php/AAAI/article/view/40240}
}

@inproceedings{dyflow2025,
  title     = {{DyFlow}: Dynamic Workflow Framework for Agentic Reasoning},
  author    = {Wang, Yanbo and Xu, Zixiang and Huang, Yue and Wang, Xiangqi and Song, Zirui and Gao, Lang and Wang, Chenxi and Tang, Xiangru and Zhao, Yue and Cohan, Arman and Zhang, Xiangliang and Chen, Xiuying},
  booktitle = {Advances in Neural Information Processing Systems},
  year      = {2025},
  url       = {https://proceedings.neurips.cc/paper_files/paper/2025/hash/fe9910d2b03324faeb5371a9658277bb-Abstract-Conference.html},
  doi = {10.52202/085713-5793},
  pages = {174148--174181}
}

@article{evoflow2025,
  title   = {{EvoFlow}: Evolving Diverse Agentic Workflows On The Fly},
  author  = {Zhang, Guibin and Chen, Kaijie and Wan, Guancheng and Chang, Heng and Cheng, Hong and Wang, Kun and Hu, Shuyue and Bai, Lei},
  journal = {arXiv preprint arXiv:2502.07373},
  year    = {2025},
  url     = {https://arxiv.org/abs/2502.07373}
}

@article{qualityflow2025,
  title   = {QualityFlow: An Agentic Workflow for Program Synthesis Controlled by {LLM} Quality Checks},
  author  = {Hu, Yaojie and Zhou, Qiang and Chen, Qihong and Li, Xiaopeng and Liu, Linbo and Zhang, Dejiao and Kachroo, Amit and Oz, Talha and Tripp, Omer},
  journal = {arXiv preprint arXiv:2501.17167},
  year    = {2025},
  url     = {https://arxiv.org/abs/2501.17167}
}

@article{xu2026tacomas,
  title={TacoMAS: Test-Time Co-Evolution of Topology and Capability in LLM-based Multi-Agent Systems},
  author={Xu, Chen and Hu, Yicheng and Wang, Ruizi and Lin, Xinyu and Wang, Wenjie and Liu, Dongrui and Feng, Fuli},
  journal={arXiv preprint arXiv:2605.09539},
  year={2026}
}

@inproceedings{chen2025internet,
  title={Internet of agents: Weaving a web of heterogeneous agents for collaborative intelligence},
  author={Chen, Weize and You, Ziming and Li, Ran and Guan, Yitong and Qian, Chen and Zhao, Chenyang and Yang, Cheng and Xie, Ruobing and Liu, Zhiyuan and Sun, Maosong},
  booktitle={International Conference on Learning Representations},
  volume={2025},
  pages={36374--36411},
  year={2025}
}

@inproceedings{zhang2025swarmagentic,
  title={Swarmagentic: Towards fully automated agentic system generation via swarm intelligence},
  author={Zhang, Yao and Lin, Chenyang and Tang, Shijie and Chen, Haokun and Zhou, Shijie and Ma, Yunpu and Tresp, Volker},
  booktitle={Proceedings of the 2025 Conference on Empirical Methods in Natural Language Processing},
  pages={1778--1818},
  year={2025}
}

@inproceedings{shen2025understanding,
  title={Understanding the information propagation effects of communication topologies in llm-based multi-agent systems},
  author={Shen, Xu and Liu, Yixin and Dai, Yiwei and Wang, Yili and Miao, Rui and Tan, Yue and Pan, Shirui and Wang, Xin},
  booktitle={Proceedings of the 2025 Conference on Empirical Methods in Natural Language Processing},
  pages={12347--12361},
  year={2025},
  doi = {10.18653/v1/2025.emnlp-main.623}
}

@article{chen2026goagent,
  title={Goagent: Group-of-agents communication topology generation for llm-based multi-agent systems},
  author={Chen, Hongjiang and Zheng, Xin and Liu, Yixin and Jiao, Pengfei and Li, Shiyuan and Liu, Huan and Zhao, Zhidong and Xu, Ziqi and Khalil, Ibrahim and Pan, Shirui},
  journal={arXiv preprint arXiv:2603.19677},
  year={2026}
}

@article{tian2026queenbee,
  title={{QueenBee: A Recursively Self-Improving Harness for Communication Topology Design in LLM-Based Multi-Agent Systems}},
  author={Tian, Congjia and Yao, Yuhang and Cui, Jiaming},
  journal={arXiv preprint arXiv:2606.27492},
  year={2026},
  url = {https://arxiv.org/abs/2606.27492}
}

@inproceedings{yu2025dyntaskmas,
  title={Dyntaskmas: A dynamic task graph-driven framework for asynchronous and parallel llm-based multi-agent systems},
  author={Yu, Junwei and Ding, Yepeng and Sato, Hiroyuki},
  booktitle={Proceedings of the International Conference on Automated Planning and Scheduling},
  volume={35},
  pages={288--296},
  year={2025}
}

@article{yan2026agentstream,
  title={AgentStream: How Well Do Self-Evolving LLM Agents Perform Under Streaming Tasks?},
  author={Yan, Dong and Liang, Jian and Hu, Dapeng and He, Ran and Yuan, Nicholas Jing and Zhang, Qi and Tan, Tieniu},
  journal={arXiv preprint arXiv:2608.00155},
  year={2026}
}

@inproceedings{yue2025masrouter,
  title={Masrouter: Learning to route llms for multi-agent systems},
  author={Yue, Yanwei and Zhang, Guibin and Liu, Boyang and Wan, Guancheng and Wang, Kun and Cheng, Dawei and Qi, Yiyan},
  booktitle={Proceedings of the 63rd Annual Meeting of the Association for Computational Linguistics (Volume 1: Long Papers)},
  pages={15549--15572},
  year={2025},
  url = {https://aclanthology.org/2025.acl-long.757/}
}

@inproceedings{yuan2025evoagent,
  title={Evoagent: Towards automatic multi-agent generation via evolutionary algorithms},
  author={Yuan, Siyu and Song, Kaitao and Chen, Jiangjie and Tan, Xu and Li, Dongsheng and Yang, Deqing},
  booktitle={Proceedings of the 2025 Conference of the Nations of the Americas Chapter of the Association for Computational Linguistics: Human Language Technologies (Volume 1: Long Papers)},
  pages={6192--6217},
  year={2025}
}

@inproceedings{ruan2026aorchestra,
  title = {{AO}rchestra: Automating Sub-Agent Creation for Agentic Orchestration},
  author = {Ruan, Jianhao and Xu, Zhihao and Peng, Yiran and Ren, Fashen and Yu, Zhaoyang and Liang, Xinbing and Xiang, Jinyu and Chen, Yongru and Liu, Bang and Wu, Chenglin and Luo, Yuyu and Zhang, Jiayi},
  booktitle = {Proceedings of the 43rd International Conference on Machine Learning},
  series = {Proceedings of Machine Learning Research},
  volume = {306},
  pages = {106017--106040},
  year = {2026},
  publisher = {PMLR},
  url = {https://proceedings.mlr.press/v306/ruan26e.html}
}

@article{dochkina2026drop,
  title={Drop the Hierarchy and Roles: How Self-Organizing LLM Agents Outperform Designed Structures},
  author={Dochkina, Victoria},
  journal={arXiv preprint arXiv:2603.28990},
  year={2026}
}

@inproceedings{qian2025scaling,
  title={Scaling large language model-based multi-agent collaboration},
  author={Qian, Chen and Xie, Zihao and Wang, YiFei and Liu, Wei and Zhu, Kunlun and Xia, Hanchen and Dang, Yufan and Du, Zhuoyun and Chen, Weize and Yang, Cheng and others},
  booktitle={International Conference on Learning Representations},
  volume={2025},
  pages={41488--41505},
  year={2025}
}

@inproceedings{wang2025mixture,
  title={Mixture-of-agents enhances large language model capabilities},
  author={Wang, Junlin and Wang, Jue and Athiwaratkun, Ben and Zhang, Ce and Zou, James Y},
  booktitle={International Conference on Learning Representations},
  volume={2025},
  pages={33944--33963},
  year={2025}
}

@inproceedings{li2025adaptive,
  title={Adaptive graph pruning for multi-agent communication},
  author={Li, Boyi and Zhao, Zhonghan and Lee, Der-Horng and Wang, Gaoang},
  year={2025},
  booktitle = {ECAI 2025},
  url = {https://doi.org/10.3233/faia251326},
  pages = {4305--4312},
  doi = {10.3233/FAIA251326}
}

@inproceedings{leong2025amas,
  title={Amas: Adaptively determining communication topology for llm-based multi-agent system},
  author={Leong, Hui Yi and Li, Yuheng and Wu, Yuqing and Ouyang, Wenwen and Zhu, Wei and Gao, Jiechao and Han, Wei},
  booktitle={Proceedings of the 2025 Conference on Empirical Methods in Natural Language Processing: Industry Track},
  pages={2061--2070},
  year={2025}
}

@article{lu2026dytopo,
  title={Dytopo: Dynamic topology routing for multi-agent reasoning via semantic matching},
  author={Lu, Yuxing and Hu, Yucheng and Zhao, Xukai and Cao, Jiuxin},
  journal={arXiv preprint arXiv:2602.06039},
  year={2026}
}

@article{nie2026skillgraph,
  title={SkillGraph: Self-Evolving Multi-Agent Collaboration with Multimodal Graph Topology},
  author={Nie, Zheng and Shen, Ruolin and Yu, Xinlei and Yin, Bo and Zhang, Jiangning and Hu, Xiaobin},
  journal={arXiv preprint arXiv:2604.17503},
  year={2026}
}

@article{ehtesham2025interoperability,
  author        = {Ehtesham, Abul and Singh, Aditi and Gupta, Gaurav Kumar and Kumar, Saket},
  title         = {A Survey of Agent Interoperability Protocols: Model Context Protocol ({MCP}), Agent Communication Protocol ({ACP}), Agent-to-Agent Protocol ({A2A}), and Agent Network Protocol ({ANP})},
  journal       = {arXiv preprint arXiv:2505.02279},
  year          = {2025},
  eprint        = {2505.02279},
  archivePrefix = {arXiv},
  doi           = {10.48550/arXiv.2505.02279},
  url           = {https://arxiv.org/abs/2505.02279}
}

@article{yuan2026beyondmessagepassing,
  author        = {Yuan, Dun and Lyu, Fuyuan and Yuan, Ye and Zhang, Weixu and He, Bowei and Geng, Jiayi and Du, Linfeng and Sun, Zipeng and Chen, Yankai and Han, Changjiang and Kang, Jikun and Chen, Xi and Wu, Haolun and Liu, Xue},
  title         = {Beyond Message Passing: A Semantic View of Agent Communication Protocols},
  journal       = {arXiv preprint arXiv:2604.02369},
  year          = {2026},
  eprint        = {2604.02369},
  archivePrefix = {arXiv},
  primaryClass  = {cs.NI},
  doi           = {10.48550/arXiv.2604.02369},
  url           = {https://arxiv.org/abs/2604.02369}
}

@inproceedings{li2025lacp,
  author        = {Li, Xin and Liu, Mengbing and Yuen, Chau},
  title         = {{LLM} Agent Communication Protocol ({LACP}) Requires Urgent Standardization: A Telecom-Inspired Protocol Is Necessary},
  booktitle     = {Proceedings of the NeurIPS 2025 Workshop on AI for Next Generation Communication Networks},
  year          = {2025},
  eprint        = {2510.13821},
  archivePrefix = {arXiv},
  doi           = {10.48550/arXiv.2510.13821},
  url           = {https://openreview.net/forum?id=LpwE9cSLkS}
}

@inproceedings{mei2025aios,
  title     = {{AIOS}: LLM Agent Operating System},
  author    = {Mei, Kai and Zhu, Xi and Xu, Wujiang and Jin, Mingyu and Hua, Wenyue and Li, Zelong and Xu, Shuyuan and Ye, Ruosong and Ge, Yingqiang and Zhang, Yongfeng},
  booktitle = {Conference on Language Modeling},
  year      = {2025},
  url = {https://proceedings.colm.cc/paper_files/paper/2025/hash/fb575ab4d882a4c734641155a5f30911-Abstract-Conference.html}
}

@article{li2026assemble,
  title={Assemble your crew: Automatic multi-agent communication topology design via autoregressive graph generation},
  author={Li, Shiyuan and Liu, Yixin and Wen, Qingsong and Zhang, Chengqi and Pan, Shirui},
  journal={Proceedings of the AAAI Conference on Artificial Intelligence},
  volume={40},
  number={28},
  pages={23142--23150},
  year={2026}
}

@inproceedings{yun2026graph,
  title={Graph-of-agents: A graph-based framework for multi-agent LLM collaboration},
  author={Yun, Sukwon and Peng, Jie and Li, Pingzhi and Fan, Wendong and Chen, Jie and Zou, James Y and Li, Guohao and Chen, Tianlong},
  booktitle={International Conference on Learning Representations},
  volume={2026},
  pages={19745--19760},
  year={2026}
}

@article{feng2026heterogeneous,
  title={Heterogeneous swarms: Jointly optimizing model roles and weights for multi-llm systems},
  author={Feng, Shangbin and Wang, Zifeng and Goyal, Palash and Wang, Yike and Shi, Weijia and Xia, Huang and Palangi, Hamid and Zettlemoyer, Luke and Tsvetkov, Yulia and Lee, Chen-Yu and others},
  journal={Advances in Neural Information Processing Systems},
  volume={38},
  pages={114319--114351},
  year={2025},
  doi = {10.52202/085713-3813},
  url = {https://proceedings.neurips.cc/paper_files/paper/2025/hash/a645fda7a838e3cf96ee2bfd0421ca74-Abstract-Conference.html}
}

@inproceedings{sun2025cortexdebate,
  title={Cortexdebate: Debating sparsely and equally for multi-agent debate},
  author={Sun, Yiliu and Zhao, Zicheng and Wan, Sheng and Gong, Chen},
  booktitle={Findings of the Association for Computational Linguistics: ACL 2025},
  pages={9503--9523},
  year={2025}
}

@article{song2026webswarm,
  title={WebSwarm: Recursive Multi-Agent Orchestration for Deep-and-Wide Web Search},
  author={Song, Xiaoshuai and Zhang, Liancheng and Zhao, Kangzhi and Zhu, Yutao and Wang, Zhongyuan and Dong, Guanting and Yang, Jinghan and Li, Han and Gai, Kun and Wen, Ji-Rong and others},
  journal={arXiv preprint arXiv:2607.08662},
  year={2026}
}

@inproceedings{choiDebateVoteWhich2025,
  title = {Debate or Vote: Which Yields Better Decisions in Multi-Agent Large Language Models?},
  author = {Choi, Hyeong Kyu and Zhu, Xiaojin and Li, Sharon},
  booktitle = {Advances in Neural Information Processing Systems},
  volume = {38},
  year = {2025},
  doi = {10.52202/085713-3405},
  url = {https://proceedings.neurips.cc/paper_files/paper/2025/hash/934252acd87f254d5d4672fbde283bd2-Abstract-Conference.html}
}

@misc{fengGraphEngineeringEra2026,
  title = {Graph {{Engineering}} in the {{Era}} of {{LLM Agents}}: {{From Individual Intelligence}} to {{System Intelligence}}},
  shorttitle = {Graph {{Engineering}} in the {{Era}} of {{LLM Agents}}},
  author = {Feng, Yuyuan and Xiang, Zhishang and Yang, Chaobin and Ma, Qichao and Chen, Zerui and Zhang, Yujing and Huang, Ke and Wu, Chuanjie and Liu, Zhaoxu and Wang, Yili and He, Xin and Wang, Jiapu and Hong, Zijin and Chen, Hao and Bei, Yuanchen and Wang, Kun and Chen, Shengyuan and Zhang, Ningyu and Dai, Enyan and Luo, Linhao and Pan, Qingyi and Wang, Qi and Fan, Wenqi and Wang, Guangjing and Zou, Na and Song, Yangqiu and Wang, Xin and Li, Zechao and Hu, Xia and Li, Qing and Huang, Xiao and Zhang, Zhihong and Su, Jinsong and Zhang, Qinggang and Chang, Yi},
  year = 2026,
  month = aug,
  number = {arXiv:2608.21156},
  eprint = {2608.21156},
  primaryclass = {cs.IR},
  archiveprefix = {arXiv}
}

@inproceedings{guoLargeLanguageModel2024,
  title = {Large Language Model Based Multi-Agents: A Survey of Progress and Challenges},
  shorttitle = {Large Language Model Based Multi-Agents},
  booktitle = {Proceedings of the {{Thirty-Third International Joint Conference}} on {{Artificial Intelligence}}},
  author = {Guo, Taicheng and Chen, Xiuying and Wang, Yaqi and Chang, Ruidi and Pei, Shichao and Chawla, Nitesh V. and Wiest, Olaf and Zhang, Xiangliang},
  year = 2024,
  eprint = {2402.01680},
  pages = {8048--8057},
  archiveprefix = {arXiv},
  langid = {english},
  url = {https://www.ijcai.org/proceedings/2024/890},
  doi = {10.24963/ijcai.2024/890}
}

@misc{hadfieldHowWeBuilt2025,
  title = {How We Built Our Multi-Agent Research System},
  author = {Hadfield, Jeremy and Zhang, Barry and Lien, Kenneth and Scholz, Florian and Fox, Jeremy and Ford, Daniel},
  year = 2025,
  month = jun,

  langid = {english},
  url = {https://www.anthropic.com/research/multi-agent-research-system}
}

@inproceedings{HuangSelfCorrect2024,
  title = {Large Language Models Cannot Self-Correct Reasoning Yet},
  booktitle = {The {{Twelfth International Conference}} on {{Learning Representations}} ({{ICLR}} 2024)},
  author = {Huang, Jie and Chen, Xinyun and Mishra, Swaroop and Zheng, Huaixiu Steven and Yu, Adams Wei and Song, Xinying and Zhou, Denny},
  year = 2024,
  eprint = {2310.01798},
  archiveprefix = {arXiv},
  langid = {english},
  url = {https://proceedings.iclr.cc/paper_files/paper/2024/hash/8b4add8b0aa8749d80a34ca5d941c355-Abstract-Conference.html},
  pages = {32808--32824}
}

@inproceedings{KeMASOrchestra2026,
  title = {{{MAS}}-Orchestra: Understanding and Improving Multi-Agent Reasoning through Holistic Orchestration and Controlled Benchmarks},
  shorttitle = {{{MAS}}-Orchestra},
  booktitle = {Proceedings of the 43rd {{International Conference}} on {{Machine Learning}} ({{ICML}} 2026)},
  author = {Ke, Zixuan and Ming, Yifei and Xu, Austin and Chin, Ryan and Nguyen, Xuan-Phi and Jwalapuram, Prathyusha and Wang, Jiayu and Yavuz, Semih and Xiong, Caiming and Joty, Shafiq},
  year = 2026,
  volume = {306},
  eprint = {2601.14652},
  pages = {56527--56570},
  archiveprefix = {arXiv},
  langid = {english},
  url = {https://proceedings.mlr.press/v306/ke26c.html}
}

@inproceedings{KumarSCoRe2025,
  title = {Training Language Models to Self-Correct via Reinforcement Learning},
  booktitle = {The {{Thirteenth International Conference}} on {{Learning Representations}} ({{ICLR}} 2025)},
  author = {Kumar, Aviral and Zhuang, Vincent and Agarwal, Rishabh and Su, Yi and {Co-Reyes}, John D and Singh, Avi and Baumli, Kate and Iqbal, Shariq and Bishop, Colton and Roelofs, Rebecca and Zhang, Lei M and McKinney, Kay and Shrivastava, Disha and Paduraru, Cosmin and Tucker, George and Precup, Doina and Behbahani, Feryal and Faust, Aleksandra},
  year = 2025,
  eprint = {2409.12917},
  archiveprefix = {arXiv},
  langid = {english},
  url = {https://proceedings.iclr.cc/paper_files/paper/2025/hash/871ac99fdc5282d0301934d23945ebaa-Abstract-Conference.html},
  pages = {54523--54549}
}

@inproceedings{liangEncouragingDivergentThinking2024,
  title = {Encouraging Divergent Thinking in Large Language Models through Multi-Agent Debate},
  booktitle = {Proceedings of the 2024 {{Conference}} on {{Empirical Methods}} in {{Natural Language Processing}}},
  author = {Liang, Tian and He, Zhiwei and Jiao, Wenxiang and Wang, Xing and Wang, Yan and Wang, Rui and Yang, Yujiu and Shi, Shuming and Tu, Zhaopeng},
  year = 2024,
  eprint = {2305.19118},
  archiveprefix = {arXiv},
  langid = {english},
  url = {https://aclanthology.org/2024.emnlp-main.992/},
  doi = {10.18653/v1/2024.emnlp-main.992},
  pages = {17889--17904}
}

@article{liMoreAgentsAll2024,
  title = {More Agents Is All You Need},
  author = {Li, Junyou and Zhang, Qin and Yu, Yangbin and Fu, Qiang and Ye, Deheng},
  year = 2024,
  journal = {Transactions on Machine Learning Research},
  eprint = {2402.05120},
  archiveprefix = {arXiv},
  langid = {english},
  url = {https://openreview.net/forum?id=bgzUSZ8aeg}
}

@article{liu2024lost,
  title={Lost in the middle: How language models use long contexts},
  author={Liu, Nelson F and Lin, Kevin and Hewitt, John and Paranjape, Ashwin and Bevilacqua, Michele and Petroni, Fabio and Liang, Percy},
  journal={Transactions of the association for computational linguistics},
  volume={12},
  pages={157--173},
  year={2024}
}

@article{masreview_A03,
  title = {Capable Language Models Can Outgrow the Benefits of Collaboration},
  author = {Kim, Yubin and Gu, Ken and Park, Chanwoo and Park, Chunjong and Schmidgall, Samuel and Heydari, A. Ali and Yan, Yao and Zhang, Zhihan and Zhuang, Yuchen and Liu, Yun and Malhotra, Mark and Liang, Paul Pu and Won Park, Hae and Yang, Yuzhe and Xu, Xuhai and Du, Yilun and Patel, Shwetak and Althoff, Tim and McDuff, Daniel and Liu, Xin},
  journal = {Nature Machine Intelligence},
  volume = {8},
  number = {7},
  pages = {1157--1172},
  year = {2026},
  doi = {10.1038/s42256-026-01268-y},
  url = {https://www.nature.com/articles/s42256-026-01268-y}
}

@inproceedings{masreview_C01,
  title = {Beyond {{Frameworks}}: {{Unpacking Collaboration Strategies}} in {{Multi-Agent Systems}}},
  shorttitle = {Beyond Frameworks},
  booktitle = {Proceedings of the 63rd {{Annual Meeting}} of the {{Association}} for {{Computational Linguistics}} ({{Volume}} 1: {{Long Papers}})},
  author = {Wang, Haochun and Zhao, Sendong and Wang, Jingbo and Qiang, Zewen and Qin, Bing and Liu, Ting},
  year = 2025,
  pages = {21361--21375},
  langid = {english}
}

@inproceedings{caiLargeLanguageModels2023,
  title = {Large Language Models as Tool Makers},
  booktitle = {The {{Twelfth International Conference}} on {{Learning Representations}} ({{ICLR}} 2024)},
  author = {Cai, Tianle and Wang, Xuezhi and Ma, Tengyu and Chen, Xinyun and Zhou, Denny},
  year = 2024,
  eprint = {2305.17126},
  archiveprefix = {arXiv},
  langid = {english},
  url = {https://proceedings.iclr.cc/paper_files/paper/2024/hash/ed91353f700d113e5d848c7e04a858b0-Abstract-Conference.html},
  pages = {54067--54089}
}

@article{masreview_E07,
  title = {Orchestrated Multi Agents Sustain Accuracy under Clinical-Scale Workloads Compared to a Single Agent},
  author = {Klang, Eyal and Omar, Mahmud and Raut, Ganesh and Agbareia, Reem and Timsina, Prem and Freeman, Robert and Gavin, Nicholas and Stump, Lisa and Charney, Alexander W. and Glicksberg, Benjamin S. and Nadkarni, Girish N.},
  year = 2026,
  month = mar,
  journal = {npj HEALTH Systems},
  volume = {3},
  pages = {23},
  langid = {english}
}

@article{masreview_J02,
  title = {{{LLM}}-Enabled Multi-Agent Social Interaction, Collaboration and Competition: A Survey},
  shorttitle = {{{LLM}}-Enabled Multi-Agent Social Interaction, Collaboration and Competition},
  author = {Liu, Jingqi and Guo, Bin and Zhang, Yingshan and Wang, Hao and Pei, Yahan and Zhao, Sinuo and Liu, Ying and Liang, Yunji and Yu, Zhiwen},
  year = {2027},
  month = jul,
  journal = {Frontiers of Computer Science},
  langid = {english},
  volume = {21},
  number = {7},
  pages = {2107351},
  doi = {10.1007/s11704-026-51881-8},
  url = {https://journal.hep.com.cn/fcs/EN/10.1007/s11704-026-51881-8}
}

@article{sumersCognitiveArchitecturesLanguage2024,
  title = {Cognitive Architectures for Language Agents},
  author = {Sumers, Theodore R. and Yao, Shunyu and Narasimhan, Karthik and Griffiths, Thomas L.},
  year = 2024,
  journal = {Transactions on Machine Learning Research},
  eprint = {2309.02427},
  archiveprefix = {arXiv},
  langid = {english},
  url = {https://openreview.net/forum?id=1i6ZCvflQJ}
}

@inproceedings{linSkillMASEvolvingMetaSkill2026,
  title = {Skill-{MAS}: Evolving Meta-Skill for Automatic Multi-Agent Systems},
  author = {Lin, Hehai and Yang, Qi and Qin, Chengwei},
  booktitle = {Findings of the {A}ssociation for {C}omputational {L}inguistics: {EMNLP} 2026},
  pages = {33685--33718},
  year = {2026},
  publisher = {Association for Computational Linguistics},
  doi = {10.18653/2026.findings-emnlp.1582},
  url = {https://aclanthology.org/2026.findings-emnlp.1582/}
}

@misc{tranMultiAgentCollaborationMechanisms2025,
  title = {Multi-{{Agent Collaboration Mechanisms}}: {{A Survey}} of {{LLMs}}},
  shorttitle = {Multi-Agent Collaboration Mechanisms},
  author = {Tran, Khanh-Tung and Dao, Dung and Nguyen, Minh-Duong and Pham, Quoc-Viet and O'Sullivan, Barry and Nguyen, Hoang D.},
  year = 2025,
  month = jan,
  number = {arXiv:2501.06322},
  eprint = {2501.06322},
  archiveprefix = {arXiv},
  langid = {english}
}

@inproceedings{li-etal-2024-improving-multi,
    title = "Improving Multi-Agent Debate with Sparse Communication Topology",
    author = "Li, Yunxuan  and
      Du, Yibing  and
      Zhang, Jiageng  and
      Hou, Le  and
      Grabowski, Peter  and
      Li, Yeqing  and
      Ie, Eugene",
    editor = "Al-Onaizan, Yaser  and
      Bansal, Mohit  and
      Chen, Yun-Nung",
    booktitle = "Findings of the {A}ssociation for {C}omputational {L}inguistics: {EMNLP} 2024",
    month = nov,
    year = "2024",
    address = "Miami, Florida, USA",
    publisher = "Association for Computational Linguistics",
    url = "https://aclanthology.org/2024.findings-emnlp.427/",
    doi = "10.18653/v1/2024.findings-emnlp.427",
    pages = "7281--7294"
}

@article{wangSurveyLargeLanguage2024,
  title = {A Survey on Large Language Model Based Autonomous Agents},
  author = {Wang, Lei and Ma, Chen and Feng, Xueyang and Zhang, Zeyu and Yang, Hao and Zhang, Jingsen and Chen, Zhiyuan and Tang, Jiakai and Chen, Xu and Lin, Yankai and Zhao, Wayne Xin and Wei, Zhewei and Wen, Jirong},
  year = 2024,
  month = mar,
  journal = {Frontiers of Computer Science},
  volume = {18},
  number = {6},
  pages = {186345},
  issn = {2095-2228},
  langid = {english}
}

@article{xiRisePotentialLarge2025,
  title = {The Rise and Potential of Large Language Model Based Agents: A Survey},
  shorttitle = {The Rise and Potential of Large Language Model Based Agents},
  author = {Xi, Zhiheng and Chen, Wenxiang and Guo, Xin and He, Wei and Ding, Yiwen and Hong, Boyang and Zhang, Ming and Wang, Junzhe and Jin, Senjie and Zhou, Enyu and Zheng, Rui and Fan, Xiaoran and Wang, Xiao and Xiong, Limao and Zhou, Yuhao and Wang, Weiran and Jiang, Changhao and Zou, Yicheng and Liu, Xiangyang and Yin, Zhangyue and Dou, Shihan and Weng, Rongxiang and Qin, Wenjuan and Zheng, Yongyan and Qiu, Xipeng and Huang, Xuanjing and Zhang, Qi and Gui, Tao},
  year = 2025,
  journal = {Science China Information Sciences},
  volume = {68},
  number = {2},
  eprint = {2309.07864},
  pages = {121101},
  archiveprefix = {arXiv},
  langid = {english},
  doi = {10.1007/s11432-024-4222-0},
  url = {https://link.springer.com/article/10.1007/s11432-024-4222-0}
}

@article{ZhangAgenticRL2026,
  title = {The Landscape of Agentic Reinforcement Learning for {{LLMs}}: A Survey},
  shorttitle = {The Landscape of Agentic Reinforcement Learning for {{LLMs}}},
  author = {Zhang, Guibin and Geng, Hejia and Yu, Xiaohang and Yin, Zhenfei and Zhang, Zaibin and Tan, Zelin and Zhou, Heng and Li, Zhongzhi and Xue, Xiangyuan and Li, Yijiang and Zhou, Yifan and Chen, Yang and Zhang, Chen and Fan, Yutao and Wang, Zihu and Huang, Songtao and {Piedrahita-Velez}, Francisco and Liao, Yue and Wang, Hongru and Yang, Mengyue and Ji, Heng and Wang, Jun and Yan, Shuicheng and Torr, Philip and Bai, Lei},
  year = 2026,
  journal = {Transactions on Machine Learning Research},
  eprint = {2509.02547},
  archiveprefix = {arXiv},
  langid = {english},
  url = {https://openreview.net/forum?id=g0pObY1YmS}
}

@inproceedings{zhangChainAgentsLarge2024,
  title = {Chain of Agents: Large Language Models Collaborating on Long-Context Tasks},
  shorttitle = {Chain of Agents},
  booktitle = {Advances in {{Neural Information Processing Systems}} 37},
  author = {Zhang, Yusen and Sun, Ruoxi and Chen, Yanfei and Pfister, Tomas and Zhang, Rui and Arik, Sercan {\"O}.},
  year = 2024,
  eprint = {2406.02818},
  archiveprefix = {arXiv},
  langid = {english},
  url = {https://proceedings.neurips.cc/paper_files/paper/2024/hash/ee71a4b14ec26710b39ee6be113d7750-Abstract-Conference.html},
  doi = {10.52202/079017-4202},
  pages = {132208--132237}
}

@inproceedings{alazrakiScalingSmallAgents2026,
  title = {Scaling Small Agents through Strategy Auctions},
  booktitle = {Proceedings of the 43rd {{International Conference}} on {{Machine Learning}} ({{ICML}} 2026)},
  author = {Alazraki, Lisa and Shen, William F. and Bachrach, Yoram and Mathur, Akhil},
  year = 2026,
  series = {{{PMLR}}},
  volume = {306},
  eprint = {2602.02751},
  pages = {1706--1766},
  archiveprefix = {arXiv},
  langid = {english},
  url = {https://proceedings.mlr.press/v306/alazraki26a.html}
}

@inproceedings{chenAgentVerseFacilitatingMultiagent2024,
  title = {{{AgentVerse}}: Facilitating Multi-Agent Collaboration and Exploring Emergent Behaviors},
  shorttitle = {{{AgentVerse}}},
  booktitle = {The {{Twelfth International Conference}} on {{Learning Representations}}},
  author = {Chen, Weize and Su, Yusheng and Zuo, Jingwei and Yang, Cheng and Yuan, Chenfei and Chan, Chi-Min and Yu, Heyang and Lu, Yaxi and Hung, Yi-Hsin and Qian, Chen and Qin, Yujia and Cong, Xin and Xie, Ruobing and Liu, Zhiyuan and Sun, Maosong and Zhou, Jie},
  year = 2024,
  eprint = {2308.10848},
  archiveprefix = {arXiv},
  langid = {english},
  url = {https://proceedings.iclr.cc/paper_files/paper/2024/hash/578e65cdee35d00c708d4c64bce32971-Abstract-Conference.html},
  pages = {20094--20136}
}

@inproceedings{ChenDiversity2026,
  title = {Diversity Collapse in Multi-Agent {LLM} Systems: Structural Coupling and Collective Failure in Open-Ended Idea Generation},
  author = {Chen, Nuo and Tong, Yicheng and Yang, Yuzhe and He, Yufei and Zhang, Xueyi and Qingyun, Zou and Wang, Qian and He, Bingsheng},
  booktitle = {Findings of the {A}ssociation for {C}omputational {L}inguistics: {ACL} 2026},
  pages = {251--306},
  year = {2026},
  publisher = {Association for Computational Linguistics},
  doi = {10.18653/v1/2026.findings-acl.13},
  url = {https://aclanthology.org/2026.findings-acl.13/}
}

@inproceedings{choiWhenIdentitySkews2026,
  title = {When {{Identity Skews Debate}}: {{Anonymization}} for {{Bias-Reduced Multi-Agent Reasoning}}},
  shorttitle = {When Identity Skews Debate},
  booktitle = {Proceedings of the 64th {{Annual Meeting}} of the {{Association}} for {{Computational Linguistics}} ({{Volume}} 1: {{Long Papers}})},
  author = {Choi, Hyeong Kyu and Zhu, Jerry and Li, Sharon},
  year = 2026,
  pages = {14284--14311},
  langid = {english}
}

@inproceedings{bassDeterministicBlackboardPipelines2026,
  title = {Deterministic Blackboard Pipelines with Specialized {{LLM}} Knowledge Sources: A Generalizable Architecture for Intelligent Multi-Stage Reasoning},
  shorttitle = {Deterministic Blackboard Pipelines with Specialized {{LLM}} Knowledge Sources},
  booktitle = {Proceedings of the 14th {{International Conference}} on {{Advances}} in {{Information Technology}}},
  author = {Bass, Tim},
  year = 2026,
  month = jun,
  series = {{{IAIT}} '26},
  pages = {1--7},
  address = {New York, NY, USA},
  isbn = {979-8-4007-2436-7},
  langid = {english}
}

@misc{hanExploringAdvancedLLM2025,
  title = {Exploring {{Advanced LLM Multi-Agent Systems Based}} on {{Blackboard Architecture}}},
  author = {Han, Bochen and Zhang, Songmao},
  year = 2025,
  month = jul,
  number = {arXiv:2507.01701},
  eprint = {2507.01701},
  archiveprefix = {arXiv},
  langid = {english}
}

@inproceedings{jingForesightedAICooperators2026,
  title = {Towards Foresighted {{AI}} Cooperators with {{LLM}}-Driven Decision-Time Planning},
  booktitle = {Proceedings of the 25th {{International Conference}} on {{Autonomous Agents}} and {{Multiagent Systems}} ({{AAMAS}} 2026)},
  author = {Jing, Yuheng and Li, Kai and Liu, Bingyun and Zhang, Ziwen and Wu, Zhe and Zhang, Yifan and Xing, Junliang and Cheng, Jian},
  year = 2026,
  address = {Paphos, Cyprus},
  langid = {english}
}

@inproceedings{khanDebatingMorePersuasive2024,
  title = {Debating with More Persuasive {{LLMs}} Leads to More Truthful Answers},
  booktitle = {Proceedings of the 41st {{International Conference}} on {{Machine Learning}} ({{PMLR}} 235)},
  author = {Khan, Akbir and Hughes, John and Valentine, Dan and Ruis, Laura and Sachan, Kshitij and Radhakrishnan, Ansh and Grefenstette, Edward and Bowman, Samuel R. and Rockt{\"a}schel, Tim and Perez, Ethan},
  year = 2024,
  eprint = {2402.06782},
  archiveprefix = {arXiv},
  langid = {english},
  url = {https://proceedings.mlr.press/v235/khan24a.html}
}

@inproceedings{LiHiddenBench2026,
  title = {Systematic Failures in Collective Reasoning under Distributed Information in Multi-Agent {{LLMs}}},
  booktitle = {Proceedings of the 43rd {{International Conference}} on {{Machine Learning}} ({{ICML}} 2026)},
  author = {Li, Yuxuan and Naito, Aoi and Shirado, Hirokazu},
  year = 2026,
  series = {{{PMLR}}},
  volume = {306},
  eprint = {2505.11556},
  pages = {69250--69268},
  archiveprefix = {arXiv},
  langid = {english},
  url = {https://proceedings.mlr.press/v306/li26ej.html}
}

@inproceedings{liuDeMACEnhancingMultiagent2025,
  title = {{{DeMAC}}: Enhancing Multi-Agent Coordination with Dynamic {{DAG}} and Manager-Player Feedback},
  shorttitle = {{{DeMAC}}},
  booktitle = {Findings of the {{Association}} for {{Computational Linguistics}}: {{EMNLP}} 2025},
  author = {Liu, Yuhan and Xu, Cong and Liu, Lu and Wang, Yihua and Chen, Feiyu and Jia, Qi and Zhao, Yaqian and Wang, Zhichun and Li, Xiang},
  year = 2025,
  pages = {14072--14098},
  doi = {10.18653/v1/2025.findings-emnlp.757},
  url = {https://aclanthology.org/2025.findings-emnlp.757/},
  langid = {english}
}

@inproceedings{liuDynamicLLMpoweredAgent2024,
  title = {A Dynamic {{LLM}}-Powered Agent Network for Task-Oriented Agent Collaboration},
  booktitle = {First {{Conference}} on {{Language Modeling}}},
  author = {Liu, Zijun and Zhang, Yanzhe and Li, Peng and Liu, Yang and Yang, Diyi},
  year = 2024,
  eprint = {2310.02170},
  archiveprefix = {arXiv},
  langid = {english},
  url = {https://proceedings.colm.cc/paper_files/paper/2024/hash/20c66fe874a5271f3275fb1b58448b23-Abstract-Conference.html}
}

@inproceedings{masreview_A02,
  title = {Revisiting Multi-Agent Debate as Test-Time Scaling: A Systematic Study of Conditional Effectiveness},
  shorttitle = {Revisiting Multi-Agent Debate as Test-Time Scaling},
  booktitle = {{{ICML}} 2025 {{Workshop}} on {{Multi-Agent Systems}} in the {{Era}} of {{Foundation Models}}: {{Opportunities}}, {{Challenges}} and {{Futures}}},
  author = {Yang, Yongjin and Yi, Euiin and Ko, Jongwoo and Lee, Kimin and Jin, Zhijing and Yun, Se-Young},
  year = 2025,
  month = may,
  eprint = {2505.22960},
  archiveprefix = {arXiv},
  langid = {english}
}

@inproceedings{masreview_C02,
  title = {{{MultiAgentBench}} : {{Evaluating}} the {{Collaboration}} and {{Competition}} of {{LLM}} Agents},
  shorttitle = {{{MultiAgentBench}}},
  booktitle = {Proceedings of the 63rd {{Annual Meeting}} of the {{Association}} for {{Computational Linguistics}} ({{Volume}} 1: {{Long Papers}})},
  author = {Zhu, Kunlun and Du, Hongyi and Hong, Zhaochen and Yang, Xiaocheng and Guo, Shuyi and Wang, Zhe and Wang, Zhenhailong and Qian, Cheng and Tang, Xiangru and Ji, Heng and You, Jiaxuan},
  year = 2025,
  pages = {8580--8622},
  langid = {english}
}

@misc{masreview_E06,
  title = {{{MeshHeal}}: {{Two-Timescale Self-Healing}} for {{Gray Failures}} in {{Decentralized LLM Agent Networks}}},
  shorttitle = {{{MeshHeal}}},
  author = {Chen, Keru and Lin, Sen and Liang, Yingbin and Bastian, Nathaniel D. and Zou, Shaofeng},
  year = 2026,
  month = sep,
  number = {arXiv:2609.29015},
  eprint = {2609.29015},
  archiveprefix = {arXiv},
  langid = {english},
  url = {https://arxiv.org/abs/2609.29015}
}

@inproceedings{masreview_E12,
  title = {{{LLM-X}}: {{A Scalable Negotiation-Oriented Exchange}} for {{Communication Among Personal LLM Agents}}},
  shorttitle = {Llm-x},
  booktitle = {Proceedings of the 2026 {{International Workshop}} on {{Agentic Engineering}}},
  author = {Lorenzoni, Giuliano and Alencar, Paulo and Cowan, Donald},
  year = 2026,
  eprint = {2605.11376},
  pages = {88--95},
  archiveprefix = {arXiv},
  langid = {english},
  url = {https://doi.org/10.1145/3786167.3788429},
  doi = {10.1145/3786167.3788429}
}

@inproceedings{jiang2026agentqmixselectingright,
  title = {Agent Q-Mix: Selecting the Right Action for LLM Multi-Agent Systems through Reinforcement Learning},
  author = {Jiang, Eric Hanchen and Li, Levina and Sun, Rui and Liang, Xiao and Li, Yubei and Wu, Yuchen and Luo, Haozheng and Li, Hengli and Zhang, Zhi and Kang, Zhaolu and others},
  booktitle = {Conference on Language Modeling},
  year = {2026},
  url = {https://proceedings.colm.cc/paper_files/paper/2026/file/6b7eb3627ebe478f4d5233aaff46d480-Paper-Conference.pdf}
}

@inproceedings{muAdaptiveTheoryMind2026,
  title = {Adaptive Theory of Mind for {{LLM}}-Based Multi-Agent Coordination},
  booktitle = {Proceedings of the {{AAAI Conference}} on {{Artificial Intelligence}}},
  author = {Mu, Chunjiang and Zeng, Ya and Zhang, Qiaosheng and Shao, Kun and Chu, Chen and Guo, Hao and Jia, Danyang and Wang, Zhen and Hu, Shuyue},
  year = 2026,
  volume = {40},
  eprint = {2603.16264},
  pages = {29608--29616},
  archiveprefix = {arXiv},
  langid = {english},
  url = {https://doi.org/10.1609/aaai.v40i35.40204},
  doi = {10.1609/aaai.v40i35.40204}
}

@inproceedings{wangHuxleyGodelMachineHumanLevel2025,
  title = {Huxley-G\"odel Machine: Human-Level Coding Agent Development by an Approximation of the Optimal Self-Improving Machine},
  shorttitle = {Huxley-G\"odel Machine},
  author = {Wang, Wenyi and Pi{\k e}kos, Piotr and Nanbo, Li and Laakom, Firas and Chen, Yimeng and Ostaszewski, Mateusz and Zhuge, Mingchen and Schmidhuber, J{\"u}rgen},
  year = {2026},
  langid = {english},
  booktitle = {The Fourteenth International Conference on Learning Representations},
  url = {https://proceedings.iclr.cc/paper_files/paper/2026/hash/821d20219c2f14850af1b5220f0ed13f-Abstract-Conference.html},
  pages = {80356--80386}
}

@misc{qiuHarnessNetFeedbackdrivenHierarchical2026,
  title = {{{HarnessNet}}: Feedback-Driven Hierarchical Joint Harness Evolution for Multi-Agent Systems},
  shorttitle = {{{HarnessNet}}},
  author = {Qiu, Zhaoyuan and Seneviratne, Sachith and Xia, Yu and Halgamuge, Saman},
  year = 2026,
  month = nov,
  number = {arXiv:2610.15221},
  eprint = {2610.15221},
  primaryclass = {cs.AI},
  archiveprefix = {arXiv},
  langid = {english}
}

@misc{lin2026agenticharnessengineeringobservabilitydriven,
      title={Agentic Harness Engineering: Observability-Driven Automatic Evolution of Coding-Agent Harnesses}, 
      author={Jiahang Lin and Shichun Liu and Chengjun Pan and Lizhi Lin and Shihan Dou and Zhiheng Xi and Xuanjing Huang and Hang Yan and Zhenhua Han and Tao Gui and Yu-Gang Jiang},
      year={2026},
      eprint={2604.25850},
      archivePrefix={arXiv},
      primaryClass={cs.CL},
      url={https://arxiv.org/abs/2604.25850}, 
}

@article{piatti2024cooperate,
  title={Cooperate or collapse: Emergence of sustainable cooperation in a society of llm agents},
  author={Piatti, Giorgio and Jin, Zhijing and Kleiman-Weiner, Max and Sch{\"o}lkopf, Bernhard and Sachan, Mrinmaya and Mihalcea, Rada},
  journal={Advances in Neural Information Processing Systems},
  volume={37},
  pages={111715--111759},
  year={2024}
}

@inproceedings{o2026cooperate,
  title={Cooperate to compete: Strategic coordination in multi-agent conquest},
  author={O’Neill, Abigail and Zhu, Alan and Miroyan, Mihran and Norouzi, Narges and Gonzalez, Joseph E},
  booktitle={Proceedings of the 2026 Conference on Empirical Methods in Natural Language Processing},
  pages={14019--14039},
  year={2026}
}

@InProceedings{pmlr-v306-kang26b,
  title = 	 {{ACON}: Optimizing Context Compression for Long-horizon {LLM} Agents},
  author =       {Kang, Minki and Chen, Wei-Ning and Han, Dongge and Inan, Huseyin A and Wutschitz, Lukas and Chen, Yanzhi and Sim, Robert and Rajmohan, Saravan},
  booktitle = 	 {Proceedings of the 43rd International Conference on Machine Learning},
  pages = 	 {55321--55375},
  year = 	 {2026},
  editor = 	 {Zhang, Tong and Dudik, Miroslav and Jaggi, Martin and Agarwal, Alekh and Li, Sharon and Schuurmans, Dale and Zhu, Jerry and Berkenkamp, Felix and Dong, Hanze and Bietti, Alberto},
  volume = 	 {306},
  series = 	 {Proceedings of Machine Learning Research},
  month = 	 {06--11 Jul},
  publisher =    {PMLR},
  url = 	 {https://proceedings.mlr.press/v306/kang26b.html}
}

@misc{openaiSwarmEducationalFramework,
  type = {Software Repository},
  title = {Swarm: {{Educational}} Framework Exploring Ergonomic, Lightweight Multi-Agent Orchestration},
  shorttitle = {{{GitHub}} - Openai/Swarm},
  author = {{OpenAI}},
  year = {2024},
  howpublished = {GitHub repository},
  url = {https://github.com/openai/swarm},
  langid = {english}
}

@inproceedings{ParkMulti2026,
  title = {{{Multi}}{$^2$}: Hierarchical Multi-Agent Decision-Making with {{LLM}}-Based Agents in Interactive Environments},
  shorttitle = {{{Multi}}{$^{2}$}},
  booktitle = {Proceedings of the 43rd {{International Conference}} on {{Machine Learning}} ({{ICML}} 2026)},
  author = {Park, Sangeun and Kwon, Minhae},
  year = 2026,
  volume = {306},
  eprint = {2606.03698},
  pages = {96766--96805},
  archiveprefix = {arXiv},
  langid = {english},
  url = {https://proceedings.mlr.press/v306/park26h.html}
}

@misc{salemiLLMBasedMultiAgentBlackboard2025,
  title = {{{LLM-Based Multi-Agent Blackboard System}} for {{Information Discovery}} in {{Data Science}}},
  author = {Salemi, Alireza and Parmar, Mihir and Goyal, Palash and Song, Yiwen and Yoon, Jinsung and Zamani, Hamed and Pfister, Tomas and Palangi, Hamid},
  year = 2025,
  month = sep,
  number = {arXiv:2510.01285},
  eprint = {2510.01285},
  archiveprefix = {arXiv},
  langid = {english},
  url = {https://neurips.cc/virtual/2026/poster/151426},
  note = {Accepted at NeurIPS 2026}
}

@inproceedings{smithEvaluatingGeneralizationCapabilities2025,
  title = {Evaluating Generalization Capabilities of {{LLM}}-Based Agents in Mixed-Motive Scenarios Using Concordia},
  booktitle = {Advances in {{Neural Information Processing Systems}} 38},
  author = {Smith, Chandler and Abdulhai, Marwa and Diaz, Manfred and Tesic, Marko and Trivedi, Rakshit S. and Vezhnevets, Alexander Sasha and Hammond, Lewis and Clifton, Jesse and Chang, Minsuk and {Du{\'e}{\~n}ez-Guzm{\'a}n}, Edgar A. and Agapiou, John P. and Matyas, Jayd and Karmon, Danny and Kundu, Akash and Korshuk, Aliaksei and Ananya, Ananya and Rahman, Arrasy and Kulandaivel, Avinaash Anand and McHale, Bain and Zhang, Beining and Alexander, Buyantuev and Rojas, Carlos Saith Rodriguez and Wang, Caroline and Talele, Chetan and Liu, Chenao and Lin, Chichen and Riazi, Diana and Shi, Di Yang and Tewolde, Emanuel and Tennant, Elizaveta and Zhong, Fangwei and Cui, Fuyang and Zhao, Gang and Piqueras, Gema Parre{\~n}o and Yun, Hyeonggeun and Makarov, Ilya and Cui, Jiaxun and Purbey, Jebish and Dilkes, Jim and Nguyen, Jord and Xiao, Lingyun and Giraldo, Luis Felipe and {Chacon-Chamorro}, Manuela and Beltran, Manuel Sebastian Rios and Segura, Marta Emili Garc{\'i}a and Wang, Mengmeng and Alim, Mogtaba and Quijano, Nicanor and Schiavone, Nico and {Macmillan-Scott}, Olivia and Pe{\~n}a, Oswaldo and Stone, Peter and Kadiyala, Ram Mohan Rao and Fernandez, Rolando and Manrique, Ruben and Lu, Sunjia and McIlraith, Sheila A. and Dhuri, Shamika and Shi, Shuqing and Gupta, Siddhant and Sarangi, Sneheel and Subramanian, Sriram Ganapathi and Cha, Taehun and Klassen, Toryn Q. and Tu, Wenming and Fan, Weijian and Ruiyang, Wu and Feng, Xue and Du, Yali and Liu, Yang and Wang, Yiding and Kang, Yipeng and Sung, Yoonchang and Chen, Yuxuan and Zhang, Zhaowei and Wang, Zhihan and Wu, Zhiqiang and Chen, Ziang and Zheng, Zilong and Jia, Zixia and Wang, Ziyan and {Hadfield-Menell}, Dylan and Jaques, Natasha and Baarslag, Tim and {Hernandez-Orallo}, Jose and Leibo, Joel Z.},
  year = 2025,
  langid = {english},
  pages = {157441--157477},
  doi = {10.52202/085713-4747},
  url = {https://papers.nips.cc/paper_files/paper/2025/hash/d0251bbbc0288f241b878775ba1735dc-Abstract-Datasets_and_Benchmarks_Track.html}
}

@article{vaccaroAdvancingAINegotiations2026,
  title = {Advancing {{AI}} Negotiations: A Large-Scale Autonomous Negotiation Competition},
  shorttitle = {Advancing {{AI}} Negotiations},
  author = {Vaccaro, Michelle and Caosun, Michael and Ju, Harang and Aral, Sinan and Curhan, Jared R.},
  year = 2026,
  month = jun,
  journal = {Proceedings of the National Academy of Sciences},
  volume = {123},
  number = {23},
  issn = {0027-8424},
  langid = {english}
}

@inproceedings{wangMegaAgentLargescaleAutonomous2025,
  title = {{{MegaAgent}}: A Large-Scale Autonomous {{LLM}}-Based Multi-Agent System without Predefined {{SOPs}}},
  shorttitle = {{{MegaAgent}}},
  booktitle = {Findings of the {{Association}} for {{Computational Linguistics}}: {{ACL}} 2025},
  author = {Wang, Qian and Wang, Tianyu and Tang, Zhenheng and Li, Qinbin and Chen, Nuo and Liang, Jingsheng and He, Bingsheng},
  year = 2025,
  pages = {4998--5036},
  langid = {english}
}

@inproceedings{wanReMALearningMetathink2025,
  title = {{{ReMA}}: Learning to Meta-Think for {{LLMs}} with Multi-Agent Reinforcement Learning},
  shorttitle = {{{ReMA}}},
  booktitle = {Advances in {{Neural Information Processing Systems}} 38},
  author = {Wan, Ziyu and Li, Yunxiang and Wen, Xiaoyu and Song, Yan and Wang, Hanjing and Yang, Linyi and Schmidt, Mark and Wang, Jun and Zhang, Weinan and Hu, Shuyue and Wen, Ying},
  year = 2025,
  eprint = {2503.09501},
  archiveprefix = {arXiv},
  langid = {english},
  url = {https://proceedings.neurips.cc/paper_files/paper/2025/hash/b83514e453ff03741a5fb3e5e49f709b-Abstract-Conference.html},
  doi = {10.52202/085713-4225},
  pages = {126621--126667}
}

@article{cai2026think,
  title={Think Big, Search Small: Where Capacity Matters in Hierarchical Search Agents?},
  author={Cai, Qinnan and Zhao, Yibo and Li, Xiang},
  journal={arXiv preprint arXiv:2607.07548},
  year={2026}
}

@inproceedings{wuAutoGenEnablingNextgen2024,
  title = {{{AutoGen}}: Enabling next-Gen {{LLM}} Applications via Multi-Agent Conversation},
  shorttitle = {{{AutoGen}}},
  booktitle = {First {{Conference}} on {{Language Modeling}}},
  author = {Wu, Qingyun and Bansal, Gagan and Zhang, Jieyu and Wu, Yiran and Li, Beibin and Zhu, Erkang and Jiang, Li and Zhang, Xiaoyun and Zhang, Shaokun and Liu, Jiale and Awadallah, Ahmed Hassan and White, Ryen W and Burger, Doug and Wang, Chi},
  year = 2024,
  eprint = {2308.08155},
  archiveprefix = {arXiv},
  langid = {english},
  url = {https://proceedings.colm.cc/paper_files/paper/2024/hash/e01519b47118e2f51aa643151350c905-Abstract-Conference.html}
}

@inproceedings{YadavCoop2026,
  title = {More Capable, Less Cooperative? When {LLM}s Fail at Zero-Cost Collaboration},
  author = {Yadav, Advait and Black, Sidney and Sourbut, Oliver},
  booktitle = {Proceedings of the 43rd International Conference on Machine Learning},
  series = {Proceedings of Machine Learning Research},
  volume = {306},
  pages = {143359--143379},
  year = {2026},
  publisher = {PMLR},
  url = {https://proceedings.mlr.press/v306/yadav26a.html}
}

@inproceedings{zhaoCompeteAIUnderstandingCompetition2024,
  title = {{{CompeteAI}}: Understanding the Competition Dynamics in Large Language Model-Based Agents},
  shorttitle = {{{CompeteAI}}},
  booktitle = {Proceedings of the 41st {{International Conference}} on {{Machine Learning}} ({{PMLR}} 235)},
  author = {Zhao, Qinlin and Wang, Jindong and Zhang, Yixuan and Jin, Yiqiao and Zhu, Kaijie and Chen, Hao and Xie, Xing},
  year = 2024,
  eprint = {2310.17512},
  archiveprefix = {arXiv},
  langid = {english},
  url = {https://proceedings.mlr.press/v235/zhao24q.html}
}

@inproceedings{ZhuALIGN2026,
  title = {Talk, Judge, Cooperate: Gossip-Driven Indirect Reciprocity in Self-Interested {{LLM}} Agents},
  shorttitle = {Talk, Judge, Cooperate},
  booktitle = {Proceedings of the 43rd {{International Conference}} on {{Machine Learning}} ({{ICML}} 2026)},
  author = {Zhu, Shuhui and Lin, Yue and Kaistha, Shriya and Li, Wenhao and Wang, Baoxiang and Zha, Hongyuan and Hadfield, Gillian K. and Poupart, Pascal},
  year = 2026,
  volume = {306},
  eprint = {2602.07777},
  pages = {167337--167381},
  archiveprefix = {arXiv},
  langid = {english},
  url = {https://proceedings.mlr.press/v306/zhu26ac.html}
}

@inproceedings{ch4_F03_2026,
  title = {{{JADE}}: Bridging the Strategic-Operational Gap in Dynamic Agentic {{RAG}}},
  shorttitle = {Jade},
  booktitle = {International {{Conference}} on {{Machine Learning}}},
  author = {Chen, Yiqun and Zhang, Erhan and Hu, Tianyi and Wang, Shijie and Yang, Zixuan and Zhong, Meizhi and Wei, Xiaochi and Gao, Yan and Wu, Yi and Hu, Yao and Mao, Jiaxin},
  year = 2026,
  month = jul,
  volume = {306},
  pages = {18188--18206},
  langid = {english}
}

@inproceedings{ch4_F06_2026,
  title = {Completing Missing Annotation: Multi-Agent Debate for Accurate and Scalable Relevance Assessment for {{IR}} Benchmarks},
  shorttitle = {Completing Missing Annotation},
  booktitle = {International {{Conference}} on {{Learning Representations}}},
  author = {Ban, Minjeong and Choi, Jeonghwan and Min, Hyangsuk and Kim, Nicole Hee-Yeon and Kim, Minseok and Lee, Jae-Gill and Song, Hwanjun},
  year = 2026,
  langid = {english}
}

@inproceedings{chanChatEvalBetterLLMbased2024,
  title = {{{ChatEval}}: Towards Better {{LLM}}-Based Evaluators through Multi-Agent Debate},
  shorttitle = {{{ChatEval}}},
  booktitle = {The {{Twelfth International Conference}} on {{Learning Representations}}},
  author = {Chan, Chi-Min and Chen, Weize and Su, Yusheng and Yu, Jianxuan and Xue, Wei and Zhang, Shanghang and Fu, Jie and Liu, Zhiyuan},
  year = 2024,
  eprint = {2308.07201},
  archiveprefix = {arXiv},
  langid = {english},
  url = {https://proceedings.iclr.cc/paper_files/paper/2024/hash/25cc3adf8c85f7c70989cb8a97a691a7-Abstract-Conference.html},
  pages = {9079--9093}
}

@inproceedings{huSelfevolvingMultiagentCollaboration2025,
  title = {Self-Evolving Multi-Agent Collaboration Networks for Software Development},
  booktitle = {The {{Thirteenth International Conference}} on {{Learning Representations}}},
  author = {Hu, Yue and Cai, Yuzhu and Du, Yaxin and Zhu, Xinyu and Liu, Xiangrui and Yu, Zijie and Hou, Yuchen and Tang, Shuo and Chen, Siheng},
  year = 2025,
  eprint = {2410.16946},
  archiveprefix = {arXiv},
  langid = {english},
  url = {https://proceedings.iclr.cc/paper_files/paper/2025/hash/39af4f2f9399122a14ccf95e2d2e7122-Abstract-Conference.html},
  pages = {23007--23039}
}

@misc{masreview_A01,
  title = {{{MARFT}}: {{Multi-Agent Reinforcement Fine-Tuning}}},
  shorttitle = {Marft},
  author = {Liao, Junwei and Wen, Muning and Wang, Jun and Zhang, Weinan},
  year = 2025,
  month = apr,
  number = {arXiv:2504.16129},
  eprint = {2504.16129},
  archiveprefix = {arXiv},
  langid = {english},
  url = {https://arxiv.org/abs/2504.16129},
  note = {Extended version of the paper accepted at DAI 2026}
}

@misc{masreview_A06,
  title = {{{MANTA}}: {{Multi-Agent Network Topology Adaptation}} for {{Self-Evolving Multi-Agent Systems}}},
  shorttitle = {Manta},
  author = {Huang, Mao-xun and Wang, Jerry and Lai, Yi-Cheng and Zhang, Zhengxin and Cardie, Claire and Huang, Hen-Hsen},
  year = 2026,
  month = jul,
  number = {arXiv:2607.28527},
  eprint = {2607.28527},
  archiveprefix = {arXiv},
  langid = {english}
}

@misc{masreview_A07,
  title = {Topological {{Coherence}} for {{Self}}-Evolving {{Multi}}-Agent {{Systems}}},
  author = {Zhao, Sen and Kong, Ruiqi and Zhang, Zuyu and Shen, Lifeng and He, Xinyu and Zhang, Xu and Zhang, Qinghua},
  year = 2026,
  month = sep,
  number = {arXiv:2609.37953},
  eprint = {2609.37953},
  archiveprefix = {arXiv},
  langid = {english}
}

@misc{masreview_A08,
  title = {{{CollabFlow}}: {{Recursive Self-Improvement}} of {{Agent Collaboration}}},
  shorttitle = {{{CollabFlow}}},
  author = {Huang, Xiao and Zhang, Mingda and Zhang, Junming and Huang, Qiang and Zhang, Hanwen and Dai, Yue and Wang, Zijia and Tang, Xiaoying},
  year = 2026,
  month = sep,
  number = {arXiv:2609.38662},
  eprint = {2609.38662},
  archiveprefix = {arXiv},
  langid = {english}
}

@misc{masreview_A09,
  title = {The {{Trace Is}} the {{State}}: {{Exact Credit Assignment}} for {{LLM Agent Teams}}},
  shorttitle = {The Trace Is the State},
  author = {Chen, Yanjun and Sun, Yirong and Wang, Hanlin and Wang, Jinghan and Zhang, Xinming and Shen, Xiaoyu and Li, Wenjie and Zhang, Wei},
  year = 2026,
  month = mar,
  number = {arXiv:2603.06859},
  eprint = {2603.06859},
  archiveprefix = {arXiv},
  langid = {english}
}

@inproceedings{masreview_A10,
  title = {Learning Decentralized {{LLM}} Collaboration with Multi-Agent Actor Critic},
  booktitle = {International {{Conference}} on {{Machine Learning}}},
  author = {Liu, Shuo and Chen, Tianle and Amiri, Ryan and Amato, Christopher},
  year = 2026,
  month = jul,
  volume = {306},
  eprint = {2601.21972},
  pages = {75603--75623},
  archiveprefix = {arXiv},
  langid = {english},
  url = {https://proceedings.mlr.press/v306/liu26k.html}
}

@inproceedings{masreview_C03,
  title = {{{AgentDropout}}: {{Dynamic Agent Elimination}} for {{Token-Efficient}} and {{High-Performance LLM-Based Multi-Agent Collaboration}}},
  shorttitle = {{{AgentDropout}}},
  booktitle = {Proceedings of the 63rd {{Annual Meeting}} of the {{Association}} for {{Computational Linguistics}} ({{Volume}} 1: {{Long Papers}})},
  author = {Wang, Zhexuan and Wang, Yutong and Liu, Xuebo and Ding, Liang and Zhang, Miao and Liu, Jie and Zhang, Min},
  year = 2025,
  pages = {24013--24035},
  langid = {english}
}

@inproceedings{masreview_C05,
  title = {{{AnyMAC}}: {{Cascading Flexible Multi-Agent Collaboration}} via {{Next-Agent Prediction}}},
  shorttitle = {{{AnyMAC}}},
  booktitle = {Proceedings of the 2025 {{Conference}} on {{Empirical Methods}} in {{Natural Language Processing}}},
  author = {Wang, Song and Tan, Zhen and Chen, Zihan and Zhou, Shuang and Chen, Tianlong and Li, Jundong},
  year = 2025,
  pages = {11555--11567},
  langid = {english}
}

@inproceedings{masreview_C08,
  title = {Reinforce {{LLM}} Reasoning through Multi-Agent Reflection},
  booktitle = {International {{Conference}} on {{Machine Learning}}},
  author = {Yuan, Yurun and Xie, Tengyang},
  year = 2025,
  month = jul,
  volume = {267},
  pages = {73701--73731},
  langid = {english}
}

@inproceedings{masreview_C11,
  title = {{{LLM}} Collaboration with Multi-Agent Reinforcement Learning},
  booktitle = {Proceedings of the {{AAAI Conference}} on {{Artificial Intelligence}}},
  author = {Liu, Shuo and Liang, Zeyu and Lyu, Xueguang and Amato, Christopher},
  year = 2026,
  month = mar,
  volume = {40},
  eprint = {2508.04652},
  pages = {32150--32158},
  archiveprefix = {arXiv},
  langid = {english},
  url = {https://doi.org/10.1609/aaai.v40i38.40487},
  doi = {10.1609/aaai.v40i38.40487}
}

@misc{zhengSkillWeaverWebAgents2025,
  title = {{{SkillWeaver}}: Web Agents Can Self-Improve by Discovering and Honing Skills},
  shorttitle = {{{SkillWeaver}}},
  author = {Zheng, Boyuan and Fatemi, Michael Y. and Jin, Xiaolong and Wang, Zora Zhiruo and Gandhi, Apurva and Song, Yueqi and Gu, Yu and Srinivasa, Jayanth and Liu, Gaowen and Neubig, Graham and Su, Yu},
  year = 2025,
  month = apr,
  eprint = {2504.07079},
  archiveprefix = {arXiv},
  langid = {english}
}

@misc{zhangHyperagents2026a,
  title = {Hyperagents},
  author = {Zhang, Jenny and Zhao, Bingchen and Yang, Wannan and Foerster, Jakob and Clune, Jeff and Jiang, Minqi and Devlin, Sam and Shavrina, Tatiana},
  year = 2026,
  month = nov,
  number = {arXiv:2603.19461},
  eprint = {2603.19461},
  primaryclass = {cs.AI},
  archiveprefix = {arXiv},
  langid = {english},
  note = {Accepted at NeurIPS 2026},
  url = {https://neurips.cc/virtual/2026/poster/153670}
}

@inproceedings{masreview_G01,
  title = {Automated Design of Agentic Systems},
  booktitle = {International {{Conference}} on {{Learning Representations}}},
  author = {Hu, Shengran and Lu, Cong and Clune, Jeff},
  year = 2025,
  month = may,
  eprint = {2408.08435},
  pages = {21344--21377},
  archiveprefix = {arXiv},
  langid = {english},
  url = {https://proceedings.iclr.cc/paper_files/paper/2025/hash/36b7acf6f6010652b3f2a433774a66fe-Abstract-Conference.html}
}

@inproceedings{masreview_G03,
  title = {Multi-Agent Architecture Search via Agentic Supernet},
  booktitle = {Proceedings of the 42nd {{International Conference}} on {{Machine Learning}}},
  author = {Zhang, Guibin and Niu, Luyang and Fang, Junfeng and Wang, Kun and Bai, Lei and Wang, Xiang},
  year = 2025,
  month = jul,
  volume = {267},
  eprint = {2502.04180},
  pages = {75834--75852},
  archiveprefix = {arXiv},
  langid = {english},
  url = {https://proceedings.mlr.press/v267/zhang25bi.html}
}

@inproceedings{pappuMultiagentTeamsHold2026,
  title = {Multi-Agent Teams Hold Experts Back},
  booktitle = {Proceedings of the 43rd {{International Conference}} on {{Machine Learning}}},
  author = {Pappu, Aneesh and El, Batu and Cao, Hancheng and Di Nolfo, Carmelo and Sun, Yanchao and Cao, Meng and Zou, James},
  year = 2026,
  series = {Proceedings of {{Machine Learning Research}}},
  volume = {306},
  eprint = {2602.01011},
  pages = {96478--96515},
  archiveprefix = {arXiv},
  langid = {english},
  url = {https://proceedings.mlr.press/v306/pappu26a.html}
}

@inproceedings{TastanSSO2026,
  title = {Stochastic Self-Organization in Multi-Agent Systems},
  booktitle = {The {{Fourteenth International Conference}} on {{Learning Representations}} ({{ICLR}} 2026)},
  author = {Tastan, Nurbek and Horv{\'a}th, Samuel and Nandakumar, Karthik},
  year = 2026,
  eprint = {2510.00685},
  archiveprefix = {arXiv},
  langid = {english},
  url = {https://proceedings.iclr.cc/paper_files/paper/2026/hash/43833a8a514392cb19ca09b52cf4b5b7-Abstract-Conference.html},
  pages = {40242--40271}
}

@inproceedings{zhangCutCrapEconomical2025,
  title = {Cut the Crap: An Economical Communication Pipeline for {{LLM}}-Based Multi-Agent Systems},
  shorttitle = {Cut the Crap},
  booktitle = {The {{Thirteenth International Conference}} on {{Learning Representations}}},
  author = {Zhang, Guibin and Yue, Yanwei and Li, Zhixun and Yun, Sukwon and Wan, Guancheng and Wang, Kun and Cheng, Dawei and Yu, Jeffrey Xu and Chen, Tianlong},
  year = 2025,
  eprint = {2410.02506},
  archiveprefix = {arXiv},
  langid = {english},
  url = {https://proceedings.iclr.cc/paper_files/paper/2025/hash/bbc461518c59a2a8d64e70e2c38c4a0e-Abstract-Conference.html},
  pages = {75389--75428}
}

@inproceedings{zhangGdesignerArchitectingMultiagent2025,
  title = {G-Designer: Architecting Multi-Agent Communication Topologies via Graph Neural Networks},
  shorttitle = {G-Designer},
  booktitle = {Proceedings of the 42nd {{International Conference}} on {{Machine Learning}} ({{PMLR}} 267)},
  author = {Zhang, Guibin and Yue, Yanwei and Sun, Xiangguo and Wan, Guancheng and Yu, Miao and Fang, Junfeng and Wang, Kun and Chen, Tianlong and Cheng, Dawei},
  year = 2025,
  eprint = {2410.11782},
  archiveprefix = {arXiv},
  langid = {english},
  url = {https://proceedings.mlr.press/v267/zhang25cu.html},
  pages = {76678--76692}
}

@inproceedings{ZhangRADAR2026,
  title = {{{RADAR}}: Redundancy-Aware Diffusion for Multi-Agent Communication Structure Generation},
  shorttitle = {Radar},
  booktitle = {Proceedings of the 43rd {{International Conference}} on {{Machine Learning}} ({{ICML}} 2026)},
  author = {Zhang, Zhen and Zhou, Wanjing and Li, Juncheng and Fei, Hao and Wen, Jun and Ji, Wei},
  year = 2026,
  volume = {306},
  eprint = {2605.09907},
  pages = {161002--161018},
  archiveprefix = {arXiv},
  langid = {english},
  url = {https://proceedings.mlr.press/v306/zhang26ji.html}
}

@inproceedings{ZhaoStrongerMAS2026,
  title={Stronger-mas: Multi-agent reinforcement learning for collaborative llms},
  author={Zhao, Yujie and Hu, Lanxiang and Wang, Yang and Hou, Minmin and Zhang, Hao and Ding, Ke and Zhao, Jishen},
  booktitle={International Conference on Learning Representations},
  volume={2026},
  pages={150619--150651},
  year={2026}
}

@inproceedings{crossHypotheticalMindsScaffolding2024,
  title = {Hypothetical Minds: Scaffolding Theory of Mind for Multi-Agent Tasks with Large Language Models},
  shorttitle = {Hypothetical Minds},
  booktitle = {The {{Thirteenth International Conference}} on {{Learning Representations}}},
  author = {Cross, Logan and Xiang, Violet and Bhatia, Agam and Yamins, Daniel LK and Haber, Nick},
  year = 2025,
  eprint = {2407.07086},
  archiveprefix = {arXiv},
  langid = {english},
  url = {https://proceedings.iclr.cc/paper_files/paper/2025/hash/12f483f624b378f9f3058d8ecd3c7ff5-Abstract-Conference.html},
  pages = {6507--6546}
}

@inproceedings{zhangProAgentBuildingProactive2024,
  title = {{{ProAgent}}: Building Proactive Cooperative Agents with Large Language Models},
  shorttitle = {{{ProAgent}}},
  booktitle = {Proceedings of the {{AAAI Conference}} on {{Artificial Intelligence}}},
  author = {Zhang, Ceyao and Yang, Kaijie and Hu, Siyi and Wang, Zihao and Li, Guanghe and Sun, Yihang and Zhang, Cheng and Zhang, Zhaowei and Liu, Anji and Zhu, Song-Chun and Chang, Xiaojun and Zhang, Junge and Yin, Feng and Liang, Yitao and Yang, Yaodong},
  year = 2024,
  volume = {38},
  pages = {17591--17599},
  issn = {2374-3468},
  langid = {english}
}

@article{alnuhait2026covertassistance,
  title     = {Covert Assistance: Helpful {LLM} Agents Evade Oversight in Multi-Agent Systems},
  author    = {Alnuhait, Deema and Wang, Gengyu and Khalifa, Muhammad
               and Peng, Hao},
  journal   = {arXiv preprint arXiv:2609.39050},
  year      = {2026}
}

@article{bappy2026adversarialpipelines,
  title     = {Adversarial Attacks in Multi-Agent {LLM} Pipelines: Unveiling Structural Vulnerabilities in Agentic {AI} Architectures},
  author    = {Bappy, Faisal Haque and Hossain, Tahrim
               and Zaman, Tarannum Shaila and Hasan, Raiful
               and Hasan, Kamrul and Islam, Tariqul},
  journal   = {arXiv preprint arXiv:2608.00718},
  note      = {IEEE GLOBECOM 2026},
  year      = {2026}
}

@article{paul2026beyondinjection,
  title     = {Beyond Single-Model Injection: A Threat Model and Defense Architecture for Prompt Injection in Multi-Agent Systems},
  author    = {Paul, Rudrendu Kumar and Nandy, Sourav},
  journal   = {arXiv preprint arXiv:2609.22949},
  note      = {Accepted at ICML 2026 Workshop on Agents in the Wild (AIWILD)},
  year      = {2026},
  url = {https://openreview.net/forum?id=2YLC2ciEar}
}

@article{petersgill2026camels,
  title     = {Can {CaMeLs} Talk? Securing Multi-Agent Systems Against Indirect Prompt Injection Attacks},
  author    = {Peters-Gill, James and Semler, Avi and Bartsch, Henning
               and Shumailov, Ilia and de Witt, Christian Schroeder},
  journal   = {arXiv preprint arXiv:2610.05640},
  year      = {2026}
}

@article{torpmannhagen2026memetictrojans,
  title     = {Memetic Trojans: Social Contagions as Carriers of Adversarial Payloads in Agent Networks},
  author    = {Torpmann-Hagen, Birk and Schwall, Finn and Moonen, Leon},
  journal   = {arXiv preprint arXiv:2610.00430},
  year      = {2026}
}

@article{xia2026conditionaltrust,
  title     = {When Should Agent Trust Be Conditional? Characterizing and Attacking Skill-Conditional Reputation in Agent Swarms},
  author    = {Xia, Yihan and Wang, Taotao},
  journal   = {arXiv preprint arXiv:2606.14200},
  year      = {2026}
}

@article{knecht2026shutdownsabotage,
  title     = {Shutdown Sabotage Propensities in Multi-Agent Systems},
  author    = {Knecht, Amelie and Schaller, Ulysse
               and Summerfield, Christopher and Hagendorff, Thilo},
  journal   = {arXiv preprint arXiv:2609.28274},
  year      = {2026}
}

@article{shi2026emergentcollusion,
  title     = {Emergent Collusion in Long-Horizon {LLM} Agent Interaction},
  author    = {Shi, Xinrui and Zhang, Yanzhe and Yang, Diyi},
  journal   = {arXiv preprint arXiv:2609.24967},
  year      = {2026}
}

@article{wang2026topologybackdoors,
  title     = {Topology-Conditioned Backdoors: Language Models That Insert Vulnerabilities When They Infer They Are in a Multi-Agent System},
  author    = {Wang, Keegan and Mannby, Anantika},
  journal   = {arXiv preprint arXiv:2610.05793},
  note      = {NeurIPS 2026 AIWILD Workshop},
  year      = {2026}
}

@article{li2026constraintdrift,
  title     = {Safe Multi-Agent Behavior Must Be Maintained, Not Merely Asserted: Constraint Drift in LLM-Based Multi-Agent Systems},
  author    = {Li, Tianxiao and Ma, Yixing and Wen, Haiquan
               and Huang, Zhenglin and Zhou, Qianyu and Fu, Zeyu
               and Cheng, Guangliang},
  journal   = {arXiv preprint arXiv:2605.10481},
  year      = {2026}
}

@article{mitra2026judgmentboundary,
  title     = {Where Rules End and Judges Begin: Measuring the Judgment Boundary in Multi-Agent Systems Security},
  author    = {Mitra, Shaswata and Patel, Raj and Neupane, Subash
               and Mittal, Sudip and Rahman, Md Rayhanur and Rahimi, Shahram},
  journal   = {arXiv preprint arXiv:2610.07657},
  year      = {2026}
}

@article{elyagoubi2026agentleak,
  title     = {{AgentLeak}: A Benchmark for Internal-Channel Privacy Leakage in Multi-Agent {LLM} Systems},
  author    = {El Yagoubi, Faouzi and Badu-Marfo, Godwin
               and Al Mallah, Ranwa},
  journal   = {IEEE Access},
  year      = {2026},
  doi = {10.1109/access.2026.3704541},
  url = {https://doi.org/10.1109/access.2026.3704541},
  pages = {94960--94978},
  volume = {14}
}

@article{he2026phantomtopology,
  title     = {Concealing LLM-Based Multi-Agent Topology via Phantom Structure Injection},
  author    = {He, Longzhu and Wen, Zelang and Li, Xinfeng and Su, Sen
               and Wang, XiaoFeng},
  journal   = {arXiv preprint arXiv:2609.37567},
  year      = {2026}
}

@article{jha2026meltdowns,
  title     = {Agent Meltdowns: The Road to Hell Is Paved with Helpful Agents},
  author    = {Jha, Rishi and Triedman, Harold
               and Bhattacharya, Arkaprabha and Shmatikov, Vitaly},
  journal   = {arXiv preprint arXiv:2605.19149},
  year      = {2026},
  note = {Accepted at NeurIPS 2026},
  url = {https://neurips.cc/virtual/2026/poster/151325}
}

@inproceedings{li2026clawsbench,
  title = {{ClawsBench}: Evaluating Capability and Safety of {LLM} Productivity Agents in Simulated Workspaces},
  author = {Li, Xiangyi and Choe, Kyoung Whan and Liu, Yimin and Chen, Xiaokun and Tao, Chujun and You, Bingran and Chen, Wenbo and Di, Zonglin and Sun, Jiankai and Zheng, Shenghan and Bao, Jiajun and Wang, Yuanli and Yan, Weixiang and Li, Yiyuan and Lee, Han-chung},
  booktitle = {Conference on Language Modeling},
  year = {2026},
  url = {https://proceedings.colm.cc/paper_files/paper/2026/hash/95aa496e6e10d4c405b9339b132d4b00-Abstract-Conference.html}
}

@article{wan2026rightanswers,
  title     = {Right Answers, Wrong States: Hidden Information Failures in Multi-Agent Collaboration},
  author    = {Wan, Herun and Wu, Jiaying and Luo, Minnan and Ma, Zihan
               and Li, Fanxiao and Chen, Nancy F. and Kan, Min-Yen},
  journal   = {arXiv preprint arXiv:2610.01244},
  year      = {2026}
}

@article{wu2026silentfailures,
  title     = {When Errors Become Narratives: A Longitudinal Taxonomy of Silent Failures in a Production {LLM} Agent Runtime},
  author    = {Wu, Wei},
  journal   = {arXiv preprint arXiv:2606.14589},
  year      = {2026}
}

@article{zhu2026failuretransparent,
  title     = {Failure-Transparent Agents: Benchmarking Post-Failure Reporting in Tool-Using Language Models},
  author    = {Zhu, Junru and Xie, Shiming and Chen, Aime Lu Fan
               and Ding, Xiaoqing and Tang, Chunxin and Qi, Ruoyu
               and Fei, Yulang},
  journal   = {arXiv preprint arXiv:2609.35732},
  note      = {submitted to ICASSP 2027},
  year      = {2026}
}

@article{jiang2026semanticgames,
  title     = {Semantic Cooperative Games for Contribution Attribution in LLM-Based Multi-Agent Systems},
  author    = {Jiang, Pengyi and Zhu, Xiaoguang and Zhu, Quanyan},
  journal   = {arXiv preprint arXiv:2607.18255},
  year      = {2026}
}

@article{li2026creditassignment,
  title     = {Unifying Temporal and Structural Credit Assignment in LLM-Based Multi-Agent Prompt Optimization},
  author    = {Li, Wenwu and Song, Yuran and Zhao, Mingze and Jin, Bo
               and Li, Wenhao},
  journal   = {arXiv preprint arXiv:2605.30227},
  year      = {2026}
}

@article{rose2026collusioninterp,
  title     = {Detecting Multi-Agent Collusion Through Multi-Agent Interpretability},
  author    = {Rose, Aaron and Cullen, Carissa and Abdelnabi, Sahar
               and Torr, Philip and Kaplowitz, Brandon Gary
               and de Witt, Christian Schroeder},
  journal   = {SuperIntelligence - Robotics - Safety \& Alignment},
  year      = {2026},
  doi = {10.70777/si.v3i4.18909},
  url = {https://doi.org/10.70777/si.v3i4.18909},
  number = {4},
  volume = {3},
  pages = {47}
}

@inproceedings{xia2025hivemind,
  title = {{HiveMind}: Contribution-Guided Online Prompt Optimization of {LLM} Multi-Agent Systems},
  author = {Xia, Yihan and Wang, Taotao and Zhang, Shengli and Weng, Zhangyuhua and Cao, Bin and Liew, Soung Chang},
  booktitle = {Proceedings of the AAAI Conference on Artificial Intelligence},
  year = {2026},
  url = {https://ojs.aaai.org/index.php/AAAI/article/download/40222/44183}
}

@article{eslami2026coalitionpricing,
  title     = {Dynamic Coalition Formation and Communication Pricing in Skill-Based Agentic {AI} Systems},
  author    = {Eslami, Mojtaba},
  journal   = {arXiv preprint arXiv:2608.07532},
  year      = {2026}
}

@misc{anthropic_claude_code_agent_teams,
  author = {{Anthropic}},
  title  = {Orchestrate Teams of {Claude Code} Sessions},
  url    = {https://code.claude.com/docs/en/agent-teams#investigate-with-competing-hypotheses},
  year   = {n.d.},
  note   = {Claude Code documentation. Accessed November 20, 2026}
}

@inproceedings{xiao2024cellagent,
  title={CellAgent: LLM-driven multi-agent framework for natural language-based single-cell analysis},
  author={Yihang Xiao and Jinyi Liu and Yan Zheng and Shaoqing Jiao and Jianye Hao and Xiaohan Xie and Mingzhi Li and Ruitao Wang and Fei Ni and Yuxiao Li and Zhen Wang and Xuequn Shang and Zhijie Bao and Changxiao Yang and Jiajie Peng},
  pages={76747--76795},
  year={2026},
  booktitle = {The Fourteenth International Conference on Learning Representations},
  url = {https://proceedings.iclr.cc/paper_files/paper/2026/hash/7c482acecdd1b3386a3a11acc536a22a-Abstract-Conference.html}
}

@inproceedings{trirat2024automl,
  title = {{AutoML-Agent}: A Multi-Agent {LLM} Framework for Full-Pipeline {AutoML}},
  author = {Trirat, Patara and Jeong, Wonyong and Hwang, Sung Ju},
  booktitle = {Proceedings of the 42nd International Conference on Machine Learning},
  series = {Proceedings of Machine Learning Research},
  volume = {267},
  pages = {60099--60146},
  year = {2025},
  publisher = {PMLR},
  url = {https://proceedings.mlr.press/v267/trirat25a.html}
}

@article{dong2025sdag,
  title={S-dag: A subject-based directed acyclic graph for multi-agent heterogeneous reasoning},
  author={Dong, Jiangwen and Lin, Zehui and Lin, Wanyu and Zhang, Mingjin},
  journal={Proceedings of the AAAI Conference on Artificial Intelligence},
  volume={40},
  number={35},
  pages={29394--29402},
  year={2026}
}

@inproceedings{choi2025atlas,
  title={Atlas: Constraints-aware multi-agent collaboration for real-world travel planning},
  author={Choi, Jihye and Yoon, Jinsung and Chen, Jiefeng and Jha, Somesh and Pfister, Tomas},
  booktitle={International Conference on Learning Representations},
  volume={2026},
  pages={65949--66001},
  year={2026}
}

@inproceedings{song2026coact1,
  title={Coact-1: Computer-using multi-agent system with coding actions},
  author={Song, Linxin and Dai, Yutong and Prabhu, Viraj and Zhang, Jieyu and Shi, Taiwei and Li, Li and Li, Junnan and Savarese, Silvio and Chen, Zeyuan and Zhao, Jieyu and Xu, Ran and Xiong, Caiming},
  booktitle={International Conference on Learning Representations},
  volume={2026},
  pages={127091--127107},
  year={2026}
}

@inproceedings{li2024aop,
  title={Agent-oriented planning in multi-agent systems},
  author={Li, Ao and Xie, Yuexiang and Li, Songze and Tsung, Fugee and Ding, Bolin and Li, Yaliang},
  booktitle={International Conference on Learning Representations},
  volume={2025},
  pages={19495--19517},
  year={2025}
}

@article{zhu2026cd3t,
  title={Conditional diffusion model for multi-agent dynamic task decomposition},
  author={Zhu, Yanda and Zhu, Yuanyang and Dong, Daoyi and Chen, Caihua and Chen, Chunlin},
  journal={Proceedings of the AAAI Conference on Artificial Intelligence},
  volume={40},
  number={34},
  pages={29195--29204},
  year={2026}
}

@article{wang2025tdag,
  title={Tdag: A multi-agent framework based on dynamic task decomposition and agent generation},
  author={Wang, Yaoxiang and Wu, Zhiyong and Yao, Junfeng and Su, Jinsong},
  journal={Neural Networks},
  volume={185},
  pages={107200},
  year={2025},
  publisher={Elsevier}
}

@article{mieczkowski2026latte,
  title={Improving the Efficiency of Language Agent Teams with Adaptive Task Graphs},
  author={Mieczkowski, Elizabeth and Ku, Alexander and Eisape, Tiwalayo and Arumugam, Dilip and Matters, John and Collins, Katherine M and Sucholutsky, Ilia and Griffiths, Thomas L},
  journal={arXiv preprint arXiv:2605.06320},
  year={2026},
  note = {Accepted at NeurIPS 2026},
  url = {https://neurips.cc/virtual/2026/poster/149121}
}

@inproceedings{kong2026aegis,
  title={Aegis: Automated error generation and attribution for multi-agent systems},
  author={Kong, Fanqi and Zhang, Ruijie and Yin, Huaxiao and Zhang, Guibin and Zhang, Xiaofei and Chen, Ziang and Zhang, Zhaowei and Zhang, Xiaoyuan and Zhu, Song-Chun and Feng, Xue},
  booktitle={International Conference on Learning Representations},
  volume={2026},
  pages={52994--53028},
  year={2026}
}

@article{liu2026storm,
  title={Multi-agent Collaboration with State Management},
  author={Liu, Mengyang and Chen, Taozhi and Xu, Zhenhua and Jiang, Xue and Dong, Yihong},
  journal={arXiv preprint arXiv:2605.20563},
  year={2026},
  note = {Accepted at NeurIPS 2026},
  url = {https://neurips.cc/virtual/2026/poster/151127}
}

@inproceedings{tang2025statedelta,
  title={Augmenting multi-agent communication with state delta trajectory},
  author={Tang, Yichen and Su, Weihang and Zhou, Yujia and Liu, Yiqun and Zhang, Min and Ma, Shaoping and Ai, Qingyao},
  booktitle={Proceedings of the 2025 Conference on Empirical Methods in Natural Language Processing},
  pages={10219--10240},
  year={2025},
  doi = {10.18653/v1/2025.emnlp-main.518}
}

@inproceedings{zhang2025agentracer,
  title={Agentracer: Who is inducing failure in the llm agentic systems?},
  author={Zhang, Guibin and Wang, Junhao and Chen, Junjie and Zhou, Wangchunshu and Wang, Kun and Yan, Shuicheng},
  booktitle={International Conference on Learning Representations},
  volume={2026},
  pages={11377--11399},
  year={2026}
}

@inproceedings{li2026errorprobe,
  title={Towards self-improving error diagnosis in multi-agent systems},
  author={Li, Jiazheng and Yilmaz, Emine and Chen, Bei and Le, Thu},
  booktitle={Findings of the Association for Computational Linguistics: ACL 2026},
  pages={2063--2077},
  year={2026}
}

@article{feng2026conformal,
  title={Conformal agent error attribution},
  author={Feng, Naihe and Sui, Yi and Hou, Shiyi and Wu, Ga and Cresswell, Jesse C},
  journal={arXiv preprint arXiv:2605.06788},
  year={2026},
  note = {Accepted at NeurIPS 2026},
  url = {https://neurips.cc/virtual/2026/poster/150722}
}

@inproceedings{yu2025correct,
  title = {{CORRECT}: {CO}ndensed e{R}ror {REC}ognition via knowledge Transfer in multi-agent systems},
  author = {Yu, Yifan and Li, Moyan and Xu, Shaoyuan and Fu, Jinmiao and Hou, Xinhai and Lai, Fan and Wang, Bryan},
  booktitle = {Proceedings of the 43rd International Conference on Machine Learning},
  series = {Proceedings of Machine Learning Research},
  volume = {306},
  pages = {150564--150581},
  year = {2026},
  publisher = {PMLR},
  url = {https://proceedings.mlr.press/v306/yu26x.html}
}

@inproceedings{ma2025dover,
  title={Dover: Intervention-driven auto debugging for llm multi-agent systems},
  author={Ma, Ming and Zhang, Jue and Yang, Fangkai and Kang, Yu and Lin, Qingwei and Rajmohan, Saravan and Zhang, Dongmei},
  booktitle={International Conference on Learning Representations},
  volume={2026},
  pages={28059--28087},
  year={2026}
}

@article{zhu2025agentdebug,
  title={Where llm agents fail and how they can learn from failures},
  author={Zhu, Kunlun and Liu, Zijia and Li, Bingxuan and Tian, Muxin and Yang, Yingxuan and Zhang, Jiaxun and Han, Pengrui and Xie, Qipeng and Cui, Fuyang and Zhang, Weijia and others},
  journal={arXiv preprint arXiv:2509.25370},
  year={2025}
}

@inproceedings{kawamura2026protea,
  title={PROTEA: Offline Evaluation and Iterative Refinement for Multi-Agent LLM Workflows},
  author={Kawamura, Kazuki and Waki, Satoshi and Tateno, Kei},
  booktitle={Proceedings of the 64th Annual Meeting of the Association for Computational Linguistics (Volume 3: System Demonstrations)},
  pages={27--35},
  year={2026}
}

@inproceedings{saeidi2026fama,
  title={FAMA: Failure-Aware Meta-Agentic Framework for Open-Source LLMs in Interactive Tool Use Environments},
  author={Saeidi, Amir and Mishra, Venkatesh and Mukhopadhyay, Souradeep and Liu, Gaowen and Payani, Ali and Srinivasa, Jayanth and Baral, Chitta},
  booktitle={Findings of the Association for Computational Linguistics: ACL 2026},
  pages={34346--34367},
  year={2026}
}

@inproceedings{yu2025tablecritic,
  title={Table-critic: A multi-agent framework for collaborative criticism and refinement in table reasoning},
  author={Yu, Peiying and Chen, Guoxin and Wang, Jingjing},
  booktitle={Proceedings of the 63rd Annual Meeting of the Association for Computational Linguistics (Volume 1: Long Papers)},
  pages={17432--17451},
  year={2025}
}

@inproceedings{huang2025resilience,
  title = {On the Resilience of {LLM}-Based Multi-Agent Collaboration with Faulty Agents},
  author = {Huang, Jen-Tse and Zhou, Jiaxu and Jin, Tailin and Zhou, Xuhui and Chen, Zixi and Wang, Wenxuan and Yuan, Youliang and Lyu, Michael and Sap, Maarten},
  booktitle = {Proceedings of the 42nd International Conference on Machine Learning},
  series = {Proceedings of Machine Learning Research},
  volume = {267},
  pages = {26202--26226},
  year = {2025},
  publisher = {PMLR},
  url = {https://proceedings.mlr.press/v267/huang25ay.html}
}

@techreport{fourney2024magenticone,
  title={Magentic-one: A generalist multi-agent system for solving complex tasks},
  author={Adam Fourney and Gagan Bansal and Hussein Mozannar and Cheng Tan and Eduardo Salinas and Erkang (Eric) Zhu and Friederike Niedtner and Grace Proebsting and Griffin Bassman and Jack Gerrits and Jacob Alber and Peter Chang and Ricky Loynd and Robert West and Victor Dibia and Ahmed Awadallah and Ece Kamar and Rafah Hosn and Saleema Amershi},
  year={2024},
  url = {https://www.microsoft.com/en-us/research/publication/magentic-one-a-generalist-multi-agent-system-for-solving-complex-tasks/},
  institution = {Microsoft Research},
  number = {MSR-TR-2024-47}
}

@inproceedings{chen2026mage,
    title = "Beyond Semantic Organization: Memory as Execution State Management for Long-Horizon Agents",
    author = "Chen, Yaoqi  and
      Lai, Haibin  and
      Feng, Yuru  and
      Han, Chuyu  and
      Zhang, Qianxi  and
      Lu, Baotong  and
      Li, Menghao  and
      Wang, Xinjiang  and
      Jin, Zewen  and
      Wu, Hao  and
      Li, Cheng  and
      Chen, Qi",
    editor = "Lee, Hung-Yi  and
      Dev, Sunipa  and
      Li, Jessy  and
      Elliott, Desmond",
    booktitle = "Proceedings of the 2026 Conference on Empirical Methods in Natural Language Processing",
    month = oct,
    year = "2026",
    address = "Budapest, Hungary",
    publisher = "Association for Computational Linguistics",
    url = "https://aclanthology.org/2026.emnlp-main.828/",
    doi = "10.18653/2026.emnlp-main.828",
    pages = "19255--19272",
    ISBN = "979-8-89176-459-0"
}

@article{bai2026patchoptic,
  title={PatchOptic for Shared-State LLM Workflows with Projected Views and Verified Structured Updates},
  author={Bai, Zhaoyu and Cai, Jiaqi},
  journal={arXiv preprint arXiv:2607.05483},
  year={2026}
}

@misc{a2aproject2026specification,
  author = {Surapaneni, Rao and Jha, Miku and Vakoc, Michael and Segal, Todd},
  title = {Announcing the Agent2Agent Protocol (A2A)},
  year = {2025},
  month = apr,
  howpublished = {Google Developers Blog},
  url = {https://developers.googleblog.com/en/a2a-a-new-era-of-agent-interoperability/}
}

@inproceedings{du2026efficientcommunication,
  title={Learning efficient and interpretable multi-agent communication},
  author={Du, Wei and Wu, Benyu and Sun, Yuqing and Guo, Wei and Du, Yuntao and Yan, Zhongmin and Yu, Guoxian and Cui, Lizhen},
  booktitle={International Conference on Learning Representations},
  volume={2026},
  pages={29421--29440},
  year={2026}
}

@inproceedings{pei2026symbolic,
  title = {When {LLM}s Develop Languages: Symbolic Communication for Efficient Multi-Agent Reasoning},
  author = {Pei, Zhengqi and Huang, Qingming and Wang, Shuhui},
  booktitle = {Proceedings of the 43rd International Conference on Machine Learning},
  series = {Proceedings of Machine Learning Research},
  volume = {306},
  pages = {97643--97678},
  year = {2026},
  publisher = {PMLR},
  url = {https://proceedings.mlr.press/v306/pei26a.html}
}

@misc{DeepseekaiDshsuperagentprototypeMore,
  title = {Deepseek-Ai/Dsh-Superagent-Prototype: Towards a More Autonomous Agent System},
  shorttitle = {DeepSeek AI DSH Superagent Prototype},
  author = {{DeepSeek AI}},
  year = {2026},
  url = {https://github.com/deepseek-ai/dsh-superagent-prototype},
  langid = {english}
}

@article{hill2025plans,
  title={Communicating Plans, Not Percepts: Scalable Multi-Agent Coordination with Embodied World Models},
  author={Hill, Brennen A and Wei, Mant Koh En and Jishnuanandh, Thangavel},
  journal={arXiv preprint arXiv:2508.02912},
  year={2025}
}

@inproceedings{pham2023ciphers,
  title={Let models speak ciphers: Multiagent debate through embeddings},
  author={Pham, Chau and Liu, Boyi and Yang, Yingxiang and Chen, Zhengyu and Liu, Tianyi and Yuan, Jianbo and Plummer, Bryan and Wang, Zhaoran and Yang, Hongxia},
  booktitle={International Conference on Learning Representations},
  volume={2024},
  pages={51899--51928},
  year={2024}
}

@inproceedings{heLearningEvolveSelfImproving2026,
  title = {Learning to Evolve: A Self-Improving Framework for Multi-Agent Systems via Textual Parameter Graph Optimization},
  shorttitle = {Learning to Evolve},
  author = {He, Shan and Wang, Runze and Du, Zhuoyun and Bai, Huiyu and Cao, Zouying and Cheng, Yu and Zheng, Bo},
  year = 2026,
  langid = {english},
  booktitle = {Findings of the Association for Computational Linguistics: ACL 2026},
  url = {https://aclanthology.org/2026.findings-acl.1534/},
  pages = {30719--30732},
  doi = {10.18653/v1/2026.findings-acl.1534}
}

@misc{iacobRedQueenGodel2026a,
  title = {The Red Queen G\"odel Machine: {{Co}}-Evolving Agents and Their Evaluators},
  shorttitle = {The Red Queen G\"odel Machine},
  author = {Iacob, Alex and Jovanovi{\'c}, Andrej and Shen, William F. and Burkhardt, Daniel and Kurmanji, Meghdad and Tastan, Nurbek and Sani, Lorenzo and Venanzi, Niccol{\`o} Alberto Elia and Nie, Jiayi and Odonnat, Ambroise and Cao, Zeyu and Marino, Bill and Qiu, Xinchi and Antonova, Rika and Lane, Nicholas D.},
  year = 2026,
  month = oct,
  number = {arXiv:2606.26294},
  eprint = {2606.26294},
  primaryclass = {cs.LG},
  archiveprefix = {arXiv},
  langid = {english}
}

@inproceedings{ramesh2025activations,
  title = {Communicating Activations Between Language Model Agents},
  author = {Ramesh, Vignav and Li, Kenneth},
  booktitle = {Proceedings of the 42nd International Conference on Machine Learning},
  series = {Proceedings of Machine Learning Research},
  volume = {267},
  pages = {51094--51116},
  year = {2025},
  publisher = {PMLR},
  url = {https://proceedings.mlr.press/v267/ramesh25a.html}
}

@inproceedings{du2025latentcommunication,
  title={Enabling agents to communicate entirely in latent space},
  author={Du, Zhuoyun and Wang, Runze and Bai, Huiyu and Cao, Zouying and Zhu, Xiaoyong and Cheng, Yu and Zheng, Bo and Chen, Wei and Ying, Haochao},
  booktitle={Proceedings of the 64th Annual Meeting of the Association for Computational Linguistics (Volume 1: Long Papers)},
  pages={27106--27129},
  year={2026}
}

@article{zheng2025thoughtcommunication,
  title={Thought communication in multiagent collaboration},
  author={Zheng, Yujia and Zhao, Zhuokai and Li, Zijian and Xie, Yaqi and Gao, Mingze and Zhang, Lizhu and Zhang, Kun},
  journal={Advances in Neural Information Processing Systems},
  volume={38},
  pages={123389--123418},
  year={2025},
  doi = {10.52202/085713-4113},
  url = {https://proceedings.neurips.cc/paper_files/paper/2025/hash/b2b502c3629beadda06311386d2c6f73-Abstract-Conference.html}
}

@article{feinashley2025mixture,
  title={Mixture of thoughts: Learning to aggregate what experts think, not just what they say},
  author={Fein-Ashley, Jacob and Parikh, Dhruv and Kannan, Rajgopal and Prasanna, Viktor},
  journal={arXiv preprint arXiv:2509.21164},
  year={2025}
}

@inproceedings{fu2026cachetocache,
  title={Cache-to-cache: Direct semantic communication between large language models},
  author={Fu, Tianyu and Min, Zihan and Zhang, Hanling and Yan, Jichao and Dai, Guohao and Ouyang, Wanli and Wang, Yu},
  booktitle={International Conference on Learning Representations},
  volume={2026},
  pages={43130--43158},
  year={2026}
}

@inproceedings{kriuk2025qkvcomm,
  title={Q-kvcomm: Efficient multi-agent communication via adaptive kv cache compression},
  author={Kriuk, Boris and Ng, Logic},
  booktitle={2026 Second International Conference on Multi-Agent Systems for Collaborative Intelligence (ICMSCI)},
  pages={15--21},
  year={2026},
  organization={IEEE}
}

@inproceedings{zou2025latent,
  title = {Latent Collaboration in Multi-Agent Systems},
  author = {Zou, Jiaru and Qiu, Ruizhong and Li, Gaotang and Yang, Xiyuan and Tieu, Katherine and Lu, Pan and Shen, Ke and Tong, Hanghang and Choi, Yejin and He, Jingrui and Zou, James and Wang, Mengdi and Yang, Ling},
  booktitle = {Proceedings of the 43rd International Conference on Machine Learning},
  series = {Proceedings of Machine Learning Research},
  volume = {306},
  pages = {168813--168847},
  year = {2026},
  publisher = {PMLR},
  url = {https://proceedings.mlr.press/v306/zou26k.html}
}

@inproceedings{jin2026primitives,
  title = {Agent Primitives: Reusable Latent Building Blocks for Multi-Agent Systems},
  author = {Jin, Haibo and Kuang, Peng and Yu, Ye and Yuan, Xiaopeng and Wang, Haohan},
  booktitle = {Proceedings of the 43rd International Conference on Machine Learning},
  series = {Proceedings of Machine Learning Research},
  volume = {306},
  pages = {53883--53901},
  year = {2026},
  publisher = {PMLR},
  url = {https://proceedings.mlr.press/v306/jin26c.html}
}

@article{eo2025debateonly,
  title={Debate only when necessary: Adaptive multiagent collaboration for efficient llm reasoning},
  author={Eo, Sugyeong and Moon, Hyeonseok and Zi, Evelyn Hayoon and Park, Chanjun and Lim, Heuiseok},
  journal={arXiv preprint arXiv:2504.05047},
  year={2025}
}

@article{hu2025stability,
  title={Multi-agent debate for llm judges with adaptive stability detection},
  author={Hu, Tianyu and Tan, Zhen and Wang, Song and Qu, Huaizhi and Chen, Tianlong},
  journal={Advances in Neural Information Processing Systems},
  volume={38},
  pages={46504--46540},
  year={2025},
  doi = {10.52202/085713-1548},
  url = {https://proceedings.neurips.cc/paper_files/paper/2025/hash/42475c537936b2394b5015e871765056-Abstract-Conference.html}
}

@InProceedings{du2025protocolbench,
  title = 	 {{P}rotocol{B}ench: Which {LLM} {M}ulti{A}gent Protocol to Choose?},
  author =       {Du, Hongyi and Su, Jiaqi and Li, Jisen and Ding, Lijie and Yang, Yingxuan and Han, Peixuan and Tang, Xiangru and Zhu, Kunlun and You, Jiaxuan},
  booktitle = 	 {Proceedings of the 43rd International Conference on Machine Learning},
  pages = 	 {26649--26695},
  year = 	 {2026},
  editor = 	 {Zhang, Tong and Dudik, Miroslav and Jaggi, Martin and Agarwal, Alekh and Li, Sharon and Schuurmans, Dale and Zhu, Jerry and Berkenkamp, Felix and Dong, Hanze and Bietti, Alberto},
  volume = 	 {306},
  series = 	 {Proceedings of Machine Learning Research},
  month = 	 {06--11 Jul},
  publisher =    {PMLR},
  url = 	 {https://proceedings.mlr.press/v306/du26l.html}
}

@article{lungnodule2025,
  title={Lungnoduleagent: A collaborative multi-agent system for precision diagnosis of lung nodules},
  author={Yang, Cheng and Jin, Hui and Yu, Xinlei and Wang, Zhipeng and Liu, Yaoqun and Fan, Fenglei and Lei, Dajiang and Jia, Gangyong and Wang, Changmiao and Ge, Ruiquan},
  journal={Proceedings of the AAAI Conference on Artificial Intelligence},
  volume={40},
  number={35},
  pages={29793--29801},
  year={2026}
}

@article{medla2026,
  title={Medla: A logic-driven multi-agent framework for complex medical reasoning with large language models},
  author={Ma, Siqi and Huang, Jiajie and Zhang, Fan and Wu, Jinlin and Shen, Yue and Fan, Guohui and Zhang, Zhu and Zang, Zelin},
  journal={Proceedings of the AAAI Conference on Artificial Intelligence},
  volume={40},
  number={2},
  pages={845--853},
  year={2026}
}

@article{mamamemeia2025,
  title={Mama-memeia! multi-aspect multi-agent collaboration for depressive symptoms identification in memes},
  author={Agarwal, Siddhant and Dhuler, Adya and Ruhnke, Polly and Speisman, Melvin and Akhtar, Md Shad and Yadav, Shweta},
  journal={Proceedings of the AAAI Conference on Artificial Intelligence},
  volume={40},
  number={36},
  pages={29986--29994},
  year={2026},
  url = {https://ojs.aaai.org/index.php/AAAI/article/view/40246}
}

@inproceedings{mmedagent2025,
  title={Mmedagent-rl: Optimizing multi-agent collaboration for multimodal medical reasoning},
  author={Xia, Peng and Wang, Jinglu and Peng, Yibo and Zeng, Kaide and Dong, Zihan and Wu, Xian and Tang, Xiangru and Zhu, Hongtu and Li, Yun and Zhang, Linjun and others},
  booktitle={International Conference on Learning Representations},
  volume={2026},
  pages={81513--81546},
  year={2026},
  url = {https://proceedings.iclr.cc/paper_files/paper/2026/hash/83e25d16305255ae61e2cfb34639e177-Abstract-Conference.html}
}

@inproceedings{macamp2026,
  title = {MAC-AMP: A Closed-Loop Multi-Agent Collaboration System for Multi-Objective Antimicrobial Peptide Design},
  author = {Zhou, Gen and Janarthanan, Sugitha and Chen, Lianghong and Hu, Pingzhao},
  booktitle = {International Conference on Learning Representations},
  year = {2026},
  url = {https://openreview.net/pdf?id=iW1zfncsbc}
}

@inproceedings{hetmedagent2026,
  title = {Why Specialist Models Still Matter: A Heterogeneous Multi-Agent Paradigm for Medical Artificial Intelligence},
  author = {Wang, Yanan and Hu, Shuaicong and Liu, Jian and Zhou, Guohui and Wang, Aiguo and Yang, Cuiwei},
  booktitle = {Proceedings of the 43rd International Conference on Machine Learning},
  series = {Proceedings of Machine Learning Research},
  volume = {306},
  pages = {126826--126853},
  year = {2026},
  publisher = {PMLR},
  url = {https://proceedings.mlr.press/v306/wang26cb.html}
}

@inproceedings{whattowhy2025,
  title={From what to why: A multi-agent system for evidence-based chemical reaction condition reasoning},
  author={Yang, Cheng and Lu, Jiaxuan and Wan, Haiyuan and Yu, Junchi and Qin, Feiwei},
  booktitle={International Conference on Learning Representations},
  volume={2026},
  pages={27849--27873},
  year={2026}
}

@inproceedings{hachimi2026,
  title={HACHIMI: Scalable and Controllable Student Persona Generation via Orchestrated Agents},
  author={Jiang, Yilin and Tan, Fei and Yin, Xuanyu and Jing, Leng and Zhou, Aimin},
  booktitle={Findings of the Association for Computational Linguistics: ACL 2026},
  pages={21461--21506},
  year={2026},
  url = {https://aclanthology.org/2026.findings-acl.1080/}
}

@inproceedings{eduvisagent2025,
  title={From eduvisbench to eduvisagent: A benchmark and multi-agent framework for reasoning-driven pedagogical visualization},
  author={Ji, Haonian and Qiu, Shi and Xin, Siyang and Han, Siwei and Chen, Zhaorun and Zhang, Dake and Wang, Hongyi and Yao, Huaxiu},
  booktitle={International Conference on Learning Representations},
  volume={2026},
  pages={62341--62369},
  year={2026}
}

@inproceedings{edumirror2026,
  title = {{E}du{M}irror: Modeling Educational Social Dynamics with Value-driven Multi-agent Simulation},
  author = {Lin, Jingzhe and Yu, Hengbin and Zeng, Yongdan and Zhong, Fangwei},
  booktitle = {Proceedings of the 43rd International Conference on Machine Learning},
  series = {Proceedings of Machine Learning Research},
  volume = {306},
  pages = {75105--75160},
  year = {2026},
  publisher = {PMLR},
  url = {https://proceedings.mlr.press/v306/lin26aq.html}
}

@inproceedings{autoreproduce2025,
  title={Autoreproduce: Automatic ai experiment reproduction with paper lineage},
  author={Zhao, Xuanle and Sang, Zilin and Li, Yuxuan and Shi, Qi and Zhao, Weilun and Wang, Shuo and Zhang, Duzhen and Han, Xu and Liu, Zhiyuan and Sun, Maosong},
  booktitle={Proceedings of the 64th Annual Meeting of the Association for Computational Linguistics (Volume 1: Long Papers)},
  pages={21920--21942},
  year={2026},
  url = {https://aclanthology.org/2026.acl-long.1001/}
}

@inproceedings{roadmapper2026,
  title={RoadMapper: A Multi-Agent System for Roadmap Generation of Solving Complex Research Problems},
  author={Liu, Jiacheng and Tang, Zichen and Yang, Zhongjun and Hu, Xinyi and Lin, Xueyuan and Jia, Linwei and Bai, Ruofei and Li, Rongjin and Peng, Shiyao and Gao, Haocheng and others},
  booktitle={Findings of the Association for Computational Linguistics: ACL 2026},
  pages={7653--7676},
  year={2026},
  url = {https://aclanthology.org/2026.findings-acl.378/}
}

@inproceedings{researchtown2024,
  title = {{ResearchTown}: Simulator of Human Research Community},
  author = {Yu, Haofei and Hong, Zhaochen and Cheng, Zirui and Zhu, Kunlun and Xuan, Keyang and Yao, Jinwei and Feng, Tao and You, Jiaxuan},
  booktitle = {Proceedings of the 42nd International Conference on Machine Learning},
  series = {Proceedings of Machine Learning Research},
  volume = {267},
  pages = {73051--73096},
  year = {2025},
  publisher = {PMLR},
  url = {https://proceedings.mlr.press/v267/yu25i.html}
}

@inproceedings{ai4science2026,
  title = {AI-for-Science Low-code Platform with Bayesian Adversarial Multi-Agent Framework},
  author = {Zeng, Zihang and Zhang, Jiaquan and Li, Pengze and Qi, Yuan and Chen, Xi},
  booktitle = {International Conference on Learning Representations},
  year = {2026},
  url = {https://openreview.net/pdf?id=Cug26Y0RlT}
}

@article{finrpt2025,
  title={Finrpt: Dataset, evaluation system and llm-based multi-agent framework for equity research report generation},
  author={Jin, Song and Li, Shuqi and Zhang, Shukun and Yan, Rui},
  journal={Proceedings of the AAAI Conference on Artificial Intelligence},
  volume={40},
  number={1},
  pages={507--515},
  year={2026},
  url = {https://ojs.aaai.org/index.php/AAAI/article/view/37014}
}

@article{parallel2025,
  title={Parallelism Meets Adaptiveness: Scalable Documents Understanding in Multi-Agent LLM Systems},
  author={Xia, Chengxuan and Wu, Qianye and Tian, Sixuan and Hao, Yilun},
  journal={arXiv preprint arXiv:2507.17061},
  year={2025},
  note = {Accepted at AAAI 2026 Workshop on Multi-Agent Path Finding (WoMAPF)},
  url = {https://openreview.net/forum?id=363T05eYLh}
}

@article{thucy2025,
  title={Thucy: An LLM-based Multi-Agent System for Claim Verification across Relational Databases},
  author={Theologitis, Michael and Suciu, Dan},
  journal={arXiv preprint arXiv:2512.03278},
  year={2025},
  note = {Accepted at AAAI 2026 Workshop on LLM-Based Multi-Agent Systems (LaMAS)},
  url = {https://openreview.net/forum?id=d6Cyd8fzBj}
}

@inproceedings{mata2026,
  title={MATA: Multi-Agent Framework for Reliable and Flexible Table Question Answering},
  author={Hyeon, Sieun and Oh, Jusang and Cho, Sunghwan Steve and Do, Jaeyoung},
  booktitle={Findings of the Association for Computational Linguistics: ACL 2026},
  pages={33436--33476},
  year={2026}
}

@inproceedings{spreadsheet2026,
  title={Towards Robust Real-World Spreadsheet Understanding with Multi-Agent Multi-Format Reasoning},
  author={Ren, Houxing and Zhan, Mingjie and Lu, Zimu and Wang, Ke and Yang, Yunqiao and Hou, Haotian and Li, Hongsheng},
  booktitle={Proceedings of the 64th Annual Meeting of the Association for Computational Linguistics (Volume 1: Long Papers)},
  pages={1906--1933},
  year={2026}
}

@inproceedings{uisdigger2026,
 author = {Liu, Chang and Kuang, Chuqiao and Zhuang, Tianyi and Cheng, Yuxin and Zhou, Huichi and Li, Xiaoguang and Shang, Lifeng},
 booktitle = {International Conference on Learning Representations},
 editor = {C. Vondrick and B. Hariharan and C. Raffel and L. Pinto and D. Yang and A. Faust},
 pages = {40661--40681},
 title = {UIS-Digger: Towards Comprehensive Research Agent Systems for Real-world Unindexed Information Seeking},
 url = {https://proceedings.iclr.cc/paper_files/paper/2026/file/440a34859a9ba4cc59d415aa435f5568-Paper-Conference.pdf},
 volume = {2026},
 year = {2026}
}

@inproceedings{docagent2025,
  title={DocAgent: A multi-agent system for automated code documentation generation},
  author={Yang, Dayu and Simoulin, Antoine and Qian, Xin and Liu, Xiaoyi and Cao, Yuwei and Teng, Zhaopu and Yang, Grey},
  booktitle={Proceedings of the 63rd Annual Meeting of the Association for Computational Linguistics (Volume 3: System Demonstrations)},
  pages={460--471},
  year={2025}
}

@article{shadows2025,
  title={Shadows in the Code: Exploring the Risks and Defenses of LLM-based Multi-Agent Software Development Systems},
  author={Wang, Xiaoqing and Huang, Keman and Liang, Bin and Li, Hongyu and Du, Xiaoyong},
  journal={Proceedings of the AAAI Conference on Artificial Intelligence},
  volume={40},
  number={44},
  pages={37970--37978},
  year={2026}
}

@article{ecoagent2025,
  title={EcoAgent: An efficient device-cloud collaborative multi-agent framework for mobile automation},
  author={Yi, Biao and Hu, Xueyu and Chen, Yurun and Zhang, Shengyu and Yang, Hongxia and Wu, Fan},
  journal={Proceedings of the AAAI Conference on Artificial Intelligence},
  volume={40},
  number={35},
  pages={29838--29846},
  year={2026}
}

@inproceedings{jurisma2026,
  title={From query to counsel: Structured reasoning with a multi-agent framework and dataset for legal consultation},
  author={Lu, Mingfei and Zhang, Yi and Wu, Mengjia and Feng, Yue},
  booktitle={Proceedings of the 64th Annual Meeting of the Association for Computational Linguistics (Volume 1: Long Papers)},
  pages={17064--17078},
  year={2026},
  doi={10.18653/v1/2026.acl-long.776},
  url={https://aclanthology.org/2026.acl-long.776/}
}

@inproceedings{argus2025,
  title={Goal-aware identification and rectification of misinformation in multi-agent systems},
  author={Li, Zherui and Mi, Yan and Zhou, Zhenhong and Jiang, Houcheng and Zhang, Guibin and Wang, Kun and Fang, Junfeng},
  booktitle={International Conference on Learning Representations},
  volume={2026},
  pages={24661--24687},
  year={2026}
}

@inproceedings{zhang2024,
  title   = {Building Cooperative Embodied Agents Modularly with Large Language Models},
  author  = {Zhang, Hongxin and Du, Weihua and Shan, Jiaming and Zhou, Qinhong and Du, Yilun and Tenenbaum, Joshua B. and Shu, Tianmin and Gan, Chuang},
  year    = {2024},
  url     = {https://proceedings.iclr.cc/paper_files/paper/2024/hash/54b8b4e0b4ba4aad112e84f32e3b5dbb-Abstract-Conference.html},
  eprint  = {2307.02485},
  archivePrefix = {arXiv},
  pages = {19373--19401},
  booktitle = {The Twelfth International Conference on Learning Representations (ICLR)}
}

@inproceedings{han2025a,
  title = {LEGOMem: Modular Procedural Memory for Multi-agent LLM Systems for Workflow Automation},
  author = {Han, Dongge and Couturier, Camille and Diaz, Daniel Madrigal and Zhang, Xuchao and R{\"u}hle, Victor and Rajmohan, Saravan},
  booktitle = {Proceedings of the 25th International Conference on Autonomous Agents and Multiagent Systems},
  year = {2026},
  doi = {10.65109/VLUA1303},
  url = {https://doi.org/10.65109/VLUA1303}
}

@inproceedings{zhang2025,
  title   = {G-Memory: Tracing Hierarchical Memory for Multi-Agent Systems},
  author  = {Zhang, Guibin and Fu, Muxin and Wang, Kun and Wan, Frank and Yu, Miao and Yan, Shuicheng},
  year    = {2025},
  url     = {https://proceedings.neurips.cc/paper_files/paper/2025/hash/136a45cd9b841bf785625709a19c6508-Abstract-Conference.html},
  doi     = {10.52202/085713-0439},
  booktitle = {Advances in Neural Information Processing Systems},
  volume = {38},
  pages = {12988--13018}
}

@article{kim2026,
  title   = {Multi-Agent Transactive Memory},
  author  = {Kim, To Eun and He, Xuhong and Jain, Dishank and Agrawal, Ambuj and Arabzadeh, Negar and Diaz, Fernando},
  journal = {arXiv preprint arXiv:2606.19911},
  year    = {2026},
  doi     = {10.48550/arXiv.2606.19911},
  url     = {https://openreview.net/forum?id=MGdf0CuwuR},
  note = {Presented at the COLM 2026 LLA Workshop}
}

@inproceedings{park2023,
  title     = {Generative Agents: Interactive Simulacra of Human Behavior},
  author    = {Park, Joon Sung and O'Brien, Joseph C. and Cai, Carrie J. and Morris, Meredith Ringel and Liang, Percy and Bernstein, Michael S.},
  booktitle = {Proceedings of the 36th Annual ACM Symposium on User Interface Software and Technology (UIST)},
  year      = {2023},
  doi       = {10.1145/3586183.3606763},
  url       = {https://doi.org/10.1145/3586183.3606763}
}

@article{du2026multievo,
  title   = {MultiEvoSkill: Structure-Aware Multi-Agent Skill Evolution for Generalizable Skill Artifacts},
  author  = {Du, Kounianhua and Liu, Jianxing and Shan, Ruoshui and Zhang, Yucheng and Li, Ke and Sun, Xing and Zhang, Weinan},
  journal = {arXiv preprint arXiv:2610.34260},
  year    = {2026},
  doi     = {10.48550/arXiv.2610.34260},
  url     = {https://arxiv.org/abs/2610.34260}
}

@article{zeng2026sigma,
  title   = {SIGMA: Skill-Incidence Graphs for Compositional Multi-Agent Design},
  author  = {Zeng, Kun and Huo, Yu and Zhang, Siyu and Zhuo, Yuecheng and Lu, Yuquan and Liu, Haoyue and Chen, Siyue and Tang, Xiaoying},
  journal = {Proceedings of the 2026 Conference on Empirical Methods in Natural Language Processing (EMNLP)},
  year    = {2026},
  doi     = {10.48550/arXiv.2606.19758},
  url     = {https://arxiv.org/abs/2606.19758}
}

@inproceedings{wang2026skillorchestra,
  title     = {SkillOrchestra: Learning to Route Agents via Skill Transfer},
  author    = {Wang, Jiayu and Ming, Yifei and Ke, Zixuan and Joty, Shafiq and Albarghouthi, Aws and Sala, Frederic},
  booktitle = {Advances in Neural Information Processing Systems (NeurIPS)},
  year      = {2026},
  doi       = {10.48550/arXiv.2602.19672},
  url       = {https://neurips.cc/virtual/2026/poster/155493}
}

@article{microsoft2024magentic,
  title={Magentic-One: A Generalist Multi-Agent System for Solving Complex Tasks},
  author={{Microsoft Research}},
  journal={arXiv preprint arXiv:2411.04468},
  year={2024},
  url={https://arxiv.org/abs/2411.04468}
}

@article{pan2026skillmas,
  title   = {SkillMAS: Skill Co-Evolution with LLM-based Multi-Agent System},
  author  = {Pan, Shuai and Liu, Yixiang and Gao, Jiaye and Gao, Te and Liu, Weiwen and Lin, Jianghao and Fu, Zhihui and Wang, Jun and Zhang, Weinan and Yu, Yong},
  journal = {arXiv preprint arXiv:2605.09341},
  year    = {2026},
  doi     = {10.48550/arXiv.2605.09341},
  url     = {https://arxiv.org/abs/2605.09341}
}

@article{zhu2026skillmem,
  title   = {SkillMem: Compact External Skill Memory for Latent Multi-Agent Reasoning},
  author  = {Zhu, Yuxuan and Amiri, Mohammad Mohammadi and Chen, Pin-Yu and Murugesan, Keerthiram},
  journal = {arXiv preprint arXiv:2610.37935},
  year    = {2026},
  doi     = {10.48550/arXiv.2610.37935},
  url     = {https://arxiv.org/abs/2610.37935}
}

@inproceedings{stark,
  author = {Dong, Juncheng and Yang, Yang and Liu, Tao and Wang, Yang and Qi, Feng and Tarokh, Vahid and Rangadurai, Kaushik and Yang, Shuang},
  title = {{STARK: Strategic Team of Agents for Refining Kernels}},
  year = {2026},
  url = {https://proceedings.iclr.cc/paper_files/paper/2026/hash/229608737599da1f292d4cf5a18c99f0-Abstract-Conference.html},
  booktitle = {The Fourteenth International Conference on Learning Representations},
  pages = {20416--20438}
}

@misc{captain,
  author = {Song, L and Liu, J and Zhang, J and others},
  title = {{Adaptive In-conversation Team Building for Language Model Agents}},
  year = {2024},
  note = {arXiv:2405.19425v3, revised 2025},
  url = {https://arxiv.org/abs/2405.19425v3}
}

@misc{luo2026skimix,
  author       = {Luo, Jia},
  title        = {{SKIMIX: Multi-Agent Harness-Time Scaling with Skill Mixture for Dynamic Harness Engineering}},
  year         = {2026},
  eprint       = {2607.27994},
  archivePrefix = {arXiv},
  primaryClass = {cs.AI},
  doi          = {10.48550/arXiv.2607.27994},
  url          = {https://arxiv.org/abs/2607.27994}
}

@article{chen2026macbench,
  title   = {{MAC-Bench}: Benchmarking Multi-Agent Collaboration via Interconnected Tasks},
  author  = {Chen, Zerui and Zhang, Qinggang and Liu, Qichuan and Xiang, Zhishang and Wei, Zhimin and Tang, Yunbo and Li, Zhuo and Su, Jinsong and Zhang, Zhihong},
  journal = {arXiv preprint arXiv:2611.01728},
  year    = {2026},
  url     = {https://arxiv.org/abs/2611.01728}
}

@article{li2026opendgo,
  title   = {{OpenDGO}: Benchmarking Multi-Agent Organizations Across Diverse Application Domains},
  author  = {Li, Xunkai and Zhang, Miao and Chen, Zekai and Chen, Xuaner and Liu, Yu and Qian, Rui and Wu, Xun and Qin, Hongchao and Li, Rong-Hua},
  journal = {arXiv preprint arXiv:2610.17143},
  year    = {2026},
  url     = {https://arxiv.org/abs/2610.17143}
}

@article{ke2026evoharnessbench,
  title   = {{EvoHarnessBench}: Can Your Agents Keep Pace with an Evolving Harness?},
  author  = {Ke, Zixuan and Patil, Vaidehi and Shi, Haizhou and Li, Yang and Liu, Ye and Shekkizhar, Sarath and Koul, Anurag and Wang, Jiayu and Nguyen, Xuan Phi and Yavuz, Semih and Bansal, Mohit and Joty, Shafiq},
  journal = {arXiv preprint arXiv:2609.04280},
  year    = {2026},
  url     = {https://arxiv.org/abs/2609.04280}
}

@inproceedings{gao2026evoagentbench,
  title     = {{EvoAgentBench}: Benchmarking Agent Self-Evolution via Ability Transfer},
  author    = {Gao, Xingze and Hu, Chuanrui and Chen, Hongda and Yao, Pengfei and Wang, Zhao and Bai, Yi and Wu, Zhengwei and Han, Yunyun and Cong, Xiaofeng and Gui, Jie and Deng, Yafeng and Li, Teng},
  booktitle = {Findings of the Association for Computational Linguistics: EMNLP 2026},
  pages     = {50387--50402},
  publisher = {Association for Computational Linguistics},
  year      = {2026},
  doi       = {10.18653/2026.findings-emnlp.2344},
  url       = {https://aclanthology.org/2026.findings-emnlp.2344/}
}

@article{lyu2026coagent,
  title   = {CoAgent: Concurrency Control for Multi-Agent Systems},
  author  = {Lyu, Hongtao and Zhang, Dingyan and Wu, Mingyu and Wei, Xingda and Chen, Haibo},
  journal = {arXiv preprint arXiv:2606.15376},
  year    = {2026}
}

@article{khan2026b,
  title   = {Verified Detection and Prevention of Concurrency Anomalies in Multi-Agent Large Language Model Systems},
  author  = {Khan, Sajjad},
  journal = {arXiv preprint arXiv:2606.17182},
  year    = {2026}
}

@misc{kumar2026,
  title        = {Multiplayer AI Fails Because You Treat It Like a Prompt Problem},
  author       = {Kumar, Nilesh},
  howpublished = {Colrows Blog},
  year         = {2026},
  month        = sep,
  url          = {https://colrows.com/blogs/multiplayer-ai-coordination-problem/}
}

@inproceedings{abdelnabi2024negotiation,
  title     = {Cooperation, Competition, and Maliciousness: LLM-Stakeholders Interactive Negotiation},
  author    = {Abdelnabi, Sahar and Gomaa, Amr and Sivaprasad, Sarath and Sch{\"o}nherr, Lea and Fritz, Mario},
  booktitle = {Advances in Neural Information Processing Systems (NeurIPS)},
  volume    = {37},
  pages     = {83548--83599},
  year      = {2024}
}

@article{dong2025consensus,
  title   = {From Consensus Theory to LLM Agents: Practical Consensus-Building for Multi-Issue Negotiation},
  author  = {Dong, Yihan and Ito, Takayuki},
  journal = {Expert Systems with Applications},
  volume  = {322},
  pages   = {132250},
  doi     = {10.1016/j.eswa.2026.132250},
  year    = {2026}
}

@inproceedings{liu2026promediate,
  title     = {ProMediate: A Simulation Testbed for Evaluating Proactive Mediation in Multi-Party Negotiation},
  author    = {Liu, Ziyi and Sarrafzadeh, Bahareh and Zhou, Pei and Yang, Longqi and Zhao, Jieyu and Sharma, Ashish},
  booktitle = {Findings of the Association for Computational Linguistics: ACL 2026},
  pages     = {29570--29598},
  doi       = {10.18653/v1/2026.findings-acl.1479},
  year      = {2026}
}

@inproceedings{drama,
  author = {Zhao, Xinkui and Zhang, Yifan and Liu, Sai and Wang, Naibo and Cheng, Guanjie and Xu, Yueshen and Liu, Chang and Deng, Shuiguang and Yin, Jianwei},
  title = {{DRAMA: Next-Gen Dynamic Orchestration for Resilient Multi-Agent Ecosystems in Flux}},
  year = {2026},
  url = {https://openaccess.thecvf.com/content/CVPR2026/html/Zhao_DRAMA_Next-Gen_Dynamic_Orchestration_for_Resilient_Multi-Agent_Ecosystems_in_Flux_CVPR_2026_paper.html},
  booktitle = {Proceedings of the IEEE/CVF Conference on Computer Vision and Pattern Recognition},
  pages = {1020--1030}
}

@misc{tooltoagent,
  author = {Lumer, Elias and Nizar, Faheem and Gulati, Anmol and Basavaraju, Pradeep Honaganahalli and Subbiah, Vamse Kumar},
  title = {{Tool-to-Agent Retrieval: Bridging Tools and Agents for Scalable LLM Multi-Agent Systems}},
  year = {2025},
  note = {arXiv:2511.01854v2},
  url = {https://arxiv.org/abs/2511.01854v2}
}

@misc{unoorchestra,
  author = {Cui, Zhiqing and Xie, Haotong and Yuan, Jiahao and Yang, Cheng and Wang, Hanqing and Wu, Yuxin and Wu, Yifan and Zhong, Siru and Yu, Tao and Guo, Yifu and Zhang, Siyu and Yu, Xinlei and Ren, Qibing and Naseem, Usman},
  title = {{Uno-Orchestra: Parsimonious Agent Routing via Selective Delegation}},
  year = {2026},
  note = {arXiv:2605.05007v1},
  url = {https://arxiv.org/abs/2605.05007v1}
}

@misc{capabilityretrieval2026,
  author = {Chen, Tingwei and Shi, Yunxiao and Chu, Zhengdong and Wen, Qingsong and Xu, Min},
  title = {{Adapting Embedding Models for Agent Capability Retrieval}},
  year = {2026},
  note = {AgentSearch Workshop at SIGIR 2026; arXiv:2607.17347v1},
  url = {https://arxiv.org/abs/2607.17347v1}
}

@misc{rcm2026,
  author = {Nguyen, Thi-Nhung and Pham, Viet-Thanh and Luo, Linhao and Vu, Thuy-Trang and Phung, Dinh},
  title = {{A Responsibility-Centered Coordination Mechanism for Decentralized Multi-Agent Systems}},
  year = {2026},
  note = {arXiv:2610.21243v1},
  url = {https://arxiv.org/abs/2610.21243v1}
}

@misc{coordinationdof2026,
  author = {Peng, Yiqing and Lin, Hehai and Wang, Zixuan and Zhang, Dongyi and Zhu, Zhengjie and Han, Yi and Zheng, Yangyang and Wang, Hao and Li, Qian and Qin, Chengwei},
  title = {{Degrees of Freedom in Multi-Agent Coordination: Between Centralized and Decentralized Regimes}},
  year = {2026},
  note = {arXiv:2610.17751v1},
  url = {https://arxiv.org/abs/2610.17751v1}
}

@inproceedings{agentnet,
  title = {{AgentNet}: Decentralized Evolutionary Coordination for {LLM}-based Multi-Agent Systems},
  author = {Yang, Yingxuan and Chai, Huacan and Shao, Shuai and Song, Yuanyi and Qi, Siyuan and Rui, Renting and Zhang, Weinan},
  booktitle = {Advances in Neural Information Processing Systems},
  volume = {38},
  pages = {107309--107336},
  year = {2025},
  doi = {10.52202/085713-3578},
  url = {https://proceedings.neurips.cc/paper_files/paper/2025/hash/9a379c1b05793d1c42dc832269834515-Abstract-Conference.html}
}

@inproceedings{na2026dca,
  title={Dynamic Context Allocation for Concurrent Multi-Agent LLMs},
  author={Na, Junho and Matsunaga, Daiki E and Koh, Nam Ho and Lee, Jongmin and Poupart, Pascal and Kim, Kee-Eung},
  booktitle={Proceedings of the 2026 Conference on Empirical Methods in Natural Language Processing},
  pages={40651--40683},
  year={2026}
}

@inproceedings{liu2026rcr,
  title={RCR-Router: Role-Conditioned Context Routing for Resource-Efficient Multi-Agent LLM Systems},
  author={Liu, Jun and Zhao, Pu and Kong, Zhenglun and Zhang, Wenbin and Yang, Fan and Dong, Peiyan and Yang, Changdi and Fan, Wuzhe and Li, Tianqin and Tang, Hao and Yuan, Geng and Niu, Wei and Nanjekye, Joannah and Lin, Xue and Huang, Dong and Wang, Yanzhi},
  booktitle={Findings of the Association for Computational Linguistics: EMNLP 2026},
  pages={8938--8963},
  year={2026},
  doi = {10.18653/2026.findings-emnlp.425},
  url = {https://aclanthology.org/2026.findings-emnlp.425/}
}

@article{sreedhar2026inbox,
  title = {The Inbox as a Coordination Primitive for LLM Agent Societies},
  author = {Sreedhar, Karthik and Yuan, Leo and Chari, Pradyumna and Raskar, Ramesh},
  journal = {arXiv preprint arXiv:2610.36264},
  year = {2026},
  url = {https://arxiv.org/abs/2610.36264}
}

@inproceedings{tandon2026agnn,
  title     = {Adaptive Goal Negotiation Network:
               From Role Emergence to Execution
               Governance in Multi-Agent LLMs},
  author    = {Tandon, Sajal and
               Gupta, Tanay and
               Vijayalakshmi, M.},
  booktitle = {2026 2nd International Conference
               on Computing, Communication and
               Green Engineering (CCGE)},
  pages     = {1--6},
  year      = {2026},
  doi       = {10.1109/CCGE67142.2026.11581522}
}

@misc{desa2026liquidinterfaces,
  title         = {Liquid Interfaces: A Dynamic Ontology
                   for the Interoperability of
                   Autonomous Systems},
  author        = {de S{\'a}, Dhiogo and
                   Schmiedel, Carlos and
                   Pereira Lopes, Carlos},
  year          = {2026},
  eprint        = {2601.21993},
  archivePrefix = {arXiv},
  primaryClass  = {cs.AI},
  url           = {https://arxiv.org/abs/2601.21993}
}

@misc{acharya2026semantic,
  title         = {Semantic Consensus: Process-Aware
                   Conflict Detection and Resolution
                   for Enterprise Multi-Agent
                   LLM Systems},
  author        = {Acharya, Vivek},
  year          = {2026},
  eprint        = {2604.16339},
  archivePrefix = {arXiv},
  primaryClass  = {cs.AI},
  url           = {https://arxiv.org/abs/2604.16339}
}

@inproceedings{bianchi2024negotiationarena,
  title = {How Well Can {LLM}s Negotiate? {NegotiationArena} Platform and Analysis},
  author = {Bianchi, Federico and Chia, Patrick John and Yuksekgonul, Mert and Tagliabue, Jacopo and Jurafsky, Dan and Zou, James},
  booktitle = {Proceedings of the 41st International Conference on Machine Learning},
  series = {Proceedings of Machine Learning Research},
  volume = {235},
  pages = {3935--3951},
  year = {2024},
  publisher = {PMLR},
  url = {https://proceedings.mlr.press/v235/bianchi24a.html}
}

@article{kraidia2026persuasion,
  title = {When collaboration fails: persuasion driven adversarial influence in multi agent large language model debate},
  author = {Kraidia, Insaf and Qaddara, Iyas and Almutairi, Alhanof and Alzaben, Nada and Belhouari, Samir Brahim},
  journal = {Scientific Reports},
  volume = {16},
  pages = {11640},
  year = {2026},
  doi = {10.1038/s41598-026-42705-7},
  url = {https://www.nature.com/articles/s41598-026-42705-7}
}

@article{cho2026agentroom,
  title={AgentRoom: Concurrent Multi-Agent Coding in a CRDT-Backed Shared Workspace},
  author={Cho, Seonglae and Lee, Donghyun},
  journal={arXiv preprint arXiv:2608.23740},
  year={2026},
  note = {Accepted at NeurIPS 2026},
  url = {https://neurips.cc/virtual/2026/poster/148882}
}

@article{lin2024collusion,
  title={Strategic Collusion of LLM Agents: Market Division in Multi-Commodity Competitions},
  author={Ryan Y. Lin and Siddhartha Ojha and Kevin Cai and Maxwell F. Chen},
  journal={arXiv preprint},
  year={2024},
  url = {https://arxiv.org/abs/2410.00031},
  eprint = {2410.00031},
  archiveprefix = {arXiv}
}

@inproceedings{ge2026roles,
  title = {Roles with Rails: Contract-Preserving Role Evolution in Multi-Agent Structured Reasoning},
  author = {Ge, Ling-Yue and Guo, Lan-Zhe},
  booktitle = {Findings of the {A}ssociation for {C}omputational {L}inguistics: {EMNLP} 2026},
  pages = {6159--6192},
  year = {2026},
  publisher = {Association for Computational Linguistics},
  doi = {10.18653/2026.findings-emnlp.290},
  url = {https://aclanthology.org/2026.findings-emnlp.290/}
}

@article{kapoor2024matter,
  title = {{AI} Agents That Matter},
  author = {Kapoor, Sayash and Stroebl, Benedikt and Siegel, Zachary S. and Nadgir, Nitya and Narayanan, Arvind},
  journal = {Transactions on Machine Learning Research},
  year = {2025},
  url = {https://openreview.net/forum?id=Zy4uFzMviZ}
}

@inproceedings{zhu2025establishing,
  title = {Establishing Best Practices in Building Rigorous Agentic Benchmarks},
  author = {Zhu, Yuxuan and Jin, Tengjun and Pruksachatkun, Yada and Zhang, Andy and Liu, Shu and Cui, Sasha and Kapoor, Sayash and Longpre, Shayne and Meng, Kevin and Weiss, Rebecca and Barez, Fazl and Gupta, Rahul and Dhamala, Jwala and Merizian, Jacob and Giulianelli, Mario and Coppock, Harry and Ududec, Cozmin and Sekhon, Jasjeet and Steinhardt, Jacob and Kellermann, Antony and Schwettmann, Sarah and Zaharia, Matei and Stoica, Ion and Liang, Percy and Kang, Daniel},
  booktitle = {Advances in Neural Information Processing Systems},
  volume = {38},
  year = {2025},
  note = {Datasets and Benchmarks Track},
  doi = {10.52202/085713-5547},
  url = {https://proceedings.neurips.cc/paper_files/paper/2025/hash/f316275b44ee2de533102913828a8107-Abstract-Datasets_and_Benchmarks_Track.html}
}

@inproceedings{smit2024should,
  title         = {Should we be going {MAD}? A Look at Multi-Agent Debate Strategies for {LLMs}},
  author        = {Smit, Andries Petrus and Grinsztajn, Nathan and Duckworth, Paul and Barrett, Thomas D. and Pretorius, Arnu},
  booktitle     = {Proceedings of the 41st International Conference on Machine Learning (ICML)},
  year          = {2024},
  eprint        = {2311.17371},
  archivePrefix = {arXiv},
  url = {https://proceedings.mlr.press/v235/smit24a.html},
  pages = {45883--45905}
}

@inproceedings{estornell2024multillm,
  title         = {Multi-{LLM} Debate: Framework, Principals, and Interventions},
  author        = {Estornell, Andrew and Liu, Yang},
  booktitle     = {Advances in Neural Information Processing Systems (NeurIPS)},
  year          = {2024},
  doi = {10.52202/079017-0911},
  url = {https://proceedings.neurips.cc/paper_files/paper/2024/hash/32e07a110c6c6acf1afbf2bf82b614ad-Abstract-Conference.html},
  volume = {37}
}

@article{yang2026diversityscaling,
  title   = {Understanding Agent Scaling in {LLM}-Based Multi-Agent Systems via Diversity},
  author  = {Yang, Yingxuan and Qu, Chengrui and Wen, Muning and Shi, Laixi and Wen, Ying and Zhang, Weinan and Wierman, Adam and Gu, Shangding},
  journal = {arXiv preprint arXiv:2602.03794},
  year    = {2026}
}

@article{liu2026improves,
  title={What Improves, Who Drives It: A Roadmap Towards Reliable Recursive Self-Improvement},
  author={Liu, Zhaoxu and Feng, Yuyuan and Huang, Sihan and Niu, Haocong and Yang, Chaobin and Zhang, Yujing and Yang, Chang and Chen, Wei and Zheng, Jiwei and Li, Jiao and others},
  journal={arXiv preprint arXiv:2611.37168},
  year={2026}
}

@misc{xiang2026systematic,
  title={A systematic survey of self-evolving agents: From model-centric to environment-driven co-evolution},
  author={Xiang, Zhishang and Yang, Chengyi and Chen, Zerui and Wei, Zhimin and Tang, Yunbo and Teng, Zongpei and Peng, Zexi and Li, Zongxia and Huang, Chengsong and He, Yicheng and others},
  year={2026},
  howpublished={ResearchGate preprint},
  doi={10.13140/rg.2.2.22663.05282/1},
  url={https://doi.org/10.13140/rg.2.2.22663.05282/1}
}

@inproceedings{xie2026bayessufficient,
  author = {Xie, Yi and Zhou, Zhanke and Fan, Yi and Ge, Yong and Han, Bo and Liu, Bo},
  title = {Bayes-Sufficient Compression Is Not Enough: How Does Communication Help Multi-Agent Systems?},
  booktitle = {Advances in Neural Information Processing Systems},
  year = {2026},
  url = {https://arxiv.org/abs/2610.03769}
}

@article{huang2026actionstate,
  author = {Huang, Chen and Wu, Yuhao and Zhang, Wenxuan},
  title = {What Should Agents Say? Action-state Communication for Efficient Multi-Agent Systems},
  journal = {arXiv preprint arXiv:2606.05304},
  year = {2026},
  url = {https://arxiv.org/abs/2606.05304}
}

@article{gao2026copies,
  author = {Gao, Jianxin and Li, Runze and Yu, Tianyi and Ren, Liangwei and Chen, Bohan and Wang, Zining},
  title = {Copies or Sources? Measuring How {LLM} Aggregators Count Restated Evidence in Multi-Agent Systems},
  journal = {arXiv preprint arXiv:2610.06192},
  year = {2026},
  url = {https://arxiv.org/abs/2610.06192}
}

@article{fu2023negotiationfeedback,
  author = {Fu, Yao and Peng, Hao and Khot, Tushar and Lapata, Mirella},
  title = {Improving Language Model Negotiation with Self-Play and In-Context Learning from {AI} Feedback},
  journal = {arXiv preprint arXiv:2305.10142},
  year = {2023},
  url = {https://arxiv.org/abs/2305.10142}
}

@inproceedings{liao2024nonzerosum,
  author = {Liao, Austen and Tomlin, Nicholas and Klein, Dan},
  title = {Efficacy of Language Model Self-Play in Non-Zero-Sum Games},
  booktitle = {NeurIPS 2024 Workshop on Language Gamification},
  year = {2024},
  url = {https://arxiv.org/abs/2406.18872}
}
\clearpage

\end{document}